\documentclass[acmsmall,screen,nonacm]{acmart}
\usepackage{booktabs,multirow,array,tikz,listings,enumitem,algorithm,algpseudocode,pifont}
\usetikzlibrary{positioning,arrows.meta,fit,calc,backgrounds}
\graphicspath{{figures/}}

\newcommand{\bench}{PhotonBench}
\newcommand{\pharos}{\textsc{Pharos}}
\newcommand{\tool}[1]{\texttt{#1}}
\newcommand{\task}[1]{\textsf{#1}}
\newcommand{\lev}[1]{\textsf{#1}}
\newcommand{\yes}{\ding{51}}
\newcommand{\R}[1]{\ifcsname R:#1\endcsname\csname R:#1\endcsname\else\textcolor{red}{[#1]}\fi}
\setcopyright{none}
\expandafter\def\csname R:a.astra.F.100\endcsname{97.8}
\expandafter\def\csname R:a.astra.F.20\endcsname{87.0}
\expandafter\def\csname R:a.astra.O.100\endcsname{73.9}
\expandafter\def\csname R:a.astra.O.20\endcsname{27.2}
\expandafter\def\csname R:a.luna.F.100\endcsname{73.9}
\expandafter\def\csname R:a.luna.F.sub\endcsname{82.6}
\expandafter\def\csname R:a.luna.O.100\endcsname{42.4}
\expandafter\def\csname R:a.sol.F.100\endcsname{94.6}
\expandafter\def\csname R:a.sol.O.100\endcsname{69.6}
\expandafter\def\csname R:a.sol.O.20\endcsname{14.1}
\expandafter\def\csname R:ab.astra.all-code\endcsname{83.8}
\expandafter\def\csname R:ab.astra.all-code.abs\endcsname{4.3}
\expandafter\def\csname R:ab.astra.all-gp.abs\endcsname{6.0}
\expandafter\def\csname R:ab.astra.all-reserve.d\endcsname{\ensuremath{-}2.6}
\expandafter\def\csname R:ab.astra.all-robust.o\endcsname{0.0}
\expandafter\def\csname R:ab.astra.all-robust.uabs\endcsname{33.3}
\expandafter\def\csname R:ab.astra.all-shift.d\endcsname{\ensuremath{-}2.6}
\expandafter\def\csname R:ab.astra.allwrong\endcsname{46.2}
\expandafter\def\csname R:ab.astra.allwrong.full\endcsname{87.2}
\expandafter\def\csname R:ab.astra.b.full\endcsname{87.2}
\expandafter\def\csname R:ab.astra.designs.abs\endcsname{11.1}
\expandafter\def\csname R:ab.astra.handoff\endcsname{76.9}
\expandafter\def\csname R:ab.astra.pibo+\endcsname{87.2}
\expandafter\def\csname R:ab.astra.scbo+\endcsname{84.6}
\expandafter\def\csname R:ab.pool.all-code.100.held\endcsname{1.0}
\expandafter\def\csname R:ab.pool.all-code.100.held.ci\endcsname{\ensuremath{-}3.1 to 5.7}
\expandafter\def\csname R:ab.pool.all-code.held.tasks\endcsname{32}
\expandafter\def\csname R:ab.pool.all-fit.10\endcsname{5.6}
\expandafter\def\csname R:ab.pool.all-fit.10.ci\endcsname{0.9 to 11.5}
\expandafter\def\csname R:ab.pool.all-fit.100\endcsname{\ensuremath{-}0.4}
\expandafter\def\csname R:ab.pool.all-fit.100.ci\endcsname{\ensuremath{-}4.3 to 3.8}
\expandafter\def\csname R:ab.pool.all-gp.100.held\endcsname{5.2}
\expandafter\def\csname R:ab.pool.all-gp.100.held.ci\endcsname{\ensuremath{-}1.6 to 14.6}
\expandafter\def\csname R:ab.pool.all-robust.100.held\endcsname{7.8}
\expandafter\def\csname R:ab.pool.all-robust.100.held.ci\endcsname{1.0 to 17.2}
\expandafter\def\csname R:ab.pool.all-robust.100.heldu\endcsname{19.2}
\expandafter\def\csname R:ab.pool.all-robust.100.heldu.ci\endcsname{2.6 to 39.7}
\expandafter\def\csname R:ab.pool.all-robust.heldu.tasks\endcsname{13}
\expandafter\def\csname R:ab.pool.designs.100.held\endcsname{8.3}
\expandafter\def\csname R:ab.pool.designs.100.held.ci\endcsname{1.6 to 16.7}
\expandafter\def\csname R:ab.sol.all-code\endcsname{82.1}
\expandafter\def\csname R:ab.sol.all-code.abs\endcsname{3.4}
\expandafter\def\csname R:ab.sol.all-gp.abs\endcsname{9.4}
\expandafter\def\csname R:ab.sol.all-robust.o\endcsname{2.8}
\expandafter\def\csname R:ab.sol.all-robust.uabs\endcsname{24.4}
\expandafter\def\csname R:ab.sol.all-shift.d\endcsname{\ensuremath{-}0.9}
\expandafter\def\csname R:ab.sol.allwrong\endcsname{53.8}
\expandafter\def\csname R:ab.sol.allwrong.full\endcsname{92.3}
\expandafter\def\csname R:ab.sol.b.full\endcsname{92.3}
\expandafter\def\csname R:ab.sol.designs.abs\endcsname{13.7}
\expandafter\def\csname R:ab.sol.handoff\endcsname{66.7}
\expandafter\def\csname R:ab.sol.pibo+\endcsname{84.6}
\expandafter\def\csname R:ab.sol.scbo+\endcsname{77.8}
\expandafter\def\csname R:agree.astra.all\endcsname{89}
\expandafter\def\csname R:agree.sol.all\endcsname{76}
\expandafter\def\csname R:b.astra.F.20\endcsname{97.8}
\expandafter\def\csname R:b.astra.O.20\endcsname{56.5}
\expandafter\def\csname R:b.d.astra.F.20\endcsname{10.9}
\expandafter\def\csname R:b.d.sol.F.20\endcsname{20.7}
\expandafter\def\csname R:b.sol.F.20\endcsname{93.5}
\expandafter\def\csname R:b.sol.O.20\endcsname{39.1}
\expandafter\def\csname R:bad.luna\endcsname{17}
\expandafter\def\csname R:badcode\endcsname{19}
\expandafter\def\csname R:badcode.big\endcsname{2}
\expandafter\def\csname R:bestO\endcsname{SCBO}
\expandafter\def\csname R:bestO.100\endcsname{51.1}
\expandafter\def\csname R:bestS\endcsname{TuRBO}
\expandafter\def\csname R:border.max\endcsname{42}
\expandafter\def\csname R:border.min\endcsname{18}
\expandafter\def\csname R:bt.main.astra.O.per_call\endcsname{8.4}
\expandafter\def\csname R:bt.main20.astra.O.per_call\endcsname{2.0}
\expandafter\def\csname R:c.astra.all.100\endcsname{87.0}
\expandafter\def\csname R:c.none.100\endcsname{52.9}
\expandafter\def\csname R:code.astra.fit\endcsname{4}
\expandafter\def\csname R:code.astra.nofit\endcsname{76.2}
\expandafter\def\csname R:code.sol.fit\endcsname{6}
\expandafter\def\csname R:code.sol.nofit\endcsname{67.5}
\expandafter\def\csname R:corn.designs\endcsname{83.3}
\expandafter\def\csname R:corn.equal\endcsname{63.3}
\expandafter\def\csname R:corn.kmax\endcsname{6}
\expandafter\def\csname R:corn.kmin\endcsname{3}
\expandafter\def\csname R:corn.n\endcsname{12}
\expandafter\def\csname R:corn4.equal\endcsname{61.7}
\expandafter\def\csname R:ctl.all-short.100\endcsname{4.3}
\expandafter\def\csname R:ctl.all-short.100.ci\endcsname{\ensuremath{-}0.7 to 10.1}
\expandafter\def\csname R:ctl.alltr-short-tr.100\endcsname{3.3}
\expandafter\def\csname R:ctl.alltr-short-tr.100.ci\endcsname{\ensuremath{-}1.8 to 8.7}
\expandafter\def\csname R:ctl.held.100\endcsname{2.9}
\expandafter\def\csname R:ctl.held.100.ci\endcsname{\ensuremath{-}0.7 to 7.0}
\expandafter\def\csname R:ctl.held.tasks\endcsname{38}
\expandafter\def\csname R:ctl.mainsk.10\endcsname{1.8}
\expandafter\def\csname R:ctl.mainsk.10.ci\endcsname{\ensuremath{-}2.9 to 6.5}
\expandafter\def\csname R:ctl.mainsk.100\endcsname{4.5}
\expandafter\def\csname R:ctl.mainsk.100.ci\endcsname{0.4 to 9.6}
\expandafter\def\csname R:ctl.mainsk.20\endcsname{1.4}
\expandafter\def\csname R:ctl.mainsk.20.ci\endcsname{\ensuremath{-}2.7 to 5.4}
\expandafter\def\csname R:ctl.nofill.10\endcsname{7.2}
\expandafter\def\csname R:ctl.nofill.10.ci\endcsname{4.0 to 10.7}
\expandafter\def\csname R:ctl.nofill.100\endcsname{\ensuremath{-}0.9}
\expandafter\def\csname R:ctl.nofill.100.ci\endcsname{\ensuremath{-}3.1 to 1.1}
\expandafter\def\csname R:ctl.nofill.20\endcsname{9.8}
\expandafter\def\csname R:ctl.nofill.20.ci\endcsname{3.6 to 16.8}
\expandafter\def\csname R:ctl.short.rate.100\endcsname{80.1}
\expandafter\def\csname R:d.F20sub-own100.astra\endcsname{13.0}
\expandafter\def\csname R:d.F20sub-own100.astra.ci\endcsname{5.1 to 22.5}
\expandafter\def\csname R:d.F20sub-own100.sol\endcsname{13.8}
\expandafter\def\csname R:d.F20sub-own100.sol.ci\endcsname{2.9 to 25.4}
\expandafter\def\csname R:d.Fsub-own.astra\endcsname{13.0}
\expandafter\def\csname R:d.Fsub-own.astra.ci\endcsname{5.1 to 22.5}
\expandafter\def\csname R:d.Fsub-own.sol\endcsname{18.1}
\expandafter\def\csname R:d.Fsub-own.sol.ci\endcsname{10.1 to 27.6}
\expandafter\def\csname R:d.astra.F-O\endcsname{23.9}
\expandafter\def\csname R:d.astra.F-O.ci\endcsname{13.0 to 35.9}
\expandafter\def\csname R:d.astra.N-O\endcsname{8.7}
\expandafter\def\csname R:d.astra.O-opt\endcsname{22.8}
\expandafter\def\csname R:d.astra.O-opt.ci\endcsname{11.1 to 35.0}
\expandafter\def\csname R:d.astra.all-none.100\endcsname{34.1}
\expandafter\def\csname R:d.hyd.O-scbo\endcsname{13.9}
\expandafter\def\csname R:d.hyd.O-scbo.ci\endcsname{\ensuremath{-}1.3 to 29.0}
\expandafter\def\csname R:d.luna.F-O\endcsname{31.5}
\expandafter\def\csname R:d.luna.F-O.ci\endcsname{18.5 to 44.6}
\expandafter\def\csname R:d.luna.N-O\endcsname{29.3}
\expandafter\def\csname R:d.luna.all-none.100\endcsname{5.8}
\expandafter\def\csname R:d.luna.all-none.100.ci\endcsname{\ensuremath{-}3.6 to 15.9}
\expandafter\def\csname R:d.sm.O.astra.20\endcsname{16.3}
\expandafter\def\csname R:d.sm.O.astra.20.ci\endcsname{5.4 to 27.8}
\expandafter\def\csname R:d.sm.O.sol.20\endcsname{\ensuremath{-}1.1}
\expandafter\def\csname R:d.sm.O.sol.20.ci\endcsname{\ensuremath{-}14.3 to 12.2}
\expandafter\def\csname R:d.sol.F-O\endcsname{25.0}
\expandafter\def\csname R:d.sol.F-O.ci\endcsname{14.1 to 37.0}
\expandafter\def\csname R:d.sol.N-O\endcsname{12.0}
\expandafter\def\csname R:d.sol.O-opt\endcsname{18.5}
\expandafter\def\csname R:d.sol.O-opt.ci\endcsname{8.5 to 29.3}
\expandafter\def\csname R:d.sol.all-none.100\endcsname{29.0}
\expandafter\def\csname R:d.st4.astra.20\endcsname{30.1}
\expandafter\def\csname R:d.st4.astra.20.ci\endcsname{14.6 to 45.4}
\expandafter\def\csname R:d.st4.sol.20\endcsname{19.9}
\expandafter\def\csname R:d.st4.sol.20.ci\endcsname{5.2 to 34.8}
\expandafter\def\csname R:d.str.astra\endcsname{18.1}
\expandafter\def\csname R:d.str.astra.ci\endcsname{6.5 to 30.1}
\expandafter\def\csname R:d.str.sol\endcsname{13.8}
\expandafter\def\csname R:d.str.sol.ci\endcsname{4.7 to 23.9}
\expandafter\def\csname R:d38m.astra.all-none.10\endcsname{52.1}
\expandafter\def\csname R:d38m.astra.all-none.100\endcsname{29.5}
\expandafter\def\csname R:d38m.astra.all-same.10\endcsname{54.7}
\expandafter\def\csname R:d38m.astra.all-same.100\endcsname{28.6}
\expandafter\def\csname R:d38m.sol.all-none.10\endcsname{43.3}
\expandafter\def\csname R:d38m.sol.all-none.100\endcsname{23.3}
\expandafter\def\csname R:dataread\endcsname{47}
\expandafter\def\csname R:dataruns\endcsname{48}
\expandafter\def\csname R:direct.astra\endcsname{69.6}
\expandafter\def\csname R:direct.astra.opt\endcsname{18.5}
\expandafter\def\csname R:direct.astra.opt.ci\endcsname{8.5 to 29.3}
\expandafter\def\csname R:direct.sol\endcsname{67.4}
\expandafter\def\csname R:direct.sol.opt\endcsname{16.3}
\expandafter\def\csname R:direct.sol.opt.ci\endcsname{5.0 to 28.3}
\expandafter\def\csname R:eq.astra\endcsname{7}
\expandafter\def\csname R:eq.sol\endcsname{12}
\expandafter\def\csname R:find.a.astra.O.100\endcsname{84.2}
\expandafter\def\csname R:find.a.sol.O.100\endcsname{78.9}
\expandafter\def\csname R:find.c.astra.all.100\endcsname{91.2}
\expandafter\def\csname R:find.c.none.100\endcsname{65.3}
\expandafter\def\csname R:find.o.random.100\endcsname{25.8}
\expandafter\def\csname R:find.o.scbo.100\endcsname{69.5}
\expandafter\def\csname R:gain8.astra\endcsname{68.3}
\expandafter\def\csname R:gain8.sol\endcsname{47.5}
\expandafter\def\csname R:grp.G.F\endcsname{100}
\expandafter\def\csname R:grp.G.call\endcsname{80}
\expandafter\def\csname R:grp.G.max\endcsname{40}
\expandafter\def\csname R:held.c.astra.all.100\endcsname{84.2}
\expandafter\def\csname R:held.c.none.10\endcsname{12.8}
\expandafter\def\csname R:held.c.none.100\endcsname{57.4}
\expandafter\def\csname R:held.c.none.20\endcsname{30.4}
\expandafter\def\csname R:held.c.sol.all.100\endcsname{82.5}
\expandafter\def\csname R:held.o.scbo.100\endcsname{52.9}
\expandafter\def\csname R:hold.a.astra.F.100\endcsname{94.4}
\expandafter\def\csname R:hold.a.astra.N.100\endcsname{61.1}
\expandafter\def\csname R:hold.a.astra.O.100\endcsname{50.0}
\expandafter\def\csname R:hold.a.sol.N.100\endcsname{60.0}
\expandafter\def\csname R:hold.a.sol.O.100\endcsname{46.7}
\expandafter\def\csname R:hold.c.astra.all.100\endcsname{82.7}
\expandafter\def\csname R:hold.c.none.100\endcsname{40.9}
\expandafter\def\csname R:hold.hi\endcsname{94}
\expandafter\def\csname R:hold.lo\endcsname{67}
\expandafter\def\csname R:hold.o.max\endcsname{58.3}
\expandafter\def\csname R:hold.o.min\endcsname{30.9}
\expandafter\def\csname R:hold.o.scbo.100\endcsname{42.4}
\expandafter\def\csname R:hy.n\endcsname{31}
\expandafter\def\csname R:hy.unseen\endcsname{12}
\expandafter\def\csname R:keep.astra.full\endcsname{35.7}
\expandafter\def\csname R:keep.astra.part\endcsname{31.5}
\expandafter\def\csname R:keep.same\endcsname{52.3}
\expandafter\def\csname R:keep.sol.full\endcsname{33.2}
\expandafter\def\csname R:keep.sol.part\endcsname{29.7}
\expandafter\def\csname R:l.ntasks\endcsname{39}
\expandafter\def\csname R:l.nu\endcsname{15}
\expandafter\def\csname R:l.scbo.100\endcsname{53.8}
\expandafter\def\csname R:l.scbo.1000\endcsname{66.7}
\expandafter\def\csname R:l.u.c.astra\endcsname{77.8}
\expandafter\def\csname R:l.u.c.sol\endcsname{73.3}
\expandafter\def\csname R:l.u.scbo.100\endcsname{20.0}
\expandafter\def\csname R:l.u.scbo.1000\endcsname{40.0}
\expandafter\def\csname R:l38.c.astra\endcsname{85.4}
\expandafter\def\csname R:l38.n\endcsname{32}
\expandafter\def\csname R:l38.scbo.100\endcsname{56.2}
\expandafter\def\csname R:l38.scbo.1000\endcsname{62.5}
\expandafter\def\csname R:lead.code.10\endcsname{40}
\expandafter\def\csname R:lead.code.100\endcsname{29}
\expandafter\def\csname R:lead.code.20\endcsname{38}
\expandafter\def\csname R:lo.luna.10\endcsname{19.6}
\expandafter\def\csname R:lo.sol.10\endcsname{50.7}
\expandafter\def\csname R:lu38.d\endcsname{15.4}
\expandafter\def\csname R:lu38.n\endcsname{13}
\expandafter\def\csname R:ms.held.low\endcsname{73.1}
\expandafter\def\csname R:ms.held.low-none\endcsname{19.2}
\expandafter\def\csname R:ms.held.low-none.ci\endcsname{5.1 to 35.9}
\expandafter\def\csname R:ms.held.own-reserve\endcsname{\ensuremath{-}1.3}
\expandafter\def\csname R:ms.held.own-reserve.ci\endcsname{\ensuremath{-}7.7 to 3.8}
\expandafter\def\csname R:ms.held.reserve-none\endcsname{20.5}
\expandafter\def\csname R:ms.held.reserve-none.ci\endcsname{5.1 to 39.7}
\expandafter\def\csname R:ms.held.tasks\endcsname{13}
\expandafter\def\csname R:nm.sol\endcsname{55.4}
\expandafter\def\csname R:nm.sol.full\endcsname{82.6}
\expandafter\def\csname R:nm.sol.u\endcsname{31.6}
\expandafter\def\csname R:nm.sol.ufull\endcsname{65.8}
\expandafter\def\csname R:none8\endcsname{31.7}
\expandafter\def\csname R:nseen\endcsname{27}
\expandafter\def\csname R:nsp.luna\endcsname{138}
\expandafter\def\csname R:nspecs\endcsname{445}
\expandafter\def\csname R:nspecs.big\endcsname{276}
\expandafter\def\csname R:nunseen\endcsname{19}
\expandafter\def\csname R:o.scbo.100\endcsname{51.1}
\expandafter\def\csname R:oat.max\endcsname{81}
\expandafter\def\csname R:oat.min\endcsname{42}
\expandafter\def\csname R:open.a.astra.F.100\endcsname{100.0}
\expandafter\def\csname R:open.a.astra.O.100\endcsname{96.3}
\expandafter\def\csname R:open.a.sol.O.100\endcsname{92.6}
\expandafter\def\csname R:open.o.scbo.100\endcsname{66.3}
\expandafter\def\csname R:oracle.100\endcsname{67.0}
\expandafter\def\csname R:overhead\endcsname{5}
\expandafter\def\csname R:pure.d.astra\endcsname{41.8}
\expandafter\def\csname R:pure.d.astra.ci\endcsname{17.1 to 66.5}
\expandafter\def\csname R:pure.d.sol\endcsname{27.1}
\expandafter\def\csname R:pure.d.sol.ci\endcsname{6.5 to 50.0}
\expandafter\def\csname R:pure.n\endcsname{17}
\expandafter\def\csname R:q.astra.cov.max\endcsname{84}
\expandafter\def\csname R:q.astra.cov.reserve\endcsname{70}
\expandafter\def\csname R:q.astra.cov.shift\endcsname{50}
\expandafter\def\csname R:q.astra.err.fit\endcsname{0.23}
\expandafter\def\csname R:q.astra.err.raw\endcsname{0.65}
\expandafter\def\csname R:q.astra.rho.fit\endcsname{0.88}
\expandafter\def\csname R:q.astra.rho.raw\endcsname{0.82}
\expandafter\def\csname R:q.sol.cov.max\endcsname{85}
\expandafter\def\csname R:q.sol.cov.shift\endcsname{59}
\expandafter\def\csname R:q.sol.err.fit\endcsname{0.26}
\expandafter\def\csname R:q.sol.err.raw\endcsname{0.67}
\expandafter\def\csname R:q.sol.rho.raw\endcsname{0.80}
\expandafter\def\csname R:rs.any\endcsname{64.7}
\expandafter\def\csname R:rs.best\endcsname{38.2}
\expandafter\def\csname R:rs.n\endcsname{68}
\expandafter\def\csname R:rs.near2\endcsname{35.3}
\expandafter\def\csname R:rs.near5\endcsname{42.6}
\expandafter\def\csname R:rs.total\endcsname{95}
\expandafter\def\csname R:same.100\endcsname{55.2}
\expandafter\def\csname R:same38.10\endcsname{10.2}
\expandafter\def\csname R:same38.100\endcsname{58.2}
\expandafter\def\csname R:same38.20\endcsname{34.2}
\expandafter\def\csname R:sh.astra.double.d\endcsname{2.2}
\expandafter\def\csname R:sh.astra.flip.d\endcsname{\ensuremath{-}6.7}
\expandafter\def\csname R:sh.astra.half.d\endcsname{2.2}
\expandafter\def\csname R:sh.max\endcsname{6.7}
\expandafter\def\csname R:sh.sol.double.d\endcsname{6.7}
\expandafter\def\csname R:sh.sol.half.d\endcsname{4.4}
\expandafter\def\csname R:sh.sol.tasks\endcsname{15}
\expandafter\def\csname R:short.astra.sec\endcsname{55}
\expandafter\def\csname R:short.sol.sec\endcsname{52}
\expandafter\def\csname R:six38.astra.all-none\endcsname{26.8}
\expandafter\def\csname R:six38.astra.all-none.ci\endcsname{14.6 to 40.2}
\expandafter\def\csname R:six38.sol.all-none\endcsname{25.1}
\expandafter\def\csname R:six38.sol.all-none.ci\endcsname{12.8 to 38.4}
\expandafter\def\csname R:sm.b.20\endcsname{40.2}
\expandafter\def\csname R:sm.scbo.20\endcsname{24.3}
\expandafter\def\csname R:sm100.b\endcsname{55.8}
\expandafter\def\csname R:sm100.scbo\endcsname{53.3}
\expandafter\def\csname R:split.astra.ci\endcsname{28.7 to 69.2}
\expandafter\def\csname R:split.astra.d\endcsname{48.9}
\expandafter\def\csname R:split.astra.o\endcsname{3.7}
\expandafter\def\csname R:split.astra.u\endcsname{52.6}
\expandafter\def\csname R:split.sol.ci\endcsname{21.2 to 63.6}
\expandafter\def\csname R:split.sol.d\endcsname{42.6}
\expandafter\def\csname R:split.sol.o\endcsname{7.4}
\expandafter\def\csname R:split.sol.u\endcsname{50.0}
\expandafter\def\csname R:splitg.astra.u\endcsname{50.0}
\expandafter\def\csname R:splitg.n\endcsname{14}
\expandafter\def\csname R:splitg.sol.u\endcsname{39.3}
\expandafter\def\csname R:step.first\endcsname{0.4}
\expandafter\def\csname R:str.max\endcsname{55.8}
\expandafter\def\csname R:sub20.astra.F\endcsname{100.0}
\expandafter\def\csname R:sub20.sol.F\endcsname{95.7}
\expandafter\def\csname R:u.astra.F.usd\endcsname{22.3}
\expandafter\def\csname R:u.astra.call.s\endcsname{189}
\expandafter\def\csname R:u.astra.call.usd\endcsname{29.6}
\expandafter\def\csname R:u.sol.F.usd\endcsname{7.2}
\expandafter\def\csname R:u.sol.call.s\endcsname{162}
\expandafter\def\csname R:u.sol.call.usd\endcsname{8.0}
\expandafter\def\csname R:unseen.a.astra.F.100\endcsname{94.7}
\expandafter\def\csname R:unseen.a.astra.N.100\endcsname{57.9}
\expandafter\def\csname R:unseen.a.astra.O.100\endcsname{42.1}
\expandafter\def\csname R:unseen.a.sol.F.100\endcsname{86.8}
\expandafter\def\csname R:unseen.a.sol.N.100\endcsname{55.3}
\expandafter\def\csname R:use.astra.F\endcsname{92}
\expandafter\def\csname R:use.luna.F\endcsname{34}
\expandafter\def\csname R:use.luna.O\endcsname{88}
\expandafter\def\csname R:use.sol.F\endcsname{80}
\expandafter\def\csname R:v.gain.astra\endcsname{33.9}
\expandafter\def\csname R:v.gain.astra.ci\endcsname{12.2 to 58.3}
\expandafter\def\csname R:v.gain.sol\endcsname{17.2}
\expandafter\def\csname R:v.gain.sol.ci\endcsname{\ensuremath{-}3.9 to 38.9}
\expandafter\def\csname R:v.gain38.astra\endcsname{25.2}
\expandafter\def\csname R:v.gain38.sol\endcsname{14.1}
\expandafter\def\csname R:v.gain38.tasks\endcsname{9}
\expandafter\def\csname R:v.main.O.astra.equal\endcsname{62.5}
\expandafter\def\csname R:v.main.O.astra.first\endcsname{45.8}
\expandafter\def\csname R:v.main.O.sol.equal\endcsname{62.5}
\expandafter\def\csname R:v.main.O.sol.first\endcsname{50.0}
\expandafter\def\csname R:v.main.astra.equal\endcsname{97.2}
\expandafter\def\csname R:v.main.scbo.equal\endcsname{41.7}
\expandafter\def\csname R:v.main.scbo.ever\endcsname{68.3}
\expandafter\def\csname R:v.main.scbo.first\endcsname{38.3}
\expandafter\def\csname R:v.main.scbo.four\endcsname{40.0}
\expandafter\def\csname R:v.main.sol.equal\endcsname{80.6}
\expandafter\def\csname R:v.main.sol.first\endcsname{69.4}
\expandafter\def\csname R:w.balance\endcsname{1.0001}
\expandafter\def\csname R:w.condgap.max\endcsname{0.30}
\expandafter\def\csname R:w.condgap.med\endcsname{0.003}
\expandafter\def\csname R:w.lim.W1\endcsname{0.126}
\expandafter\def\csname R:w.lim.W2\endcsname{0.068}
\expandafter\def\csname R:w.lim.W3\endcsname{0.123}
\expandafter\def\csname R:w.lim.W4\endcsname{2.757}
\expandafter\def\csname R:w.lim.W5\endcsname{0.325}
\expandafter\def\csname R:w.lim.W6\endcsname{0.877}
\expandafter\def\csname R:w.lim.X1\endcsname{0.215}
\expandafter\def\csname R:w.lim.X2\endcsname{1.091}
\expandafter\def\csname R:w.lim.X3\endcsname{0.683}
\expandafter\def\csname R:w.lim.X4\endcsname{0.074}
\expandafter\def\csname R:w.lim.X5\endcsname{0.768}
\expandafter\def\csname R:w.lim.X6\endcsname{16.757}
\expandafter\def\csname R:w.neff\endcsname{2.848}
\expandafter\def\csname R:w.ok2.n\endcsname{11}
\expandafter\def\csname R:w.random.n\endcsname{200}
\expandafter\def\csname R:w.random.ok\endcsname{1}
\expandafter\def\csname R:w.random.total\endcsname{2,400}
\expandafter\def\csname R:w.random.vis\endcsname{5}
\expandafter\def\csname R:w.stack12\endcsname{0.001}
\expandafter\def\csname R:w.stack25\endcsname{0.009}
\expandafter\def\csname R:w.tmax\endcsname{0.6}
\expandafter\def\csname R:w.tmin\endcsname{0.03}
\expandafter\def\csname R:w.worst2.X2\endcsname{1.216}
\expandafter\def\csname R:what.astra.F.other\endcsname{84}
\expandafter\def\csname R:where.common.find.astra\endcsname{97.6}
\expandafter\def\csname R:where.common.find.scbo\endcsname{90.5}
\expandafter\def\csname R:where.common.n\endcsname{21}
\expandafter\def\csname R:where.nrandom\endcsname{990}
\expandafter\def\csname R:where.rare.find.astra\endcsname{86.0}
\expandafter\def\csname R:where.rare.find.scbo\endcsname{48.4}
\expandafter\def\csname R:where.rare.find.sol\endcsname{78.0}
\expandafter\def\csname R:where.rare.n\endcsname{25}
\expandafter\def\csname R:where.yesno.find.scbo\endcsname{73.6}
\expandafter\def\csname R:where.yesno.n\endcsname{14}
\expandafter\def\csname R:y.cobyla.100\endcsname{28.7}
\expandafter\def\csname R:y.rsm.100\endcsname{47.4}
\expandafter\def\csname R:k.c.luna\endcsname{61.5}
\expandafter\def\csname R:k.c.sol.d\endcsname{22.9}
\expandafter\def\csname R:k.c.sol.ci\endcsname{9.4 to 37.5}
\expandafter\def\csname R:k.s.sol\endcsname{81.2}
\expandafter\def\csname R:k.c.astra.ci\endcsname{8.3 to 38.5}
\expandafter\def\csname R:k.s.astra\endcsname{87.5}

\begin{document}
\emergencystretch=1.2em
\setlength{\textfloatsep}{12pt plus 2pt minus 2pt}
\setlength{\floatsep}{8pt plus 2pt minus 2pt}
\setlength{\intextsep}{9pt plus 2pt minus 2pt}
\setlength{\abovecaptionskip}{5pt plus 1pt minus 1pt}
\setlength{\belowcaptionskip}{3pt plus 1pt minus 1pt}

\title[PhotonBench: One LLM Call Is Worth a Thousand Simulations]{PhotonBench: One LLM Call Is Worth a Thousand Simulations in Photonic Design}

\newcommand{\xjtlu}{\affiliation{\department{Academy of Artificial Intelligence and Advanced Technology}\institution{Xi'an Jiaotong-Liverpool University}\city{Suzhou}\country{China}}}

\author{Peixuan Yang}
\authornote{These authors contributed equally to this work.}
\affiliation{\department{Department of Electrical Engineering and Electronics}\institution{University of Liverpool}\city{Liverpool}\country{United Kingdom}}
\author{Haoran Wang}
\authornotemark[1]
\xjtlu
\author{Zichen Yang}
\authornotemark[1]
\xjtlu
\author{Ziyue Zeng}
\xjtlu
\author{Hanfan Xie}
\xjtlu
\author{Suting Hou}
\xjtlu
\author{Shenjian Zhang}
\affiliation{\department{Department of Engineering}\institution{King's College London}\city{London}\country{United Kingdom}}
\author{Yiwen Ma}
\affiliation{\department{Beijing National Laboratory for Condensed Matter Physics, Institute of Physics}\institution{Chinese Academy of Sciences}\city{Beijing}\country{China}}
\affiliation{\department{School of Physical Sciences}\institution{University of Chinese Academy of Sciences}\city{Beijing}\country{China}}
\author{Xinhong Chen}
\xjtlu
\author{Chun Zhao}
\xjtlu
\author{Jiaqi Liu}
\authornote{Corresponding author.}
\email{Jiaqi.Liu03@xjtlu.edu.cn}
\xjtlu
\renewcommand{\shortauthors}{Yang et al.}
\authorsaddresses{Authors' addresses: Peixuan Yang, Department of Electrical Engineering and Electronics, University of Liverpool, Liverpool, United Kingdom; Haoran Wang, Zichen Yang, Ziyue Zeng, Hanfan Xie, Suting Hou, Xinhong Chen, Chun Zhao and Jiaqi Liu (Jiaqi.Liu03@xjtlu.edu.cn), Academy of Artificial Intelligence and Advanced Technology, Xi'an Jiaotong-Liverpool University, Suzhou, China; Shenjian Zhang, Department of Engineering, King's College London, London, United Kingdom; Yiwen Ma, Beijing National Laboratory for Condensed Matter Physics, Institute of Physics, Chinese Academy of Sciences, Beijing, China, and School of Physical Sciences, University of Chinese Academy of Sciences, Beijing, China.}

\begin{abstract}
Asking a language model once can help a design optimiser more than raising its budget from 100 to 1,000 simulations.
We show this on \bench{}, a set of 64 silicon-photonic design tasks that range from one ring resonator to a routed multi-channel chip.
Language-model agents solve such tasks with few simulations, but they usually also read names, units and a specification, while an optimiser receives only numbers; on 46 of the tasks we control what the agents see.
With one anonymous number per check, GPT-6.2 Sol and GPT-6.3 Astra pass \R{a.sol.O.100} and \R{a.astra.O.100}\,\% of the tasks after 100 simulations, and the best of nine optimisers \R{bestO.100}\,\% (\R{str.max}\,\% in a later variant).
With the full statement the agents pass \R{a.sol.F.100} and \R{a.astra.F.100}\,\%; most of the increase comes from \R{nunseen} tasks that are graded at conditions which a solver cannot simulate.
We then ask a model once, before the search, for designs, parameter ranges, a reserve (the margin to keep) for every numeric check and a short program that approximates the physics.
On the \R{l38.n} faster tasks not used in development, a Bayesian optimiser with one reply from either model passes \R{l38.c.astra}\,\% after 100 simulations, while the best of the nine optimisers passes \R{l38.scbo.1000}\,\% after 1,000.
Most of the gain comes from the designs, ranges and reserves; outside development the program and the search steps that use it add \R{ctl.held.100} points (95\,\% interval \R{ctl.held.100.ci}).
An agent in the loop does better: with the full statement and a stated budget of 20 simulations, Astra submits a passing design on all 46 tasks.
On twelve passive devices with a two-dimensional full-wave solver, which we wrote after the method had been fixed, one reply raises the pass rate of the returned designs from 32 to 74\,\% (Astra) or 61\,\% (Sol).
All pass rates come from simulation; no design was fabricated.
\end{abstract}


\maketitle
\hypersetup{pdftitle={PhotonBench: One LLM Call Is Worth a Thousand Simulations in Photonic Design},pdfauthor={Peixuan Yang, Haoran Wang, Zichen Yang, Ziyue Zeng, Hanfan Xie, Suting Hou, Shenjian Zhang, Yiwen Ma, Xinhong Chen, Chun Zhao, Jiaqi Liu}}

\section{Introduction}
\label{sec:intro}

How many simulations is one question to a language model worth?
For the designer of a silicon-photonic device this is a practical matter: the designer picks dimensions and bias, simulates, compares the result with a specification and changes the design.
Numerical optimisers have automated this loop for years, and language-model agents now do it too.
An agent reads the specification in prose, calls the simulator as a tool and decides what to try next.
In recent comparisons, agents found better designs than numerical optimisers under the same budget~\cite{chen2026agenticbbo,khalilian2026metalens}.

The reason for this lead is less clear.
In most comparisons the agent sees more than the optimiser.
It knows that a parameter is a waveguide gap in nanometres and that a failed check concerns a bandwidth, while the optimiser gets a vector and a number.
The agent may lead because it searches better or because it knows more.
The answer matters for the design of tools, because information about a device can also be given to an optimiser, whereas a better search policy cannot.

We introduce \bench{}, a set of 64 silicon-photonic design tasks, and compare agents and optimisers on the 46 that ask for a design, run on a fast simulator and passed our audit.
These tasks range from single rings to thermally controlled links and have up to eight checks each.
In \R{nunseen} of them the grading includes conditions that the solver cannot simulate, such as other temperatures, corners or workloads.
We ask three questions.
How much of the lead remains when both sides receive the same numbers?
On which tasks does the statement make the difference?
And how much of what the statement and the model offer can be handed to a numerical optimiser in one reply, before the first simulation?

\begin{figure}[t]
\centering
\begin{tikzpicture}[
  font=\sffamily\scriptsize, >={Stealth[length=4.5pt]},
  box/.style={draw=black!55, line width=0.5pt, rounded corners=1.5pt, align=center, inner sep=3.5pt, fill=white},
  llm/.style={box, fill=blue!9, draw=blue!55!black},
  opt/.style={box, fill=orange!14, draw=orange!70!black},
  sim/.style={box, fill=black!6},
  flow/.style={->, line width=0.6pt, draw=black!70},
  lab/.style={font=\sffamily\tiny, text=black!65, align=center}]
\node[anchor=west, font=\sffamily\scriptsize\bfseries] at (0,0.95) {(a) Interactive agent};
\node[box] (sa) at (0.95,0) {Design\\task};
\node[llm] (la) at (4.15,0) {Language\\model};
\node[sim] (ma) at (8.05,0) {Simulator,\\visible condition};
\node[box] (da) at (11.05,0) {Submitted\\design};
\draw[flow] (sa) -- node[lab,above]{level \textsf{S}, \textsf{O},} node[lab,below]{\textsf{N} or \textsf{F}} (la);
\draw[flow] ([yshift=3pt]la.east) -- node[lab,above]{designs} ([yshift=3pt]ma.west);
\draw[flow] ([yshift=-3pt]ma.west) -- node[lab,below]{results} ([yshift=-3pt]la.east);
\draw[flow] (la.south) -- ++(0,-0.3) -| (da.south);
\begin{scope}[yshift=-2.50cm]
\node[anchor=west, font=\sffamily\scriptsize\bfseries] at (0,1.3) {(b) One call and an optimiser};
\node[box] (sb) at (0.95,0) {Statement,\\data files};
\node[llm] (lb) at (2.85,0) {Language\\model};
\node[box, align=left, fill=blue!3, draw=blue!55!black] (rb) at (5.42,0) {\textbf{Physics sketch}\\program with open constants\\[2pt]\textbf{Conditions}\\[2pt]\textbf{Designs, ranges, reserves}};
\node[opt, align=left] (ob) at (8.72,0) {\textbf{Optimiser}\\fits the constants\\models the rest (GP)\\margin: the larger of\\reserve and prediction};
\node[box] (db) at (11.05,0) {Best-ranked\\design};
\node[sim] (mb) at (8.72,-1.55) {Simulator, visible condition};
\draw[flow] (sb) -- (lb);
\draw[flow] (lb) -- (rb);
\draw[flow] (rb) -- (ob);
\draw[flow] (ob) -- (db);
\draw[flow] ([xshift=-6pt]ob.south) -- node[lab,left]{designs} ([xshift=-6pt]mb.north);
\draw[flow] ([xshift=6pt]mb.north) -- node[lab,right]{signed misses} ([xshift=6pt]ob.south);
\end{scope}
\node[sim, fill=black!14, minimum height=3.1cm, align=center] (g) at (13.0,-1.28) {Grader\\[3pt]all graded\\conditions};
\draw[flow] (da.east) -- (g.west |- da.east);
\draw[flow] (db.east) -- (g.west |- db.east);
\end{tikzpicture}
\caption{The two ways of using a language model that we compare.
(a) The model stays in the loop and decides what to simulate next; we control how much of the problem it sees (levels \lev{S} to \lev{F}).
(b) The model is asked once. A numerical optimiser uses its reply, which includes a program that approximates the physics (GP: Gaussian process).
Both have the same budget of simulations and the same grader, which on some tasks also applies conditions that neither can simulate.}
\Description{Two block diagrams. In the first, a design task goes to a language model at levels S to F, which exchanges designs and results with a simulator and submits a design. In the second, statement and data go to a language model, which writes a physics sketch with open constants, conditions, designs, ranges and reserves; an optimiser uses them with the simulator and returns the best-ranked design. A grader that applies all graded conditions receives both designs.}
\label{fig:overview}
\end{figure}
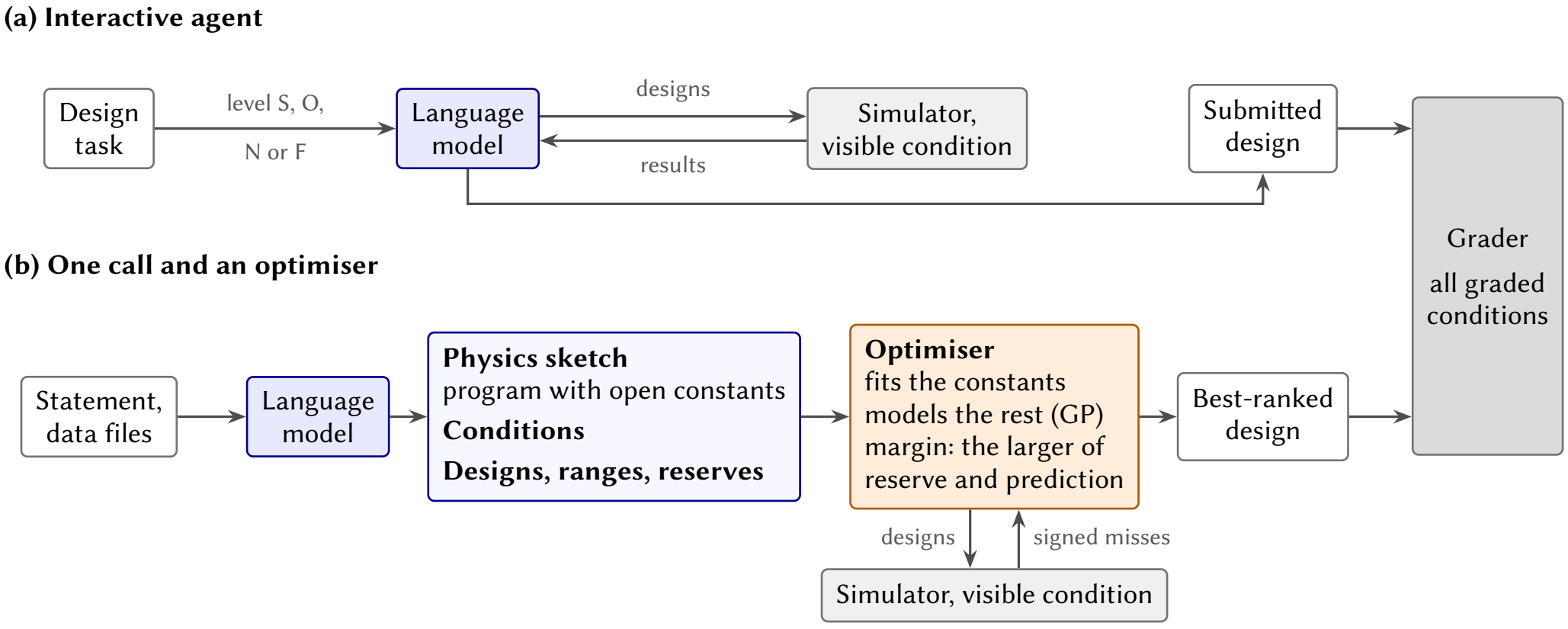

\paragraph{Controlled comparison.}
We run three GPT models on all 46 tasks and Gemini 4 Hydrogen on \R{hy.n} of them, next to nine numerical optimisers, each with up to 100 simulations (Figure~\ref{fig:overview}a, Section~\ref{sec:info}).
At the lower two of four levels of information an agent gets the same anonymous numbers as an optimiser.
At the third it gets names, targets and raw values, and at the fourth also the full statement and data.
With one anonymous number per check, GPT-6.2 Sol and GPT-6.3 Astra pass \R{a.sol.O.100} and \R{a.astra.O.100}\,\% of the tasks, and the smaller GPT-6 Luna \R{a.luna.O.100}\,\%.
The best of the nine optimisers passes \R{bestO.100}\,\% (\R{str.max}\,\% in a four-start variant tested later with three seeds, two on slow tasks).
With the full statement Sol and Astra reach \R{a.sol.F.100} and \R{a.astra.F.100}\,\%, and they pass every task with the designs that they choose to submit.
Most of this increase comes from the \R{nunseen} tasks with unseen conditions; on the other \R{nseen} the two models pass \R{open.a.sol.O.100} and \R{open.a.astra.O.100}\,\% from anonymous numbers alone.
The result of an agent also depends on the budget that it is told.
Runs with a stated budget of 20 pass more tasks after 20 simulations than runs with a budget of 100 at the same point (Section~\ref{sec:inforesults}).

\paragraph{One call before the search.}
We then ask a model once, before any simulation, to write down what it knows about the task (Figure~\ref{fig:overview}b, Section~\ref{sec:sketch}).
It returns designs, parameter ranges, a reserve for every numeric check and a \emph{physics sketch}, a short program that approximates every check and leaves uncertain constants open.
A Bayesian optimiser fits the constants to its simulations and uses the program as the trend of its surrogate models.
The program also predicts how each check changes from the visible condition to the unseen ones, and the optimiser keeps this change, or the reserve if that is larger, as a margin.
On the 38 tasks that played no part in development, one reply from Astra raises the pass rate of the optimiser from \R{held.c.none.100} to \R{held.c.astra.all.100}\,\%.
Most of the gain comes from the designs, ranges and reserves, which published optimisers can use as well.
One reply does more than a tenfold budget: on the \R{l38.n} faster ones of these tasks SCBO (scalable constrained Bayesian optimisation~\cite{eriksson2021scbo}), the best of the nine optimisers, passes \R{l38.scbo.1000}\,\% after 1,000 simulations, and our optimiser with one reply from Sol or Astra \R{l38.c.astra}\,\% after 100 (Section~\ref{sec:simulations}).
We count simulations here, not time: a reply takes about three minutes, so a call saves time only if a simulation takes longer than about two seconds (Section~\ref{sec:sketchresults}).

The margins matter where conditions are unseen: on the \R{ms.held.tasks} faster tasks of this kind outside development, the pass rate falls by \R{ab.pool.all-robust.100.heldu} points without them, averaged over Sol and Astra (95\,\% interval \R{ab.pool.all-robust.100.heldu.ci}).
With the stated reserves alone, one number per numeric check, it does not fall; the predicted changes add nothing measurable to them.
Averaged over Sol and Astra and over two ways to start the search, the program adds \R{ctl.mainsk.100} points after 100 simulations on all tasks, but only \R{ctl.held.100} outside development (\R{ctl.held.100.ci}), so its value for new tasks remains open.
An agent that has the statement and may stay in the loop does better: told that it has only 20 simulations, Astra submits a passing design on all 46 tasks, while the optimiser with one reply from Astra returns one on \R{c.astra.all.100}\,\% of them after 100.
One call is therefore of interest where the model cannot be called during the search, for example because simulation results must not leave the site.

\paragraph{Unseen conditions and other tasks.}
More simulations replace only a part of the information in the statement.
With 1,000 simulations SCBO passes \R{l.u.scbo.1000}\,\% of \R{l.nu} tasks with unseen conditions, and our optimiser with one reply from Astra passes \R{l.u.c.astra}\,\% of them with 100.
On 12 of the \R{nunseen} tasks the other conditions could be simulated.
There SCBO does best if it simulates them for every design, and passes \R{corn.equal}\,\% with 100 simulations in total.
After one reply the search can stay at the visible condition: with a check of at most four finished designs, within the same total budget, it passes \R{v.main.sol.equal}\,\% (Sol) and \R{v.main.astra.equal}\,\% (Astra) (Section~\ref{sec:simulations}).
Finally we repeat the comparison on twelve passive devices with a two-dimensional full-wave solver, which we wrote after the method had been fixed (Section~\ref{sec:fullwave}).
There one reply raises the pass rate of the designs that the optimiser returns after 100 simulations from 32 to 74\,\% (Astra) or 61\,\% (Sol), and the designs that the two interactive agents submit with the full statement pass in 88\,\% of the runs.

The paper contributes \bench{}, a set of photonic design tasks with independent numerical checks of its simulator (Section~\ref{sec:testbed}); a controlled comparison in which agents and optimisers first receive the same anonymous numbers; and an optimiser that uses one reply of a model, including a program that the model writes, with controls that measure what each part adds, together with the prompts, replies, simulation records and analysis scripts of all runs.

\section{Related Work}
\label{sec:related}

\subsection{Language Models in Circuit and Photonic Design}

Language models write and repair hardware descriptions, drive tool flows and set tuning directives.
He et al.~\cite{he2025survey} survey this work, and several recent studies in \emph{ACM Transactions on Design Automation of Electronic Systems} (TODAES) belong to it~\cite{pinckney2025revisiting,collini2025c2hlsc,yao2025hls,shi2025amsnetkg,lu2026autoeda}.
In analogue sizing the model usually works together with a numerical optimiser.
ADO-LLM~\cite{yin2024adollm} starts from designs written by the model and then adds proposals from the model to those of a Gaussian process in every batch.
LEDRO~\cite{kochar2025ledro} and AutoSizer~\cite{yu2026autosizer} let the model narrow the ranges between rounds of search.
TopoSizing~\cite{wei2026toposizing}, LLM-USO~\cite{somayaji2026llmuso} and TRACE~\cite{zhang2026trace} use it to start and steer Bayesian optimisation.
RFAmpDesigner~\cite{rfamp2026} guides the sizing of radio-frequency amplifiers at two levels.

A recent special issue of TODAES is devoted to design automation for photonic computing systems~\cite{gu2026special}, including inverse lithography for manufacturable devices and multi-channel tensor-core architectures~\cite{zhou2026prism,skylight2026}.
PICBench~\cite{wu2025picbench} checks netlists written by language models by simulating them.
PCFBench~\cite{pcfbench2026} tests vision-language models on 26 tasks about photonic crystal fibres, from reading a geometry to design decisions.
PhIDO~\cite{sharma2025phido} and PICopilot~\cite{jiang2026picopilot} turn requests into layouts and scripts.
PICasso~\cite{vungarala2026picasso} combines a model with a local numerical search and evaluates the combination on 36 parameterised design tasks.
Kharel et al.~\cite{kharel2026transmitter} let an agent design a transmitter with multiphysics tools.
The outcome in these papers is a correct netlist, a finished layout or a simulated figure of merit of the whole system.
PICasso also measures what each stage of its pipeline contributes; one stage adds design knowledge to the prompt.

\subsection{Agents Compared with Numerical Optimisers}

Several studies compare the two under a common budget, and some also vary what the agent sees.
AgenticBBO-Bench~\cite{chen2026agenticbbo} covers 77 single-objective tasks from five problem families.
Its agents beat the best numerical method in four of these families.
In smaller tests names raise their score, and handing the search to the Bayesian optimiser TuRBO~\cite{eriksson2019turbo} after a first phase led by the agent gives almost the same score as keeping the agent to the end.
Sharan et al.~\cite{sharan2026architecture} give one agent the 15 named parameters of a graphics processor and another the same parameters as normalised variables, with unnamed counters and constraint values.
The first finds faster designs with fewer simulations, and a critic recovers most of the difference for the second.
Wang~\cite{wang2026labels} calibrates a flow simulation with a model whose diagnostics are labelled, anonymised, removed or misleading.
With labels the median error after five evaluations is 21.9 times lower than in the other settings taken together, and 4.7 times lower after ten; after fifteen no difference is left.
Battery-Sim-Agent~\cite{chen2026battery} removes structured feedback, domain knowledge and memory in turn on eight battery-fitting cases.
Khalilian et al.~\cite{khalilian2026metalens} give agents and four other methods 160 proposals each for metalens design.
The agent with physics guidance in its prompt leads in all ten seeds, in one of them by less than the disagreement between two solvers; without the guidance the result does not change detectably.
Xu et al.~\cite{xu2026optical} separate gains in a visible score from gains in the physical quantity behind it.
Gupta et al.~\cite{gupta2025llmbo} find that their model does as well with shuffled experimental results as with the true ones, a warning that success alone does not show what a model uses.

We build on these designs.
What differs here is the setting: many tasks with several constraints from one engineering field, numerical optimisers that receive the same number for every constraint as the agent and, on some tasks, a separate grading at conditions that were not available during the search.

\subsection{Asking a Model Before the Search}

Several methods query a model before the search.
Table~\ref{tab:once} lists the closest ones.
LLAMBO~\cite{liu2024llambo} starts Bayesian optimisation from points that a model proposes and tests how the description of the problem changes them.
HapBO~\cite{giroux2026hapbo} compiles one reply into a weight on the acquisition function.
SKIP-BO~\cite{park2026skipbo} elicits length scales for the kernels.
BBOWP-Bench~\cite{yamada2026bbowp} asks for variables, bounds and a solver; the models choose different solvers for small and for large budgets.
HarBO~\cite{yu2026harbo} asks in three calls for a search space, pseudo-data, a prior mean and a kernel, and in a setting with changing context once more per step.
Improving Bayesian optimisation with knowledge from a model before the search is therefore established.

\begin{table}[t]
\caption{Methods in which a language model prepares or guides a numerical search. ``Calls'' is per task unless stated otherwise, as described in each paper. The last column says whether the reply is used to protect a design at graded conditions that cannot be simulated.}
\label{tab:once}
\footnotesize
\setlength{\tabcolsep}{3.6pt}
\begin{tabular}{@{}>{\raggedright\arraybackslash}p{0.92in}>{\raggedright\arraybackslash}p{1.08in}>{\raggedright\arraybackslash}p{1.45in}>{\raggedright\arraybackslash}p{1.22in}c@{}}
\toprule
Method & Calls & The model returns & Used as & Unseen \\
\midrule
LLAMBO~\cite{liu2024llambo} & before the search and in every iteration & starting points, predictions, candidates & start, surrogate and sampler & no \\
HapBO~\cite{giroux2026hapbo} & 1, up to 4 repairs & typed beliefs about good regions & weight on the acquisition function & no \\
SKIP-BO~\cite{park2026skipbo} & 21 (7 in each of 3 runs) & length scales of the variables & prior of the kernels & no \\
HarBO~\cite{yu2026harbo} & 3 before the search; 1 more per step with context & search space, pseudo-data, prior mean, kernel & parts of the surrogate & no \\
LIMBO~\cite{hou2026limbo} & 1 after the first observations, then 1 per observation (none in its fixed variant); repairs & mechanism functions as code & terms of the surrogate, next to a residual process & no \\
NEMESIS2.0~\cite{ghosh2026nemesis} & several, once per circuit & performance equations & predicts the performance during sizing & no \\
Bujana and Karsilayan~\cite{bujana2026equations} & 1 per round & sizing program & sizes the circuit directly & no \\
\midrule
This paper & 1, no repair & designs, ranges, reserves, physics as code with open constants & start and region; trend of the surrogate; margins & yes \\
\bottomrule
\end{tabular}
\end{table}

Other work asks for equations.
In LLM-SR~\cite{shojaee2025llmsr} a model proposes program skeletons whose constants are fitted to data, with the aim of discovering a law.
LIMBO~\cite{hou2026limbo} is the closest method.
A model reads the task and the first observations and writes mechanism functions, a Bayesian linear model learns their coefficients together with a Gaussian process for the residual, and the functions are revised after every further observation or, in one variant, kept as they were first written.
LIMBO models a single objective and learns the weight of each function.
NEMESIS2.0~\cite{ghosh2026nemesis} has a model write performance equations for an analogue circuit, checks them against SPICE and then sizes the same circuit for many specifications.
Bujana and Karsilayan~\cite{bujana2026equations} let a model write a sizing program and recalibrate it after every round of simulation.
Han et al.~\cite{han2026mfbo} turn pairwise judgements of a model into the correction between a cheap and an accurate simulator and calibrate it with accurate data.

\subsection{Approximate Models and Unseen Corners}

Using a cheap model to guide an expensive one has a long history in design automation.
Space mapping~\cite{bandler1994space} aligns a coarse electromagnetic model with a fine one and optimises on the coarse model.
Kennedy and O'Hagan~\cite{kennedy2001calibration} calibrate a computer model by fitting its constants together with a Gaussian process for its remaining error, and Ziatdinov et al.~\cite{ziatdinov2022physics} do the same with a structured physical model as the mean of the process in active learning.
Our Equation~\eqref{eq:trend} has this additive form with point estimates of the constants.
Additive corrections that anchor a cheap model at a point where the truth is known are standard in multifidelity optimisation~\cite{eldred2006corrections}, and Equation~\eqref{eq:shift} is such a correction across operating conditions.
What we test is a combination.
A model writes an approximation of all checks before it has seen a simulation, its constants are fitted at the visible condition only, and its predicted change between conditions, where it exceeds the reserve, becomes a margin that depends on the design.

Variation-aware methods such as GLOVA~\cite{glova2025} and PVTSizing~2.0~\cite{kong2026pvtsizing} choose which corners to simulate in each iteration.
Bogaerts et al.~\cite{bogaerts2019layout} show for photonic filters that a design which meets its specification nominally can still have a low yield under fabrication variation, and Gao et al.~\cite{gao2024selecting} select robust photonic designs among candidates of an inverse-design method.
We look at the case in which some graded conditions are described but cannot be simulated during the search.
Section~\ref{sec:corners} also reports what a solver achieves when it may simulate them.

\section{Testbed}
\label{sec:testbed}

\subsection{Tasks}
\label{sec:tasks}

\bench{} is a set of 64 silicon-photonic design tasks in eight groups, and \pharos{} is the design-automation engine on which the tasks run.
Neither has been published before, and both belong to the material that will be released with the published version of this paper.
The tasks range from the geometry of one ring resonator to a routed multi-channel chip and an optical link under thermal control.
Each task is a frozen record.
It holds a statement in prose, a set of editable parameters with types and ranges, fixed context values, a starter design that fails, and a list of checks.
A check compares one output of the simulator with a target, for example ``3\,dB bandwidth at least 50\,GHz'' or ``worst crosstalk at most $-25$\,dB''.
Some checks are yes/no conditions such as ``the design rules are clean''.
A few tasks ask for the smallest, cheapest or tightest value of something; their records turn this into a limit or a yes/no check, so all tasks have the same form.
A design passes a task only if it meets every check at every graded condition.
We give no partial credit.

The models in \pharos{} are compact or semi-analytical (Table~\ref{tab:tasks}), and the median simulation takes 25\,ms on a laptop.
The short run time lets us repeat every experiment, grade every design that a solver tried, and give an optimiser a thousand simulations per task.
A pass means that a design meets its specification under these models.
It says nothing about fabricated silicon.
The tasks were written with the help of a language model, Claude Opus 5.5.
The controlled runs of this study therefore use no model of that vendor.

\begin{table}[t]
\caption{The 46 study tasks by group: what the simulator models and leaves out, the numbers of tasks, free dimensions and checks, and the tasks with graded conditions that cannot be simulated (``unseen''). None of the tasks calls a full-wave or semiconductor-process solver.}
\label{tab:tasks}
\footnotesize
\setlength{\tabcolsep}{3.2pt}
\begin{tabular}{@{}>{\raggedright\arraybackslash}p{0.72in}>{\raggedright\arraybackslash}p{1.92in}>{\raggedright\arraybackslash}p{1.16in}cccc@{}}
\toprule
Group & What is modelled & Main simplification & Tasks & Dim. & Checks & Unseen \\
\midrule
A\enspace Device physics & Ring, interferometer and coupler geometry, dispersion with temperature, depletion in PN junctions, charge in MOS capacitors & Effective-index and scalar modes, abrupt junctions & 7 & 2--12 & 3--5 & 1 \\
B\enspace Electro-optic link & Pattern waveforms through a ring modulator and receiver with shot, thermal, amplifier and laser noise; equaliser; power and energy budget of chiplet links & Gaussian noise added to a noise-free waveform & 7 & 4--9 & 2--7 & 1 \\
C\enspace 200G transmitter & Travelling-wave modulator, four-port package, return-loss mask, four-level eye closure with equalisers & Package networks are synthesised, not measured & 7 & 1--9 & 2--4 & 3 \\
D\enspace Arrays & Weight banks and channel arrays with leakage, finite-volume heat flow, process Monte Carlo, heater tuning & No direct optical coupling between neighbouring rings & 7 & 3--12 & 2--5 & 4 \\
E\enspace Layout, routing & Generated layouts of ring arrays with design-rule check; link margin at process corners, energy, heater power and tuning yield & Analytical link model, no electromagnetic extraction & 5 & 6--9 & 6--8 & 0 \\
G\enspace Calibration & Constants of thermal networks, couplers, heaters and junctions from sweeps; prediction of held-out data & Data are model output plus noise and drift & 5 & 2--6 & 1--2 & 5 \\
H\enspace System & Optical routers over temperature, thermal locking, traffic with varying activity & Steady-state optics, linear thermal response & 6 & 2--7 & 2--4 & 4 \\
I\enspace Sign-off & Add-drop ring with couplers from a calibrated table; bound on the locking error of a $16\times16$ weight bank & Ring models of groups A and D, locking error as slow jitter & 2 & 2--4 & 3--5 & 1 \\
\midrule
All & & & 46 & 1--12 & 1--8 & 19 \\
\bottomrule
\end{tabular}
\end{table}

This paper asks how a solver finds a design, so we keep the tasks in which the answer is a design and the simulator can be called freely.
We leave out 18 tasks.
Nine have no simulator or ask for a list of items, and five ask for a go/no-go verdict.
Two tasks that route the wiring of a chip in the style of PICELF~\cite{jiang2025picelf} need up to two minutes per simulation.
Our audit excluded four tasks (Section~\ref{sec:audit}): two more, and two that are among the first 14.
This gives \emph{46 study tasks}: 10 at the lowest of three difficulty levels, 27 at the middle level and 9 at the highest.
They have between 1 and 12 free dimensions and between 1 and 8 checks, and eight of them ship data files, such as a simulated sweep with noise from which model constants have to be extracted.
One simulation takes up to 1.4\,s.
The seven tasks with the longest simulations (\task{D7}, \task{E5}, \task{E6}, \task{E7}, \task{H6}, \task{H8} and \task{I6}) make repeated runs expensive.
We use fewer repeats on these \emph{slow} tasks, and the ablation of Section~\ref{sec:sketchresults} leaves them out and uses the other 39.
Appendix~\ref{app:tasks} lists all 46.
The letters of the groups are those of the benchmark, which has no group F.

\subsection{Visible and Graded Conditions}
\label{sec:conditions}

In \R{nseen} of the 46 tasks the simulator shows exactly what is graded.
In the other \R{nunseen} it does not.
There the solver can simulate only the visible condition $c_0$, and the grader uses a set $\mathcal{C}$ of conditions, some or all of which differ from $c_0$.
Write $g_j(x,c)\le 0$ if design $x$ meets check $j$ at condition $c$, $g$ for the vector of all $g_j$, and $\mathcal{X}$ for the set of allowed designs.
The task is to find
\begin{equation}
  x\in\mathcal{X}\quad\text{such that}\quad g_j(x,c)\le 0\quad\text{for all checks } j \text{ and all } c\in\mathcal{C},
  \label{eq:problem}
\end{equation}
while only $g(x,c_0)$ can be computed.
There is no objective to trade against the checks in~\eqref{eq:problem}.
In the terms of circuit sizing, $c_0$ is the nominal corner and $\mathcal{C}$ holds the sign-off corners.

The \R{nunseen} tasks withhold different things.
The graded conditions are process or package corners in four of them, temperatures in two, workloads in two, and further draws of random fabrication errors in four.
A tool with full access could simulate these 12 at the cost of three to six simulations per design, and Section~\ref{sec:corners} tests what a solver gains from that.
In the remaining seven the truth itself is held back, for example a sweep that a calibrated model has to predict.
All \R{nunseen} statements say that more is graded than \tool{simulate} shows.
Fourteen of them give the further conditions as a list, a range or a rule, four say only that other random draws will be used, and one mentions held-out cases without describing them.
What a statement does not give are the results at these conditions.

A designer often works in the same way, with a few conditions during the search and the full set of corners and workloads at sign-off.
The split lets us tell two abilities apart.
A solver \emph{finds} a design when the one that we grade meets every check at the visible condition.
This design \emph{holds} when it also passes the grading.
Then
\begin{equation}
  \Pr(\text{pass}) = \Pr(\text{find})\,\Pr(\text{hold}\mid\text{find}) + \Pr(\text{pass, but a visible check is missed}) .
  \label{eq:findhold}
\end{equation}
The last term exists because in 12 of the \R{nunseen} tasks, not the same 12 as above, the visible condition is not itself graded.
In our main runs it is at most 5.3\,\% for any solver after 100 simulations.
The graders of \task{A3} and \task{B2} also tolerate a small miss of one limit (Appendix~\ref{app:record}).

\subsection{Numerical Checks of the Simulator}
\label{sec:trust}

To find errors in the implementation of \pharos{}, we wrote five reference programs that share no code with it (supplementary material).
They cover the parts that the 46 tasks use most: ring-filter spectra, cascaded electrical networks, transmitter and dispersion eye closure for four-level signals (TDECQ), travelling-wave modulators, and thermal crosstalk.
The first four agree with \pharos{} to numerical or statistical precision.
The thermal check differs by up to 1.5\,\% in self-heating because the simulator uses a coarser grid.
We also repeated a comparison with an open-source circuit simulator and one with two fabricated ring resonators whose measured spectra are public~\cite{chrostowski2014impact}.
A ring model fitted to two neighbouring resonances predicts the wavelengths of the resonances one to five places further away with a mean error that grows with the distance from 2 to 20\,pm.
The largest error is 25\,pm, 0.4\,\% of the 6.6\,nm between neighbouring resonances.
The widths of the measured resonances scatter from one resonance to the next, and the predicted widths are off by up to 40\,\%.

The first five checks verify independent implementations of the same compact equations rather than their physical accuracy, and none of these checks shows that a passing design would survive fabrication (Section~\ref{sec:limits}).

\subsection{Audit of the Tasks}
\label{sec:audit}

A pass rate near zero can mean that a task is hard or that it is faulty.
In separate runs, 17 models of nine vendors attempted all 64 tasks once each: five GPT, three Gemini and three Claude models, DeepSeek-V4-Pro, GLM-5.4, Kimi-K3.1-Pro, MiMo-V2.6-Pro, MiniMax-M4 and Qwen4-Max.
Four tasks were passed by at most one of them.
We examined each of the four with the grader's own simulator and excluded all of them.
The runs of Kimi-K3.1-Pro came after this audit and fail the same four.
In \task{B8} the answer key says that a specification is infeasible, yet all 17 submitted designs meet it.
\task{I7} grades by a rule that its statement leaves out.
\task{G2} sets an error limit of 20\,pm, but the best fit to the supplied data that we found misses the held-out data by 27.1\,pm.
\task{D1} tests a matrix compiler on three fixed random target matrices; its reference design misses a visible check and, across 40 fresh random matrices, passes less often than any submitted design, so the verdict of the task depends on the three chosen matrices.
We did not change any task, limit or key, except for one control with tighter limits in the supplementary material.

The same runs tell us how difficult the remaining tasks are for current agents.
Each model had one run per task at its highest reasoning effort, with up to 200 tool calls and 30 minutes, limits that it was not told.
Under these limits the 17 models pass between 35 and 46 of the 46 study tasks, 42.6 on average.
Current agents can therefore solve such tasks.
These runs do not show how much of this is due to knowledge or to search, or whether a numerical optimiser would do as well.
The experiments below use fewer models, a stated and enforced budget of simulations, and numerical optimisers as a reference.

\section{Agents and Optimisers with Controlled Information}
\label{sec:info}

\subsection{Four Levels of Information}
\label{sec:levels}

An agent usually sees more than a numerical optimiser and also searches in its own way.
To separate the two, we compare four interfaces to the same simulator, which Table~\ref{tab:levels} defines.
At level \lev{S} (score) the problem is anonymous.
The $d$ parameters are called $x_1,\dots,x_d$ and scaled to $[0,1]$, and each simulation returns a single score.
At level \lev{O} (outcomes) the parameters stay anonymous, but each simulation returns one signed number per check.
At level \lev{N} (names) the solver sees the names, units and ranges of the parameters, the names and targets of the checks, and the raw value of every checked quantity.
At level \lev{F} (full) it sees what the benchmark publishes: the prose statement, the context values, the starter design, the data files and every output of the simulator.

\begin{table}[t]
\caption{What a solver sees at the four levels of information. Every level uses the same simulator, budget and grading.}
\label{tab:levels}
\footnotesize
\begin{tabular}{@{}lcccc@{}}
\toprule
 & \lev{S} & \lev{O} & \lev{N} & \lev{F} \\
 & score & outcomes & names & full \\
\midrule
Anonymous parameters $x_i$, scaled to $[0,1]$ or indexed & \yes & \yes & & \\
Number of checks & \yes & \yes & \yes & \yes \\
One score per design, \eqref{eq:merit} & \yes & & & \\
One signed miss per check, \eqref{eq:miss} & & \yes & & \\
Names, units and ranges of the parameters & & & \yes & \yes \\
Names and targets of the checks, raw value of each check & & & \yes & \yes \\
Statement in prose, context values, starter design, data files & & & & \yes \\
All other outputs of the simulator & & & & \yes \\
\midrule
Numerical optimisers & 4 & 5 & & \\
Agents & 4 & 4 & 4 & 4 \\
\bottomrule
\end{tabular}
\end{table}

Let $y_j(x,c)$ be the simulated value of check $j=1,\dots,J$ for design $x$ at condition $c$, and $\tau_j$ its target.
The \emph{signed miss} is
\begin{equation}
  g_j(x,c) = \pm\frac{y_j(x,c)-\tau_j}{|\tau_j|},
  \label{eq:miss}
\end{equation}
with the plus sign for upper limits and the minus sign for lower limits.
A check is met when $g_j\le 0$, and $g_j=-0.1$ means that 10\,\% of the size of the target is to spare, for example 3\,dB at a limit of $-30$\,dB.
If the target is zero, the miss is measured in units of the checked quantity.
A yes/no check has $g_j=-1$ if it is met and $g_j=1$ if not.
The score at level \lev{S} is
\begin{equation}
  m(x) = \begin{cases}
    \sum_j \log\bigl(1+\max(g_j(x,c_0),0)\bigr) & \text{if some check is missed,}\\
    \max_{j\,\text{numeric}} g_j(x,c_0) & \text{otherwise,}
  \end{cases}
  \label{eq:merit}
\end{equation}
where $c_0$ is the visible condition and $\log$ the natural logarithm.
The score is positive while a check is missed and becomes the negative of the smallest margin once all checks are met; without a numeric check it is then zero.
Lower is better.
A yes/no check contributes to the sum while it is missed and is ignored once it is met.
On nine tasks the score stays at zero once all checks are met, because a numeric check leaves no room for a margin, such as a count of violations with limit zero, or because all checks are yes/no; the first such design is then kept.

Levels \lev{S} and \lev{O} are the ones that a numerical optimiser can use.
There the agent receives the same information as the optimiser, from the same function, to six significant digits.
Three things are written differently: agents see an integer or an option as its index, a met yes/no check as 0 instead of $-1$, and a message for a design that the simulator rejects (the supplementary material says how the optimisers treat it).
What differs is how they search and what the client of an agent offers between simulations (Section~\ref{sec:solvers}).
From level \lev{O} to level \lev{F} the model, its client and its budget stay the same, while names, raw values, the statement and the data are added, and with them the sentences of the prompt that refer to them.
We measure the effect of these additions together.
Knowledge that a model brings to an anonymous problem, such as how limits are usually set, counts as search here.

\subsection{Solvers}
\label{sec:solvers}

\paragraph{Agents.}
We run four language models: GPT-6 Luna, GPT-6.2 Sol, GPT-6.3 Astra and Gemini 4 Hydrogen, all at high reasoning effort.
Each runs in its vendor's command-line client.
The client offers four tools: \tool{get\_task}, \tool{read\_data} (only at level \lev{F} and only if the task has data), \tool{simulate} and \tool{submit}.
There is no shell, no web access and no direct access to files.
The three GPT models issue tool calls from a small JavaScript cell, so they can compute with the results; Gemini cannot.
An agent may simulate up to ten designs per call.
We tell it the budget, the remaining budget after each call, and that grading may include further conditions, so that it should keep a margin on every check.
The wording is the same at all four levels apart from one paragraph that describes the kind of problem and feedback (the supplementary material gives the prompts).

\paragraph{Numerical optimisers.}
Four optimisers work at level \lev{S}: random sampling, differential evolution (DE)~\cite{storn1997de}, the covariance matrix adaptation evolution strategy (CMA-ES)~\cite{hansen2001cmaes} and TuRBO, a trust-region Bayesian optimiser~\cite{eriksson2019turbo}.
Five work at level \lev{O} and use every check separately:
constrained Bayesian optimisation (cBO)~\cite{gelbart2014unknown} with one Gaussian process per check on the whole box;
SCBO, the constrained version of TuRBO~\cite{eriksson2021scbo};
DE with feasibility rules (DE-FR)~\cite{deb2000constraint};
SLP, sequential linear programming on local linear fits;
and COBYQA, a derivative-free trust-region method with quadratic models~\cite{ragonneau2022cobyqa}.
We wrote compact versions of all but COBYQA, for which we use the published code.
A design that is simulated twice costs two simulations, for optimisers and agents alike.
Appendix~\ref{app:opt} gives the common rules, and the supplementary material the settings and a test on four classical design problems with known optima.
There cBO, SCBO, SLP and COBYQA reach a feasible design within 5\,\% of the best known value in 78 of 80 runs of 198 simulations each.

\subsection{Protocol}
\label{sec:protocol}

\begin{description}[leftmargin=1.2em,itemsep=2pt,topsep=3pt]
  \item[Budget.] Every solver may simulate 100 designs. Agents have 60 minutes. Some optimisers continued to 198 simulations, the limit of an earlier study; we report all at 100.
  \item[Selection.] After $n$ simulations we take the design with the lowest score $m$ among the first $n$ and grade it; a run that stops earlier keeps its last choice. If two designs have the same score, the earlier one counts. This rule is the same for agents and optimisers and uses visible results only. We call the result the \emph{best visible design}. The design that a solver chooses itself is reported separately.
  \item[Grading.] The grader simulates the selected design at all graded conditions. It is deterministic.
  \item[Repeats.] The three GPT models run twice per task and level. Gemini 4 Hydrogen ran once and finished \R{hy.n} tasks at all four levels before the usage limit of our subscription ended the runs; we report it on these tasks only. In two of its runs every call of \tool{simulate} was malformed, and they count as failed. Each of the nine optimisers runs with five seeds, cBO and DE-FR with three; on the slow tasks all nine have two.
  Our optimiser of Section~\ref{sec:sketch} has five seeds without a call, three on the slow tasks, and one per reply; the GPT models write three replies per task and Hydrogen one.
  \item[Statistics.] All rates are means over the repeats of a task and then over the tasks, with equal weight. Intervals are 95\,\% percentile bootstrap intervals: tasks are drawn with replacement at least 10,000 times, repeats stay with their task, and differences are paired by task. Our main claims rest on six differences between the two larger GPT models and a reference: the agent at level \lev{O} against SCBO, the agent at level \lev{F} against level \lev{O}, and one call against none (Section~\ref{sec:sketchresults}). For all six the 99\,\% interval excludes zero as well, and for all six the 95\,\% interval does so if we treat the eight task groups instead of the tasks as independent. All other comparisons are exploratory, including the others in the abstract. The supplementary material gives these intervals and the outcome of the four hypotheses that our plan stated before the main runs.
  \item[Development tasks.] We used eight of the 46 tasks to develop prompts and the method of Section~\ref{sec:sketch}. Results of that method are therefore also given for the other 38 tasks, and the abstract and the conclusion quote the gain from one call on those tasks.
\end{description}
We fixed the software, the prompts and this protocol before the main runs started, and kept a record of every change.
Appendix~\ref{app:record} names the controls that we added later.

\subsection{Results}
\label{sec:inforesults}

\begin{figure}[t]
  \centering
  \includegraphics{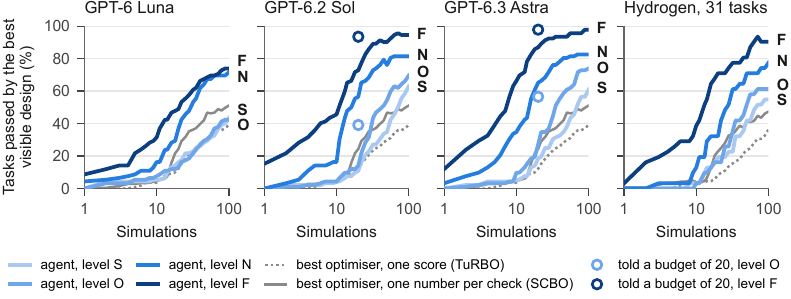}
  \caption{Pass rate of the best visible design against the number of simulations, by level of information (46 tasks, equal weight; \R{hy.n} tasks for Gemini 4 Hydrogen). The curves of the agents are for a stated budget of 100. Open circles are separate runs with a stated budget of 20. Grey lines show, on the same tasks, the numerical optimisers that are best after 100 simulations, with one score (dotted, \R{bestS}) and with one number per check (solid, \R{bestO}).}
  \Description{Four line charts, one per model, with simulations from 1 to 100 on a logarithmic axis and the pass rate from 0 to 100 percent. The curves with the full statement rise first and end highest; the curves with anonymous numbers start near zero and rise after about ten simulations. For Sol, Astra and Hydrogen the curve of level O ends above that of SCBO, for Luna below it.}
  \label{fig:info}
\end{figure}

\begin{table}[t]
\caption{Pass rates in percent by level of information. The best visible design after 20 or 100 simulations is graded. The interval is the 95\,\% interval after 100 simulations. The last four columns are for 100 simulations and split the tasks by whether every graded condition can be simulated; ``find'' is the share of runs that meet every visible check, and ``hold'' the share of these that pass the grading; a few designs pass although they miss a visible check \eqref{eq:findhold}. \textdagger Gemini 4 Hydrogen finished 31 tasks, 12 of them with unseen conditions. On the 31 tasks SCBO passes 47.4\,\% after 100 simulations, and GPT-6.3 Astra passes 64.5, 71.0, 83.9 and 98.4\,\% at the four levels.}
\label{tab:info}
\footnotesize
\renewcommand{\arraystretch}{0.94}
\setlength{\tabcolsep}{4pt}
\begin{tabular}{@{}lccccccc@{}}
\toprule
 & \multicolumn{3}{c}{All 46 tasks} & 27 tasks, & \multicolumn{3}{c}{19 tasks, some unseen} \\
\cmidrule(lr){2-4}\cmidrule(lr){5-5}\cmidrule(l){6-8}
 & 20 sims & 100 sims & interval & all visible & pass & find & hold \\
\midrule
\multicolumn{8}{@{}l}{\emph{Level \lev{S}: one anonymous score}} \\
\quad Random & 5.4 & 17.8 & 9--28 & 23.7 & 9.5 & 25.8 & 32.7 \\
\quad DE & 7.6 & 21.5 & 12--32 & 30.4 & 8.9 & 28.9 & 30.9 \\
\quad CMA-ES & 7.2 & 31.7 & 22--42 & 38.9 & 21.6 & 42.1 & 51.2 \\
\quad TuRBO & 12.2 & 39.1 & 27--52 & 51.5 & 21.6 & 50.0 & 43.2 \\
\quad GPT-6 Luna agent & 16.3 & 43.5 & 32--57 & 57.4 & 23.7 & 60.5 & 39.1 \\
\quad GPT-6.2 Sol agent & 10.9 & 63.0 & 50--76 & 83.3 & 34.2 & 73.7 & 46.4 \\
\quad GPT-6.3 Astra agent & 18.5 & 60.9 & 48--74 & 81.5 & 31.6 & 86.8 & 36.4 \\
\quad Gemini 4 Hydrogen agent\textdagger & 19.4 & 54.8 & 39--71 & 84.2 & 8.3 & 66.7 & 12.5 \\
\addlinespace[2pt]
\multicolumn{8}{@{}l}{\emph{Level \lev{O}: one anonymous number per check}} \\
\quad DE-FR & 9.4 & 25.4 & 16--36 & 31.5 & 16.7 & 36.0 & 46.3 \\
\quad COBYQA & 4.8 & 28.7 & 19--39 & 33.3 & 22.1 & 37.9 & 58.3 \\
\quad SLP & 16.3 & 39.1 & 28--51 & 51.5 & 21.6 & 54.2 & 39.8 \\
\quad cBO & 21.7 & 43.5 & 32--56 & 58.0 & 22.8 & 64.0 & 35.6 \\
\quad SCBO & 24.3 & 51.1 & 38--64 & 66.3 & 29.5 & 69.5 & 42.4 \\
\quad GPT-6 Luna agent & 13.0 & 42.4 & 29--55 & 57.4 & 21.1 & 36.8 & 57.1 \\
\quad GPT-6.2 Sol agent & 14.1 & 69.6 & 57--82 & 92.6 & 36.8 & 78.9 & 46.7 \\
\quad GPT-6.3 Astra agent & 27.2 & 73.9 & 62--85 & 96.3 & 42.1 & 84.2 & 50.0 \\
\quad Gemini 4 Hydrogen agent\textdagger & 16.1 & 61.3 & 45--77 & 84.2 & 25.0 & 75.0 & 33.3 \\
\addlinespace[2pt]
\multicolumn{8}{@{}l}{\emph{Level \lev{N}: names, units, targets}} \\
\quad GPT-6 Luna agent & 37.0 & 71.7 & 60--84 & 85.2 & 52.6 & 76.3 & 69.0 \\
\quad GPT-6.2 Sol agent & 56.5 & 81.5 & 71--91 & 100.0 & 55.3 & 92.1 & 60.0 \\
\quad GPT-6.3 Astra agent & 65.2 & 82.6 & 72--92 & 100.0 & 57.9 & 94.7 & 61.1 \\
\quad Gemini 4 Hydrogen agent\textdagger & 32.3 & 77.4 & 61--90 & 100.0 & 41.7 & 91.7 & 45.5 \\
\addlinespace[2pt]
\multicolumn{8}{@{}l}{\emph{Level \lev{F}: full statement and data}} \\
\quad GPT-6 Luna agent & 48.9 & 73.9 & 62--85 & 87.0 & 55.3 & 84.2 & 62.5 \\
\quad GPT-6.2 Sol agent & 72.8 & 94.6 & 88--99 & 100.0 & 86.8 & 94.7 & 86.1 \\
\quad GPT-6.3 Astra agent & 87.0 & 97.8 & 95--100 & 100.0 & 94.7 & 94.7 & 94.4 \\
\quad Gemini 4 Hydrogen agent\textdagger & 71.0 & 90.3 & 77--100 & 100.0 & 75.0 & 100.0 & 75.0 \\
\bottomrule
\end{tabular}
\end{table}

\paragraph{Anonymous numbers.}
Figure~\ref{fig:info} and Table~\ref{tab:info} show the pass rates.
At level \lev{O}, where agents and optimisers read the same anonymous numbers, GPT-6.3 Astra passes \R{a.astra.O.100}\,\% of the tasks after 100 simulations and GPT-6.2 Sol \R{a.sol.O.100}\,\%.
SCBO, the best of the nine optimisers that we tried, passes \R{o.scbo.100}\,\%.
We picked it after seeing the results, which favours the optimisers.
The differences are \R{d.astra.O-opt} points (95\,\% interval \R{d.astra.O-opt.ci}) and \R{d.sol.O-opt} points (\R{d.sol.O-opt.ci}).
GPT-6 Luna, the smallest of the GPT models, reaches \R{a.luna.O.100}\,\% and has no such lead.
Gemini 4 Hydrogen leads SCBO by \R{d.hyd.O-scbo} points on the \R{hy.n} tasks that it finished, with an interval from \R{d.hyd.O-scbo.ci}.
Behind the same interface Sol and Astra thus do better than our optimisers, and Luna does not.
On the \R{pure.n} tasks with only continuous parameters and numeric checks, where the two sides also share the notation, the differences are \R{pure.d.astra} points for Astra (\R{pure.d.astra.ci}) and \R{pure.d.sol} for Sol (\R{pure.d.sol.ci}).
The gap does not depend on our choice of settings alone.
SCBO with the settings of its original paper, but at most 1,000 candidates, passes 47.6\,\%, and COBYLA, the predecessor of COBYQA, \R{y.cobyla.100}\,\%.
Three other configurations do better than SCBO does in its main runs: our own optimiser without a call (\R{c.none.100}\,\%), its matched setting (\R{same.100}\,\%, Section~\ref{sec:sketchresults}) and SCBO with four starting designs (\R{sm100.b}\,\%, against \R{sm100.scbo}\,\% for SCBO in the same three-seed runs, two on slow tasks).
We added the last two after we had seen the main results.
Astra leads the strongest of them by \R{d.str.astra} points (\R{d.str.astra.ci}) and Sol by \R{d.str.sol} (\R{d.str.sol.ci}).

\paragraph{Added information.}
Changing from level \lev{O} to level \lev{N} raises the pass rates of the three GPT models by \R{d.luna.N-O} (Luna), \R{d.sol.N-O} (Sol) and \R{d.astra.N-O} points (Astra).
Changing from \lev{O} to \lev{F} raises them by \R{d.luna.F-O}, \R{d.sol.F-O} and \R{d.astra.F-O} points (intervals \R{d.luna.F-O.ci}, \R{d.sol.F-O.ci} and \R{d.astra.F-O.ci}).
On the eight tasks with data the GPT models opened the files in \R{dataread} of \R{dataruns} runs.
Luna with the full statement reaches \R{a.luna.F.100}\,\%, the rate of Astra at level \lev{O}.
The two runs of a GPT model on the same task have the same outcome in 86\,\% of the cases at level \lev{O} and in 91\,\% at level \lev{F}.

\paragraph{Budget and kind of task.}
The gap between the levels depends on the budget and on the kind of task.
After 20 simulations Astra passes \R{a.astra.F.20}\,\% of the tasks at level \lev{F} and \R{a.astra.O.20}\,\% at level \lev{O}, because the informed agent proposes good designs at once.
The anonymous agent nearly catches up as it simulates more, but only where it can see what is graded.
On the \R{nseen} tasks whose graded condition can be simulated, the anonymous Astra passes \R{open.a.astra.O.100}\,\% after 100 simulations and the informed one \R{open.a.astra.F.100}\,\%.
On the \R{nunseen} tasks with unseen conditions the figures are \R{unseen.a.astra.O.100} and \R{unseen.a.astra.F.100}\,\%.
There the anonymous agent finds a design that meets the visible checks in \R{find.a.astra.O.100}\,\% of the runs, but only \R{hold.a.astra.O.100}\,\% of these designs hold.
With the full statement \R{hold.a.astra.F.100}\,\% hold.
The names, targets and raw values of level \lev{N} are enough for the first group: there Sol and Astra pass all \R{nseen} tasks in both runs.
On the \R{nunseen} others the step from \lev{N} to \lev{F} raises Sol from \R{unseen.a.sol.N.100} to \R{unseen.a.sol.F.100} and Astra from \R{unseen.a.astra.N.100} to \R{unseen.a.astra.F.100}\,\%.
From level \lev{O} to level \lev{F} the pass rate of Sol rises by \R{split.sol.u} points on the \R{nunseen} tasks and by \R{split.sol.o} on the other \R{nseen}, and that of Astra by \R{split.astra.u} and \R{split.astra.o}. The gains on the two groups thus differ by \R{split.sol.d} (\R{split.sol.ci}) and \R{split.astra.d} points (\R{split.astra.ci}).
Part of this comes from the calibration group~G, in which the anonymous agent does not get the supplied sweeps from which the constants have to be extracted.
Without group~G the gains on the remaining \R{splitg.n} tasks with unseen conditions are \R{splitg.sol.u} and \R{splitg.astra.u} points.
Luna gains about as much on one kind of task as on the other, because at this budget it still fails to find many designs without the statement.

\begin{table}[t]
\caption{Agents with a stated and enforced budget of 20 simulations (one run per task) and of 100 (two runs), and SCBO (five runs, two on the slow tasks), on the 46 tasks. Pass rates of the best visible design after 10 and 20 simulations and of the design that the agent submits at the end of its own budget, in percent.}
\label{tab:budget}
\small
\begin{tabular}{@{}lccc@{}}
\toprule
 & after 10 & after 20 & submitted \\
\midrule
\multicolumn{4}{@{}l}{\emph{46 tasks, anonymous numbers (level \lev{O})}} \\
\quad GPT-6.2 Sol, told 20 & 4.3 & 39.1 & 43.5 \\
\quad GPT-6.2 Sol, told 100 & 4.3 & 14.1 & 69.6 \\
\quad GPT-6.3 Astra, told 20 & 21.7 & 56.5 & 56.5 \\
\quad GPT-6.3 Astra, told 100 & 9.8 & 27.2 & 75.0 \\
\quad SCBO & 4.8 & 24.3 & -- \\
\quad SCBO, four starting designs & 18.3 & 40.2 & -- \\
\addlinespace[2pt]
\multicolumn{4}{@{}l}{\emph{46 tasks, full statement (level \lev{F})}} \\
\quad GPT-6.2 Sol, told 20 & 63.0 & 93.5 & 95.7 \\
\quad GPT-6.2 Sol, told 100 & 45.7 & 72.8 & 100.0 \\
\quad GPT-6.3 Astra, told 20 & 87.0 & 97.8 & 100.0 \\
\quad GPT-6.3 Astra, told 100 & 66.3 & 87.0 & 100.0 \\
\bottomrule
\end{tabular}
\end{table}

\paragraph{Stated budget.}
The prompt of these runs says that 100 simulations are available.
We ran Sol and Astra again with a stated and enforced budget of 20 (Table~\ref{tab:budget}).
The runs that are capped at 20 send smaller batches, \R{bt.main20.astra.O.per_call} instead of \R{bt.main.astra.O.per_call} designs per call for Astra at level \lev{O}, and pass more often at this point: \R{b.sol.O.20} instead of \R{a.sol.O.20}\,\% for Sol and \R{b.astra.O.20} instead of \R{a.astra.O.20}\,\% for Astra.
With the full statement the two pass \R{b.sol.F.20} and \R{b.astra.F.20}\,\%, \R{b.d.sol.F.20} and \R{b.d.astra.F.20} points more than after the first 20 of 100.
The first part of a long run therefore understates what an agent achieves with few simulations.

An optimiser can be prepared for a small budget too.
Our main runs of SCBO begin with $2d+2$ random designs, which on many tasks is most of a budget of 20.
With four starting designs SCBO passes \R{sm.b.20}\,\% after 20 simulations instead of \R{sm.scbo.20}\,\% (five runs per task); after 100 the two versions pass \R{sm100.b} and \R{sm100.scbo}\,\% (the first three runs; on the slow tasks always two).
Compared with SCBO from four starting designs at a budget of 20, Sol at level \lev{O} differs by \R{d.sm.O.sol.20} points (\R{d.sm.O.sol.20.ci}) and Astra by \R{d.sm.O.astra.20} points (\R{d.sm.O.astra.20.ci}).
Web-search agents also need to keep track of their budget to profit from a larger one~\cite{liu2025budget}.

\paragraph{Where the lead arises.}
The lead of Sol and Astra at level \lev{O} is concentrated in tasks that are hard to hit.
On \R{where.common.n} tasks, a different split from the one above, at least one of our random designs, \R{where.nrandom} per task and 396 on the slow ones, meets the visible checks.
There \R{bestO} finds such a design in \R{where.common.find.scbo}\,\% of its runs, and Sol and Astra in \R{where.common.find.astra}\,\%.
On the other \R{where.rare.n} tasks no random design meets them, and the shares are \R{where.rare.find.scbo} (\R{bestO}), \R{where.rare.find.sol} (Sol) and \R{where.rare.find.astra}\,\% (Astra).
The lead also shows on the \R{where.yesno.n} tasks with a yes/no check, which says whether it is met but not how nearly: both agents find a design in every run on them, \R{bestO} in \R{where.yesno.find.scbo}\,\%.
Choosing the optimiser task by task would narrow the gap, but only with hindsight: the best of the nine for every task gives a pass rate of \R{oracle.100}\,\%.

\paragraph{How the anonymous agents search.}
Agents send about nine designs per call.
Sol and Astra use a median of 100 simulations at level \lev{O} and of \R{use.sol.F} and \R{use.astra.F} at level \lev{F}; Luna stops earlier, after \R{use.luna.O} at level \lev{O} and \R{use.luna.F} at level \lev{F}.
Depending on the model and the level, \R{oat.min} to \R{oat.max}\,\% of the first 20 designs change one coordinate of an earlier design and leave the others alone.
Between \R{border.min} and \R{border.max}\,\% of all designs put at least one coordinate on the border of its range, which the Gaussian-process methods rarely propose.
In their messages Sol and Astra also state relations between the anonymous quantities, for example that the third check is the product of the first two parameters; the supplementary material quotes some.
We searched the messages of all 619 main runs at levels \lev{S} and \lev{O} for terms of photonics and circuits and found none; these include five runs of Hydrogen on tasks that it did not finish at all four levels.
The repository of the benchmark was private during all runs, so its tasks and reference designs were not publicly available for training.

\paragraph{Copying the style.}
To see whether the visible steps explain the lead, we wrote an optimiser that copies them: large steps in one parameter at a time, a quadratic surface with interactions for every check, and proposals on the border of the box (RSM, a response-surface method described in the supplementary material).
We adjusted it on the eight development tasks only.
It passes \R{y.rsm.100}\,\% of the tasks, fewer than SCBO, so the visible steps alone do not reproduce the lead.

\paragraph{Computing between simulations.}
The clients of the three GPT models let a model run JavaScript between two tool calls, so an agent could fit a surrogate of its own.
We repeated the \lev{O} runs of Sol and Astra once and kept every program.
In most runs the code only lays out the next designs and prints the results; Sol fitted a model to the results in \R{code.sol.fit} of 46 runs and Astra in \R{code.astra.fit}.
In one run the program of Astra also measured the run time of the simulator, which an optimiser does not see; this run found no design that meets the visible checks.
In the runs without such a fit the two pass \R{code.sol.nofit} and \R{code.astra.nofit}\,\%.
With the code cell disabled, so that a model can do nothing but call the tools, they pass \R{direct.sol} and \R{direct.astra}\,\% in one run per task, against \R{a.sol.O.100} and \R{a.astra.O.100}\,\% in the main runs.
This is still \R{direct.sol.opt} (\R{direct.sol.opt.ci}) and \R{direct.astra.opt} points (\R{direct.astra.opt.ci}) more than SCBO, so the code cell does not explain the lead.

\paragraph{Submitted designs.}
Except in the last column of Table~\ref{tab:budget}, we have so far graded the best visible design of every run.
An agent may submit another one, and at level \lev{F} it usually does.
Sol and Astra each submitted another design in \R{what.astra.F.other} of their 92 runs, always one that they had simulated.
This helps: the submitted designs pass in \R{a.luna.F.sub}\,\% of the runs of Luna and in all runs of Sol and Astra, against \R{a.luna.F.100}, \R{a.sol.F.100} and \R{a.astra.F.100}\,\% for the best visible design.
Most statements name the further conditions, so the agents can give up some visible margin for a design that holds there.
At the anonymous levels the two ways to choose a design give rates within a few points of each other.
The separate runs of 17 models (Section~\ref{sec:audit}) show the same behaviour.
On the \R{nunseen} tasks with unseen conditions, 273 of these runs met the visible checks and submitted an answer within the 200 calls.
The first design that meets the visible checks passes the grading in 65\,\% of them, the best visible design in 78\,\% and the submitted one in 93\,\%.

\section{One Call Before the Search}
\label{sec:sketch}

Section~\ref{sec:info} shows that the task statement is worth most where a design is graded at conditions that a solver cannot simulate.
An interactive agent at level \lev{F} has the statement at hand in every step.
We now ask how much of it can be handed to a numerical optimiser in one reply before the search.

Starting points and parameter ranges are an obvious choice, and Section~\ref{sec:related} lists methods that ask for them.
They say where good designs may lie, but not how a check will change at a condition that cannot be simulated.
We therefore also ask for a margin for every numeric check and for an executable approximation of the physics with its uncertain constants left open.
We call the program a \emph{physics sketch}, after program sketching, where a programmer writes a program with holes and a solver fills them~\cite{solarlezama2006sketching}.
Here the language model writes the approximate program, and the optimiser fits its open constants to simulation results.

\subsection{What the Model Writes}
\label{sec:write}

The model gets the statement of the task, exactly as an agent sees it at level \lev{F}, and is told that a numerical optimiser will use its reply.
It has one reply, no tools and no simulator.
The reply has two parts.
The first is a JSON object with up to five complete designs, a range for every parameter and a \emph{reserve} for every numeric check, that is, the margin to keep at the visible condition so that the design also passes at the graded ones.
It also rates the effect of every parameter on every numeric check, which the method does not use.
The second is a short Python program with three definitions (Figure~\ref{fig:sketch} shows an example):
\begin{itemize}[leftmargin=1.4em,itemsep=1pt,topsep=3pt]
  \item \texttt{model(p, c, k)} returns an approximate value of every checked quantity for a design \texttt{p} at a condition \texttt{c} with constants \texttt{k};
  \item \texttt{CONDITIONS} lists the visible condition first and then the further conditions at which, according to the statement, the design will be graded;
  \item \texttt{CONSTANTS} lists up to twelve physical constants that the statement leaves open, each with a best guess and an interval.
\end{itemize}

\begin{figure}[t]
\begin{lstlisting}[basicstyle=\ttfamily\fontsize{6.5}{7.9}\selectfont,columns=fixed,basewidth=0.52em,keepspaces=true]
CONSTANTS = {                                      # name: [best guess, low, high]
    "ring_round_trip_loss_db":        [0.015, 0.001, 0.12],
    "stage_excess_loss_db":           [0.06, 0.0, 0.35],
    "cross_state_resonance_error_nm": [0.0, -0.10, 0.10],
    "bar_state_resonance_shift_nm":   [-2.25, -4.57, 4.57],  ... }
# At -1.6 V/K the resonance is stationary throughout the sweep.
CONDITIONS = [{"delta_t_k": float(t)} for t in range(13)]        # first: visible; others: graded

def model(p, c, k):
    T = c["delta_t_k"]
    requested = p["bias_v"] + p["bias_v_per_k"] * T
    applied   = min(10.0, max(-10.0, requested))
    shift_pm  = 50.0 * p["bias_v"] + (80.0 + 50.0 * p["bias_v_per_k"]) * T + 50.0 * (applied - requested)
    cross_nm  = p["ring_offset_all_nm"] + 0.001 * shift_pm + k["cross_state_resonance_error_nm"]
    bar_nm    = cross_nm + k["bar_state_resonance_shift_nm"]
    ...                                            # add-drop ring at both detunings, three stages
    return {"bias_saturated": abs(requested) > 10.0,
            "worst_crosstalk_dbc": ..., "worst_insertion_loss_db": 3.0 * stage_loss_db}
\end{lstlisting}
\caption{Part of the sketch that GPT-6.2 Sol wrote for task \task{H3}, shortened by us. The task asks for a ring-based optical router that works in all eight switch states from 0 to 12\,K above nominal, while \tool{simulate} shows the nominal temperature only. The comment on the stationary point is the model's own. A bias slope of $-1.6$\,V/K cancels the thermal drift of 80\,pm/K at a tuning efficiency of 50\,pm/V. Nothing in a simulation at the nominal temperature reveals this.}
\Description{Python listing with a dictionary of constants, a list of thirteen temperature conditions, and a function that computes the resonance shift of a router from bias and temperature.}
\label{fig:sketch}
\end{figure}

\subsection{How the Optimiser Uses It}
\label{sec:use}

Let $s_j(x,c;\theta)$ be the signed miss~\eqref{eq:miss} that the sketch predicts for check $j$, and let $\theta$ be its constants.
Misses can span many decades, so the surrogates and the fit work on $\phi(g)=\operatorname{asinh}(g/0.1)$, which is linear for small misses and logarithmic for large ones.
Predictions are transformed back before they are compared or margins are added.
Table~\ref{tab:sketchsettings} in the appendix lists all settings.

\paragraph{Fitting the constants.}
After the first simulations, and again each time their number has grown by a quarter and by at least six, we fit the constants to the simulated misses at the visible condition:
\begin{equation}
  \hat\theta=\arg\min_{\theta\in\Theta}\;\sum_{x\in B}\sum_{j} \rho\biggl(\frac{\phi\bigl(s_j(x,c_0;\theta)\bigr)-\phi\bigl(g_j(x,c_0)\bigr)}{\sqrt{|B|}}\biggr)
  +\sum_l \rho\Bigl(\lambda\,\frac{\theta_l-\theta_l^0}{w_l}\Bigr) .
  \label{eq:calib}
\end{equation}
The sum over $j$ covers the numeric checks that the sketch predicts.
$B$ holds the best designs so far, $\Theta$ is the box of intervals given by the model, $\theta^0$ the vector of its best guesses, $w_l$ a quarter of the width of interval~$l$, and $\lambda$ a fixed weight.
A constant with a positive interval that spans more than a factor of three is fitted on a logarithmic scale; $\theta_l$, $\theta_l^0$ and the ends of the interval are then logarithms.
The loss $\rho$ grows linearly for large residuals, which limits the influence of designs that the sketch cannot explain.

\paragraph{The sketch as a trend.}
The simulator decides whether a design meets a visible check; the sketch helps to predict results and to set the margins.
We model each check at the visible condition as
\begin{equation}
  \phi\bigl(g_j(x,c_0)\bigr)=\mu_j+a_j\,\phi\bigl(s_j(x,c_0;\hat\theta)\bigr)+u_j(x),\qquad a_j\ge 0,
  \label{eq:trend}
\end{equation}
where $\mu_j$ is a constant and $u_j$ a Gaussian process with a Mat\'ern-5/2 kernel, one length scale per parameter and a centred linear term proportional to $(x-0.5)^\top(x'-0.5)$.
With standardised outputs and mean-centred sketch predictions, the weight $a_j$ is the ridge-stabilised generalised least-squares estimate under that kernel, set to zero if it is negative.
Where the sketch predicts a check well, $a_j$ is close to one and the Gaussian process only has to learn the remainder.
With $a_j=0$ the surrogate is an ordinary Gaussian process, but the designs, the ranges and the margins of the reply stay in force.
Yes/no checks take the values $\pm1$ and use the same regression.

\paragraph{Margins for the unseen conditions.}
The optimiser cannot simulate the further graded conditions, but it can evaluate the sketch there.
The sketch is not accurate enough to replace the simulator.
We use the predicted \emph{change}, the largest increase of the miss relative to the visible condition,
\begin{equation}
  \delta_j(x)=\max\Bigl(0,\;\max_{c\neq c_0}\, s_j(x,c;\hat\theta)-s_j(x,c_0;\hat\theta)\Bigr).
  \label{eq:shift}
\end{equation}
The conditions $c$ are those in the reply, which takes them from the statement; the list of the grader is never used.
If a reply names no further condition, $\delta_j=0$.
Adding this change to the simulated miss is an additive correction of an approximate model, anchored at the one condition where the truth is known~\cite{eldred2006corrections}.
An error of the sketch that is the same at all conditions cancels.
An error in how a check depends on the condition does not, and no simulation at $c_0$ can reveal it.
The optimiser adds the \emph{margin} $r_j(x)=\max\bigl(\delta_j(x),\text{reserve}_j\bigr)$, with both terms capped (Table~\ref{tab:sketchsettings}), to every observed or predicted miss.
The predicted change depends on the design: in the router of Figure~\ref{fig:sketch} it is zero where the resonance does not move with temperature, and it can be large close by.

\paragraph{Ranking.}
Let $V(v)=\sum_j\log(1+\max(v_j,0))$ be the total miss of a vector $v$ of signed misses.
Each design receives one scalar rank value $f$: designs that miss a visible check have $f=100+V(g)+V(g+r)$, designs that meet all visible checks ($V(g)=0$) but miss a margin have $f=V(g+r)$, and designs that also meet every margin have $f=\max_j(g_j+r_j)\le 0$ over the numeric checks (or $0$ if there are none).
Lower $f$ is better: feasible designs come first, then smaller miss with margins, then more room on the tightest numeric check.
The same rank value $f$ is used to choose the next design from predictions, to decide whether a step was a success, and to return the final design.
After every fit the margins can change, so all simulated designs are ranked again.
With $r=0$ the order is that of the score~\eqref{eq:merit}.

\paragraph{Search.}
Algorithm~\ref{alg:sketch} gives the loop.
It first simulates the proposed designs and the best designs of the sketch, fits the constants, and simulates the best designs of the fitted sketch.
Random designs inside the suggested ranges complete the initial set.
Then a trust region around the best design moves through the space.
If the reply has a usable program, every third step is a \emph{global step}: it simulates the best predicted design anywhere in the suggested ranges, which lets the search leave the trust region.
The other steps stay inside the region; half of them simulate the best predicted design and half a Thompson sample, the design that ranks best under one random draw from the surrogates.
The region itself may leave the suggested ranges.

Without a reply the same software runs as a plain constrained optimiser, with a wider first region and without global steps.
We call it the \emph{plain} baseline.
A run with a reply differs in these settings too, so we add a \emph{matched} baseline that has the settings of such a run and lacks only the content of the reply:
it starts from at least ten random designs, uses the narrow first region and global steps, and has no ranges, margins or trend.

\begin{algorithm}[t]
\caption{Search with the reply of one model call}
\label{alg:sketch}
\footnotesize
\begin{algorithmic}[1]
\Require simulator $g(\cdot,c_0)$; budget $n_{\max}$, which ends the search at any line; proposed designs $P$, ranges, reserves and sketch $s$ from one model call; if $s$ is unusable, its steps are left out
\State simulate the designs in $P$ and up to three mutually different best designs of $s(\cdot;\theta^0)$ in the ranges
\State fit $\hat\theta$ by \eqref{eq:calib}; simulate the two best new designs of $s(\cdot;\hat\theta)$ in the ranges
\State if fewer than $2d+2$ designs have been simulated, add random designs inside the ranges up to this number
\State centre a trust region of width $L=0.4$ at the best-ranked design
\For{$k=0,1,\dots$ until $n_{\max}$ designs have been simulated}
  \State fit one surrogate \eqref{eq:trend} per check; margins $r_j$ from \eqref{eq:shift} and the reserves
  \State \textbf{if} $k\bmod 3=2$ and $s$ is usable: $x\gets$ best predicted design in the ranges
  \State \textbf{else}: $x\gets$ Thompson sample ($k$ even) or best predicted design ($k$ odd) in the region
  \State simulate $x$; when due, refit $\hat\theta$ and rank all designs again
  \State if the refit makes another design the best, centre the region there, reset both counts, $L\gets\max(L,0.1)$
  \State else, if $x$ clearly beats the centre (Table~\ref{tab:sketchsettings}), count a success and centre at $x$; if not, a failure
  \State double $L$ after 3 successes in a row, up to 1.6; halve it after $\max(4,d)$ failures in a row
  \State if $L\le 2^{-8}$, restart with $2d+2$ random designs and width 0.8 centred on the best design since the restart; keep all data
\EndFor
\State \Return the best-ranked simulated design
\end{algorithmic}
\end{algorithm}

\paragraph{Untrusted code.}
The reply contains a program written by a language model, and we treat it as untrusted.
It runs in a sandbox of the operating system that blocks the network and allows writing only to a results folder.
The built-in functions that open files or execute text are removed, and the program can import only \texttt{math}, \texttt{cmath}, \texttt{numpy}, \texttt{functools} and \texttt{itertools}.
The sandbox does not block reading, and the program shares a process with the search.
We therefore searched the source of every program for attempts to read files or to inspect the interpreter and found none.
We did not limit the memory or the run time of a program.
A design, a range or a reserve that is missing or malformed is dropped.
Where the program fails or returns no usable number, for one check or for all, the search goes on without a trend and a predicted change.
Of \R{nspecs} replies, \R{badcode} had an unusable program.

\subsection{Results}
\label{sec:sketchresults}

\begin{figure}[t]
  \centering
  \includegraphics{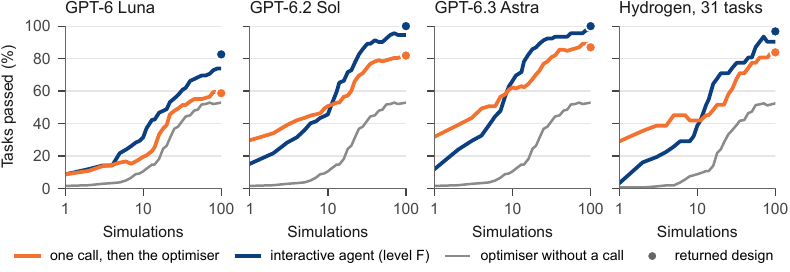}
  \caption{Pass rate against the number of simulations for one call followed by the optimiser, for the interactive agent with the same model at level \lev{F} and a stated budget of 100, and for the optimiser without a call (46 tasks, equal weight; \R{hy.n} tasks for Gemini 4 Hydrogen). The curves grade the design with the lowest visible score (with a call, from the repeated searches of Table~\ref{tab:onecall}), the dots the design that the optimiser returns after 100 simulations or that the agent submits.}
  \Description{Four line charts, one per model, with simulations from 1 to 100 on a logarithmic axis and the share of tasks passed. For the three larger models the curve of one call lies above the curve of the optimiser without a call everywhere; it is above that of the interactive agent during the first simulations and below it at the end.}
  \label{fig:sketchresults}
\end{figure}

\begin{table}[t]
\caption{One call before the search compared with no call and with interactive agents, pass rates in percent. The columns 10, 20 and 100 grade the design with the lowest visible score after that many simulations; for the rows with a call they come from a repeat of the searches (supplementary material), whose returned designs pass in 83.3 (Sol) and 87.7\,\% (Astra) of the runs on the 46 tasks. ``Own'' is the design that a solver returns at the end of the original run: the one that the optimiser ranks first (without a call, the one with the lowest visible score) or that the agent submits. The matched optimiser has all settings of the runs with a reply but no reply. A dash marks simulations beyond the stated budget. \textdagger On the 31 tasks that the interactive runs of this model finished, 25 of them outside development.}
\label{tab:onecall}
\footnotesize
\renewcommand{\arraystretch}{0.94}
\setlength{\tabcolsep}{4pt}
\begin{tabular}{@{}lcccccccc@{}}
\toprule
 & \multicolumn{4}{c}{All 46 tasks} & \multicolumn{4}{c}{38 outside development} \\
\cmidrule(lr){2-5}\cmidrule(l){6-9}
 & 10 & 20 & 100 & own & 10 & 20 & 100 & own \\
\midrule
\multicolumn{9}{@{}l}{\emph{Optimisers without a call}} \\
\quad SCBO & 4.8 & 24.3 & 51.1 & 51.1 & 5.8 & 28.4 & 52.9 & 52.9 \\
\quad our optimiser & 10.6 & 26.4 & 52.9 & 52.9 & 12.8 & 30.4 & 57.4 & 57.4 \\
\quad our optimiser, matched & 8.4 & 29.6 & 55.2 & 55.2 & 10.2 & 34.2 & 58.2 & 58.2 \\
\quad our optimiser, from the starter design & 5.5 & 27.1 & 50.1 & 50.1 & 6.7 & 29.6 & 54.2 & 54.2 \\
\addlinespace[2pt]
\multicolumn{9}{@{}l}{\emph{Our optimiser after one call}} \\
\quad GPT-6 Luna & 19.6 & 39.1 & 60.1 & 58.7 & 21.1 & 42.1 & 62.3 & 61.4 \\
\quad Gemini 4 Hydrogen\textdagger & 41.9 & 51.6 & 83.9 & 83.9 & 48.0 & 52.0 & 80.0 & 80.0 \\
\quad GPT-6.2 Sol & 50.7 & 60.1 & 81.2 & 81.9 & 56.1 & 64.0 & 80.7 & 82.5 \\
\quad GPT-6.3 Astra & 62.3 & 70.3 & 89.1 & 87.0 & 64.9 & 70.2 & 86.8 & 84.2 \\
\addlinespace[2pt]
\multicolumn{9}{@{}l}{\emph{Interactive agents, full statement, told 20 simulations}} \\
\quad GPT-6.2 Sol & 63.0 & 93.5 & -- & 95.7 & 63.2 & 92.1 & -- & 94.7 \\
\quad GPT-6.3 Astra & 87.0 & 97.8 & -- & 100.0 & 89.5 & 97.4 & -- & 100.0 \\
\addlinespace[2pt]
\multicolumn{9}{@{}l}{\emph{Interactive agents, full statement, told 100 simulations}} \\
\quad GPT-6 Luna & 31.5 & 48.9 & 73.9 & 82.6 & 34.2 & 52.6 & 73.7 & 81.6 \\
\quad Gemini 4 Hydrogen\textdagger & 38.7 & 71.0 & 90.3 & 96.8 & 44.0 & 76.0 & 88.0 & 96.0 \\
\quad GPT-6.2 Sol & 45.7 & 72.8 & 94.6 & 100.0 & 51.3 & 75.0 & 94.7 & 100.0 \\
\quad GPT-6.3 Astra & 66.3 & 87.0 & 97.8 & 100.0 & 71.1 & 89.5 & 97.4 & 100.0 \\
\bottomrule
\end{tabular}
\end{table}

\paragraph{Pass rates.}
Table~\ref{tab:onecall} and Figure~\ref{fig:sketchresults} compare the optimiser with and without a call and the interactive agents.
We quote the rates on the 38 tasks that were not used in development.
Without a call the optimiser passes \R{held.c.none.100}\,\% of them after 100 simulations, slightly more than SCBO (\R{held.o.scbo.100}\,\%).
With one call to GPT-6.3 Astra it passes \R{held.c.astra.all.100}\,\%, a gain of \R{six38.astra.all-none} points (95\,\% interval \R{six38.astra.all-none.ci}), and with one call to GPT-6.2 Sol \R{held.c.sol.all.100}\,\%, a gain of \R{six38.sol.all-none} points (\R{six38.sol.all-none.ci}).
These figures are for the design that the optimiser returns; for the design with the lowest visible score the gains are \R{d38m.astra.all-none.100} and \R{d38m.sol.all-none.100} points.
By this second rule the gain is largest early, \R{d38m.astra.all-none.10} points with Astra and \R{d38m.sol.all-none.10} with Sol after ten simulations, when an optimiser without a call has mostly tried random designs.
On all 46 tasks the returned designs gain \R{d.astra.all-none.100} and \R{d.sol.all-none.100} points.
Three replies of the same model to the same task lead to the same outcome on \R{agree.astra.all}\,\% of the tasks for Astra and on \R{agree.sol.all}\,\% for Sol.

A reply also changes how the optimiser starts and steps.
The matched baseline has these settings and no reply.
On the 38 tasks it passes \R{same38.10}, \R{same38.20} and \R{same38.100}\,\% after 10, 20 and 100 simulations, and the plain baseline \R{held.c.none.10}, \R{held.c.none.20} and \R{held.c.none.100}\,\%.
Against the matched baseline a reply from Astra is worth \R{d38m.astra.all-same.10} points after ten simulations and \R{d38m.astra.all-same.100} after 100 for the lowest visible score, so the gain comes from the content of the reply.
The gain also remains against an optimiser that is prepared for a small budget: on all 46 tasks a reply from Astra is worth \R{d.st4.astra.20} points (\R{d.st4.astra.20.ci}) and one from Sol \R{d.st4.sol.20} (\R{d.st4.sol.20.ci}) more than SCBO with four starting designs after 20 simulations.
Starting the plain baseline from the starter design of the statement changes little on average (Table~\ref{tab:onecall}), but single tasks move in both directions, \task{E3} from five passing runs to none and \task{A2} from three to five.

\paragraph{A model in the loop.}
An agent that has the full statement and may stay in the loop does better than the optimiser with one reply.
On all 46 tasks and with a stated budget of 100 simulations, the agent submits a passing design more often than the optimiser returns one, by \R{d.Fsub-own.sol} points with Sol (\R{d.Fsub-own.sol.ci}) and \R{d.Fsub-own.astra} with Astra (\R{d.Fsub-own.astra.ci}).
Even with a stated budget of 20 the agents do better than the optimiser with 100 simulations: they submit passing designs on \R{sub20.sol.F} and \R{sub20.astra.F}\,\% of the 46 tasks, \R{d.F20sub-own100.sol} and \R{d.F20sub-own100.astra} points more (\R{d.F20sub-own100.sol.ci} and \R{d.F20sub-own100.astra.ci}).

\paragraph{Strength of the model.}
With GPT-6 Luna the returned designs gain \R{d.luna.all-none.100} points on the 46 tasks, which cannot be told from zero (\R{d.luna.all-none.100.ci}), and \R{bad.luna} of its \R{nsp.luna} sketches could not be used.
Its replies are weaker from the start: after ten simulations the optimiser passes \R{lo.luna.10}\,\% of the tasks with them and \R{lo.sol.10}\,\% with those of Sol (Table~\ref{tab:onecall}).
The two larger GPT models wrote \R{badcode.big} unusable sketches in \R{nspecs.big} replies.

\paragraph{Unseen conditions.}
On the \R{nunseen} tasks with unseen conditions a call helps the search to find a design (\R{find.c.astra.all.100}\,\% with Astra against \R{find.c.none.100}\,\% without a call) and raises the share of these designs that hold (\R{hold.c.astra.all.100}\,\% against \R{hold.c.none.100}\,\%).

\begin{figure}[t]
  \centering
  \includegraphics[width=\linewidth]{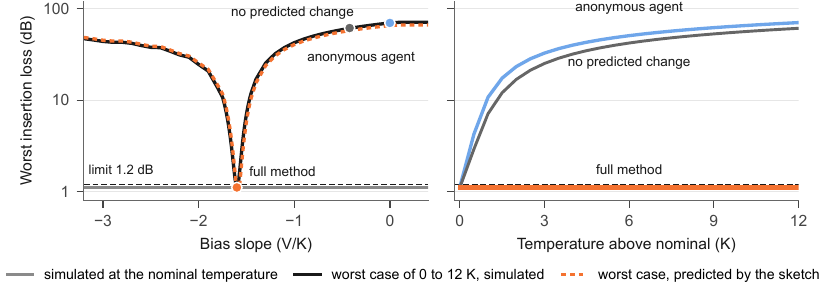}
  \caption{Effect of the predicted change on task \task{H3}, a router for which only the nominal temperature can be simulated; the sketch is that of Figure~\ref{fig:sketch}. Left: insertion loss against the bias slope, all other parameters as in the final design. The simulator shows the flat grey line. The grader uses the black curve, and the fitted sketch predicts it. Right: three designs that look alike at the nominal temperature. The legend belongs to the left chart; ``no predicted change'' is the method with the stated reserves as its only margins.}
  \Description{Two line charts with logarithmic loss axes. The left chart shows a flat line at 1.1 dB for the nominal temperature and a narrow valley at minus 1.6 volts per kelvin for the worst temperature, with the prediction of the sketch on top of it. The right chart shows the loss of three designs from 0 to 12 kelvin; two rise above 50 dB and one stays at 1.1 dB.}
  \label{fig:case}
\end{figure}

Task \task{H3}, one of the development tasks, is an example (Figure~\ref{fig:case}).
The router must work from 0 to 12\,K above nominal, but \tool{simulate} shows the nominal temperature only.
There the slope of the bias voltage with temperature has no effect at all, so every slope looks equally good.
The four main runs of Sol and Astra at level \lev{O} all leave it at zero.
At the nominal temperature their designs reach a crosstalk of $-20.7$\,dB relative to the wanted signal, as good as the designs of the informed agents, but their insertion loss grows from 1.1 to more than 10\,dB when the temperature rises by one kelvin.
The graded loss has a narrow valley at $-1.6$\,V/K, where the tuning cancels the thermal drift; with 9.28\,V at the nominal temperature the bias then falls to $-9.92$\,V at 12\,K above nominal, just inside its limits of $\pm10$\,V.
The simulator uses a linear tuning law, and the statement gives its two coefficients; a real junction would not respond linearly from $-10$ to 10\,V.
The sketch combines the two coefficients, and the optimiser places the design in the valley.
Without the predicted change, with the stated reserves as its only margins, the same optimiser with the same sketch ends at an arbitrary slope of $-0.4$\,V/K, and its design fails.

\begin{table}[t]
\caption{Parts of the method removed or replaced. ``Pass'' is the pass rate in percent after 100 simulations and ``change'' the difference to the full method in points, with its 95\,\% interval over tasks. For each model the last two columns give the change after 10 simulations and the change after 100 on the 15 tasks with unseen conditions. ``Sketch only'' drops the proposed designs, the ranges and the reserves. Variants without the sketch also lack the global steps. The design that the optimiser returns is graded. Inside a block all rows use the same tasks, replies and seeds, but the last two rows replace or distort the reply. Slow tasks are left out.}
\label{tab:ablation}
\footnotesize
\renewcommand{\arraystretch}{0.94}
\setlength{\tabcolsep}{2.6pt}
\begin{tabular}{@{}lcrrrcrrr@{}}
\toprule
 & \multicolumn{4}{c}{GPT-6.2 Sol} & \multicolumn{4}{c}{GPT-6.3 Astra} \\
\cmidrule(lr){2-5}\cmidrule(lr){6-9}
 & Pass & \multicolumn{1}{c}{Change} & at 10 & unseen & Pass & \multicolumn{1}{c}{Change} & at 10 & unseen \\
\midrule
\multicolumn{9}{@{}l}{\emph{All replies: 117 runs per variant on 39 tasks}} \\
\quad full method & 85.5 & & &  & 88.0 & & &  \\
\quad without the sketch & 82.1 & $-3.4$ ($-$9, 2) & $-7.7$ & $-4.4$ & 83.8 & $-4.3$ ($-$13, 3) & $-9.4$ & $-6.7$ \\
\quad without the sketch, SCBO & 77.8 & $-7.7$ ($-$15, $-$2) & $-9.4$ & $-8.9$ & 84.6 & $-3.4$ ($-$11, 4) & $-9.4$ & $-4.4$ \\
\quad proposed designs only & 71.8 & $-13.7$ ($-$23, $-$6) & $-6.8$ & $-22.2$ & 76.9 & $-11.1$ ($-$20, $-$3) & $-13.7$ & $-17.8$ \\
\quad constants not fitted & 85.5 & $0.0$ ($-$4, 4) & $-3.4$ & $0.0$ & 88.9 & $0.9$ ($-$6, 7) & $-7.7$ & $6.7$ \\
\quad no Gaussian process & 76.1 & $-9.4$ ($-$20, $-$1) & $-2.6$ & $-17.8$ & 82.1 & $-6.0$ ($-$15, 1) & $-1.7$ & $-8.9$ \\
\quad stated reserves only & 84.6 & $-0.9$ ($-$5, 3) & $-1.7$ & $-2.2$ & 85.5 & $-2.6$ ($-$9, 2) & $0.9$ & $-6.7$ \\
\quad no margins & 77.8 & $-7.7$ ($-$17, 0) & $-2.6$ & $-24.4$ & 75.2 & $-12.8$ ($-$23, $-$3) & $-4.3$ & $-33.3$ \\
\addlinespace[3pt]
\multicolumn{9}{@{}l}{\emph{First reply only: 39 runs per variant on 39 tasks}} \\
\quad full method & 92.3 & & &  & 87.2 & & &  \\
\quad without the proposed designs & 87.2 & $-5.1$ ($-$13, 0) & $-7.7$ & $-6.7$ & 82.1 & $-5.1$ ($-$15, 5) & $-28.2$ & $0.0$ \\
\quad without the ranges & 87.2 & $-5.1$ ($-$13, 0) & $0.0$ & $-13.3$ & 84.6 & $-2.6$ ($-$8, 0) & $0.0$ & $-6.7$ \\
\quad sketch only & 74.4 & $-17.9$ ($-$31, $-$8) & $-23.1$ & $-20.0$ & 84.6 & $-2.6$ ($-$13, 8) & $-33.3$ & $-6.7$ \\
\quad predicted changes only & 89.7 & $-2.6$ ($-$8, 0) & $-2.6$ & $-6.7$ & 84.6 & $-2.6$ ($-$8, 0) & $0.0$ & $-6.7$ \\
\quad without the sketch, SLP & 74.4 & $-17.9$ ($-$31, $-$8) & $-10.3$ & $-20.0$ & 79.5 & $-7.7$ ($-$21, 3) & $-15.4$ & $-13.3$ \\
\quad without the sketch, $\pi$BO & 84.6 & $-7.7$ ($-$18, 0) & $-10.3$ & $-6.7$ & 87.2 & $0.0$ ($-$13, 13) & $-7.7$ & $0.0$ \\
\quad start from an agent & 66.7 & $-25.6$ ($-$38, $-$13) & $-7.7$ & $-40.0$ & 76.9 & $-10.3$ ($-$21, $-$3) & $-2.6$ & $-20.0$ \\
\quad distorted reply & 53.8 & $-38.5$ ($-$54, $-$23) & $-48.7$ & $-46.7$ & 46.2 & $-41.0$ ($-$56, $-$26) & $-69.2$ & $-46.7$ \\
\bottomrule
\end{tabular}
\end{table}

\paragraph{Contribution of the parts.}
Table~\ref{tab:ablation} removes or replaces parts of the method on the 39 faster tasks and keeps the seeds and, except in its last two rows, the replies.
Without the sketch the optimiser still has the proposed designs, the ranges and the reserves of the same reply, but it takes no global steps.
It then passes \R{ab.sol.all-code}\,\% of the tasks with Sol and \R{ab.astra.all-code}\,\% with Astra, \R{ab.sol.all-code.abs} and \R{ab.astra.all-code.abs} points less than the full method.
Measured from the matched baseline on the same tasks (\R{keep.same}\,\%), a reply is worth \R{keep.sol.full} points with Sol and \R{keep.astra.full} with Astra, and \R{keep.sol.part} and \R{keep.astra.part} of them remain without the sketch.
Published optimisers can use these simpler parts as well.
SCBO reaches \R{ab.sol.scbo+} and \R{ab.astra.scbo+}\,\% with them.
$\pi$BO~\cite{hvarfner2022pibo}, which treats the proposed designs and ranges as a prior for the location of the optimum, reaches \R{ab.sol.pibo+} and \R{ab.astra.pibo+}\,\% with the first reply, against \R{ab.sol.b.full} and \R{ab.astra.b.full}\,\% for the full method.

The proposed designs alone are not enough: without ranges, reserves and sketch the rate falls by \R{ab.sol.designs.abs} and \R{ab.astra.designs.abs} points.
Neither are the first ten simulations of an interactive agent at level \lev{F}: started from them instead of the first reply, the optimiser passes only \R{ab.sol.handoff} and \R{ab.astra.handoff}\,\%.
The margins matter where conditions are unseen.
Without them the rate falls by \R{ab.sol.all-robust.uabs} and \R{ab.astra.all-robust.uabs} points on these tasks; on the others it changes by \R{ab.sol.all-robust.o} and \R{ab.astra.all-robust.o}.
Outside development 16 tasks have unseen conditions, and three of them are slow; on the other \R{ab.pool.all-robust.heldu.tasks} the loss averaged over both models is \R{ab.pool.all-robust.100.heldu} points (\R{ab.pool.all-robust.100.heldu.ci}).
Without the Gaussian process that corrects the sketch the pass rate falls by \R{ab.sol.all-gp.abs} and \R{ab.astra.all-gp.abs} points.
The fit of the constants adds \R{ab.pool.all-fit.10} points after ten simulations (\R{ab.pool.all-fit.10.ci}, both models) and \R{ab.pool.all-fit.100} after 100 (\R{ab.pool.all-fit.100.ci}).
The variant without the fit is the one closest to LIMBO without its updates of the mechanism~\cite{hou2026limbo}.
On the \R{ab.pool.all-code.held.tasks} of the 39 tasks that were not used in development, the losses averaged over both models are \R{ab.pool.designs.100.held} points with the proposed designs only (\R{ab.pool.designs.100.held.ci}), \R{ab.pool.all-robust.100.held} without margins (\R{ab.pool.all-robust.100.held.ci}), \R{ab.pool.all-gp.100.held} without the Gaussian process (\R{ab.pool.all-gp.100.held.ci}) and \R{ab.pool.all-code.100.held} without the sketch (\R{ab.pool.all-code.100.held.ci}).

\begin{table}[t]
\caption{The search with and without a sketch, and with and without random starting designs: pass rates in percent after 10, 20 and 100 simulations and, in the last column, after 100 on the 19 tasks with unseen conditions. The design that the optimiser returns is graded. The rows without a sketch also lack the global steps. Means over Sol and Astra on all 46 tasks, three replies each. The last two rows are differences in points between the first four.}
\label{tab:program}
\footnotesize
\begin{tabular}{@{}llcccc@{}}
\toprule
Reply & Random designs & 10 & 20 & 100 & unseen \\
\midrule
with a sketch (full method) & yes & 57.2 & 66.7 & 84.4 & 71.1 \\
with a sketch & no & 59.4 & 75.4 & 85.1 & 72.8 \\
sketch left out & yes & 50.4 & 64.1 & 81.5 & 67.5 \\
sketch left out & no & 62.7 & 75.0 & 79.0 & 61.4 \\
written without a sketch & yes & 51.4 & 62.7 & 80.1 & 62.3 \\
written without a sketch & no & 51.8 & 75.7 & 81.9 & 64.9 \\
\midrule
\multicolumn{2}{@{}l}{Effect of the sketch, mean of both settings} & $1.8$ & $1.4$ & $4.5$ & $7.5$ \\
\multicolumn{2}{@{}l}{Effect of the random designs, mean of both settings} & $-7.2$ & $-9.8$ & $0.9$ & $2.2$ \\
\bottomrule
\end{tabular}
\end{table}

\paragraph{What the sketch adds.}
The full method first simulates the proposed designs and designs of the sketch, and adds random designs if these are fewer than $2d+2$.
Without the sketch, random designs take the place of its designs.
An early difference between the two may therefore come from the random designs and not from the sketch.
We repeated both variants without random designs, so that the trust region starts right after the designs of the reply.
The first four rows of Table~\ref{tab:program} give the four combinations.
Random designs are a poor use of the first simulations.
Without them the pass rate is \R{ctl.nofill.10} points higher after ten simulations (\R{ctl.nofill.10.ci}) and \R{ctl.nofill.20} after 20 (\R{ctl.nofill.20.ci}); after 100 the difference is \R{ctl.nofill.100} points (\R{ctl.nofill.100.ci}).
Averaged over both settings, the sketch adds \R{ctl.mainsk.10} points after ten simulations (\R{ctl.mainsk.10.ci}), \R{ctl.mainsk.20} after 20 (\R{ctl.mainsk.20.ci}) and \R{ctl.mainsk.100} after 100 (\R{ctl.mainsk.100.ci}); on the \R{ctl.held.tasks} of these tasks that were not used in development the last figure is \R{ctl.held.100} (\R{ctl.held.100.ci}).
We find no clear gain in the first 20 simulations; after ten, the sketch helps only in the setting with random designs.
All these figures count the global steps as part of the sketch.
The matched baseline, which has global steps without any reply, gains 2.3 points over the plain one after 100 simulations ($-1.9$ to $6.4$).
Whether the program helps on new tasks of this kind therefore remains open.

\paragraph{Replies without a program.}
We also asked Sol and Astra for a reply without a program and allowed ten designs instead of five.
Such a reply takes \R{short.sol.sec} and \R{short.astra.sec}\,s instead of \R{u.sol.call.s} and \R{u.astra.call.s}\,s and costs less than half as much (Table~\ref{tab:cost}).
With it the optimiser passes \R{ctl.short.rate.100}\,\% of the tasks after 100 simulations and, without random designs, 81.9\,\%.
The replies with a program are ahead by \R{ctl.all-short.100} (\R{ctl.all-short.100.ci}) and \R{ctl.alltr-short-tr.100} points (\R{ctl.alltr-short-tr.100.ci}), and both intervals include zero.
The two prompts also differ in the number of designs, so this comparison does not isolate the program, but it shows that a user who does not want to run code written by a model still gets most of the gain.

\paragraph{Reserves and predicted changes.}
The margin is the larger of the stated reserve and the predicted change, and the two overlap.
Against the full method the pass rate changes by \R{ab.sol.all-shift.d} (Sol) and \R{ab.astra.all-shift.d} points (Astra) with the reserves alone, and by \R{ab.astra.all-reserve.d} for both with the predicted changes alone (first reply only).
On the \R{ms.held.tasks} faster tasks with unseen conditions outside development the reserves alone are worth \R{ms.held.reserve-none} points against no margins (\R{ms.held.reserve-none.ci}), and the predicted changes add nothing measurable to them (\R{ms.held.own-reserve} points, \R{ms.held.own-reserve.ci}).
Halving, doubling or reversing the predicted changes moves the rate on the faster tasks with unseen conditions by at most \R{sh.max} points (supplementary material).
The margins help while the search runs; in the final choice we see no effect.
On the same \R{ms.held.tasks} tasks the design with the lowest visible score passes as often as the one that the optimiser ranks first (\R{ms.held.low}\,\% for both), \R{ms.held.low-none} points more often than after a search without margins (\R{ms.held.low-none.ci}).

\paragraph{Accuracy of the sketches.}
We compared the sketches with the simulator on designs that no search had chosen, 60 random ones per task and 60 small variations of designs known to pass.
Of the 120 designs of a task, twelve served to fit the constants and the others to judge the prediction.
Before the fit the rank correlation between predicted and simulated misses has a median of \R{q.sol.rho.raw} over all numeric checks for Sol and \R{q.astra.rho.raw} for Astra, after it \R{q.astra.rho.fit} for both.
The median error on the scale of $\phi$ falls from \R{q.sol.err.raw} to \R{q.sol.err.fit} for Sol and from \R{q.astra.err.raw} to \R{q.astra.err.fit} for Astra; close to a limit, an error of 0.25 is 2.5\,\% of the limit.
We also checked how often the margins are large enough.
For pairs of a design and a check whose miss grows at the graded conditions, the margin covers the growth in \R{q.sol.cov.max}\,\% for Sol and \R{q.astra.cov.max}\,\% for Astra, the reserve alone in \R{q.astra.cov.reserve}\,\% for both, and the predicted change alone in \R{q.sol.cov.shift} and \R{q.astra.cov.shift}\,\%.

\paragraph{Less information and wrong information.}
A model that sees only the names, units, ranges and targets writes a weaker reply.
With such a call to Sol the optimiser passes \R{nm.sol}\,\% of the 46 tasks, against \R{nm.sol.full}\,\% with the full statement and data (the first two replies per task).
On the tasks with unseen conditions the rates are \R{nm.sol.u} and \R{nm.sol.ufull}\,\%.
To see what harm a wrong reply does, we distorted the first replies: every proposed design, range and prediction was mirrored and, if the task has more than one parameter, moved to a wrong one.
On the 39 faster tasks the pass rate then falls from \R{ab.sol.allwrong.full} to \R{ab.sol.allwrong}\,\% for Sol and from \R{ab.astra.allwrong.full} to \R{ab.astra.allwrong}\,\% for Astra; the matched baseline passes \R{keep.same}\,\%.

\begin{table}[t]
\caption{Cost of one call and of one interactive run at level \lev{F}, medians over the runs. Tokens are in thousands; input includes cached tokens. The time of a run includes its simulations. ``Cents'' is the mean cost in US cents at list prices of December 2026, cached input at its lower price.}
\label{tab:cost}
\small
\begin{tabular}{@{}lccccccccc@{}}
\toprule
 & \multicolumn{4}{c}{One call} & \multicolumn{5}{c}{Interactive run} \\
\cmidrule(lr){2-5}\cmidrule(l){6-10}
 & input & output & time (s) & cents & input & output & time (s) & cents & tool calls \\
\midrule
GPT-6 Luna & 7.6 & 2.5 & 47 & 0.1 & 98 & 2.5 & 57 & 0.3 & 7 \\
GPT-6.2 Sol & 9.7 & 8.0 & 162 & 8.0 & 182 & 3.1 & 89 & 7.2 & 10 \\
\quad without a program & 9.3 & 2.4 & 52 & 3.3 & & & & & \\
GPT-6.3 Astra & 7.7 & 7.3 & 189 & 29.6 & 161 & 2.1 & 85 & 22.3 & 12 \\
\quad without a program & 7.3 & 2.2 & 55 & 11.5 & & & & & \\
Gemini 4 Hydrogen & 6.4 & 33.4 & 133 & 26.4 & 302 & 28.3 & 133 & 32.8 & 10 \\
\bottomrule
\end{tabular}
\end{table}

\paragraph{Cost.}
Table~\ref{tab:cost} gives tokens and time.
For Sol and Astra one call with a program is not cheaper than a whole interactive run, \R{u.sol.call.usd} against \R{u.sol.F.usd} cents for Sol and \R{u.astra.call.usd} against \R{u.astra.F.usd} cents for Astra, because the model thinks longer and writes a program, while most of the input of an agent is cached.
The call takes \R{u.sol.call.s} and \R{u.astra.call.s}\,s.
With a reply from Astra the optimiser needs \R{eq.astra} simulations to reach the pass rate that it has without a call after 100, and with one from Sol \R{eq.sol}.
If simulations run one after the other, a call therefore saves time when a simulation takes longer than about two seconds on average.
Our optimiser itself needs a median of \R{overhead}\,s of processor time for 100 simulations.

\section{Finding Designs and Passing Unseen Conditions}
\label{sec:simulations}

\subsection{Two Rates}
\label{sec:findhold}

\begin{figure}[t]
  \centering
  \includegraphics{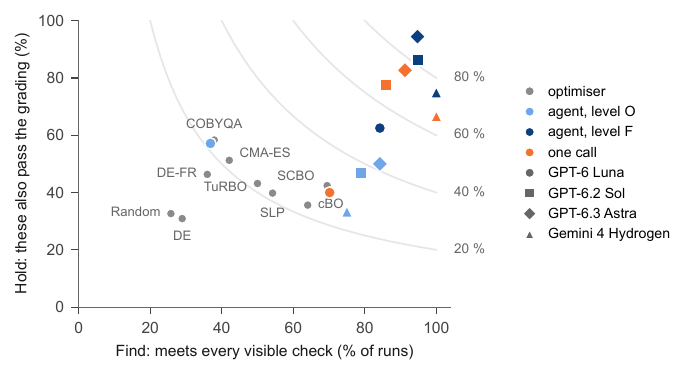}
  \caption{Share of the designs found that hold against the share of runs that find one, on the \R{nunseen} tasks with unseen graded conditions (\R{hy.unseen} for Gemini 4 Hydrogen), after 100 simulations. Along a grey curve the product of the two rates, the probability of meeting both the visible and the graded checks, is constant. The agents and the optimisers without a reply are graded for the best visible design, the optimiser with a reply for the design that it returns.}
  \Description{Scatter chart. Numerical optimisers and anonymous agents lie between 30 and 60 percent on the vertical axis at every find rate. Agents with the full statement and the optimiser with a reply from one of the three larger models lie between 67 and 94 percent.}
  \label{fig:findhold}
\end{figure}

Figure~\ref{fig:findhold} plots the two factors of Equation~\eqref{eq:findhold} against each other for the nine optimisers, the agents at levels \lev{O} and \lev{F}, and the optimiser with one reply.

The numerical optimisers differ widely in what they find, from \R{find.o.random.100}\,\% for random search to \R{find.o.scbo.100}\,\% for SCBO.
They differ less in what holds: of the designs that meet the visible checks, between \R{hold.o.min} and \R{hold.o.max}\,\% pass the grading.
The anonymous agents find more at level \lev{O}, \R{find.a.sol.O.100}\,\% (Sol) and \R{find.a.astra.O.100}\,\% (Astra), but the shares that hold, \R{hold.a.sol.O.100} and \R{hold.a.astra.O.100}\,\%, lie in the same range.
With names and targets \R{hold.a.sol.N.100} and \R{hold.a.astra.N.100}\,\% hold (Table~\ref{tab:info}).
With the full statement or one call the share is between \R{hold.lo} and \R{hold.hi}\,\% for the three larger models.

\paragraph{Robust selection without knowledge.}
An optimiser could protect its design without any knowledge of the conditions, for example by preferring designs whose neighbours are also good.
We tried this on \R{rs.total} runs of SCBO, five on each of the \R{nunseen} tasks; \R{rs.n} of them found a design that meets the visible checks.
In \R{rs.best}\,\% of these \R{rs.n} runs the best visible design passes the grading (\R{hold.o.scbo.100}\,\% in Table~\ref{tab:info}, where the slow tasks have two runs and every task counts equally).
We then fitted one Gaussian process per check to all simulations of a run and chose the design whose worst predicted score among random neighbours is best.
With neighbours within 2\,\% of every range this choice passes in \R{rs.near2}\,\% of the runs and with 5\,\% in \R{rs.near5}\,\%, although \R{rs.any}\,\% of the runs contain a design that would have passed.
Robustness to small changes of the parameters is thus a poor substitute for knowing the conditions.

\paragraph{More simulations.}
We ran SCBO once per task with 1,000 simulations on the \R{l.ntasks} faster tasks.
Its pass rate rises from \R{l.scbo.100}\,\% after 100 simulations to \R{l.scbo.1000}\,\%.
On the \R{l.nu} of these tasks with unseen conditions it rises from \R{l.u.scbo.100} to \R{l.u.scbo.1000}\,\%, and by \R{lu38.d} points on the \R{lu38.n} of them outside development.
On the same \R{l.nu} tasks the designs that the optimiser returns with one reply pass in \R{l.u.c.sol}\,\% (Sol) and \R{l.u.c.astra}\,\% (Astra) of the runs after 100 simulations.
On all \R{l38.n} faster tasks outside development, SCBO rises from \R{l38.scbo.100} to \R{l38.scbo.1000}\,\%, and the optimiser passes \R{l38.c.astra}\,\% after 100 simulations with one reply from either model.
This is \R{k.c.sol.d} points more than SCBO reaches with 1,000 simulations (\R{k.c.sol.ci} for Sol and \R{k.c.astra.ci} for Astra).
SCBO itself passes \R{k.s.sol} (Sol) and \R{k.s.astra}\,\% (Astra) of these tasks after 100 simulations if it gets the designs, ranges and reserves of a reply.
With a reply from the smaller Luna our optimiser passes \R{k.c.luna}\,\%, about as many as SCBO after 1,000.
More simulations at the visible condition help, but they replace only a part of the information in the statement.

\subsection{When the Other Conditions Can Be Simulated}
\label{sec:corners}

The unseen conditions are a rule of the test and not always a limit of the tool.
On \R{corn.n} of the \R{nunseen} tasks the graded conditions are explicit settings of the simulator.
We compare two ways of using them.
The first simulates every condition for every design: SCBO optimises the worst signed miss of every check over all $k$ graded conditions, and one design costs $k$ simulations, with $k$ between \R{corn.kmin} and \R{corn.kmax}.
With 100 simulations in total it passes \R{corn.equal}\,\% of the 12 tasks, against \R{v.main.scbo.first}\,\% when it simulates only the nominal condition; with 100 designs, that is 300 to 600 simulations, it passes \R{corn.designs}\,\%.
Its random starting designs use up a large part of the smaller budget, so we also ran it with four of them; it then passes \R{corn4.equal}\,\%.

The second searches at the visible condition as before and checks only a few finished designs.
After the search up to four designs that meet the visible checks are simulated at the other conditions, in the order of their visible score, until one passes.
Table~\ref{tab:verify} gives the result.
Within the same total budget this check raises SCBO from \R{v.main.scbo.first} to \R{v.main.scbo.equal}\,\%, the agents at level \lev{O} from \R{v.main.O.sol.first} to \R{v.main.O.sol.equal}\,\% (Sol) and from \R{v.main.O.astra.first} to \R{v.main.O.astra.equal}\,\% (Astra), and the optimiser with a reply from Sol from \R{v.main.sol.first} to \R{v.main.sol.equal}\,\%.
It does not replace the information in the statement.
After 100 visible simulations of SCBO, at least one of up to 60 designs would have passed in \R{v.main.scbo.ever}\,\% of the runs, but one of the best four in only \R{v.main.scbo.four}\,\%.
The visible score does not show which design holds.

On these tasks SCBO therefore does better if it simulates every condition of every design.
We did not test methods that choose the conditions to simulate as the search proceeds.
After one reply the search can stay at the visible condition.
With the final check and 100 simulations in total it passes \R{v.main.sol.equal}\,\% (Sol) and \R{v.main.astra.equal}\,\% (Astra), which is \R{v.gain.sol} points (\R{v.gain.sol.ci}) and \R{v.gain.astra} points (\R{v.gain.astra.ci}) more than the better of the two versions of SCBO with all conditions.
On the \R{v.gain38.tasks} tasks outside development the differences are \R{v.gain38.sol} and \R{v.gain38.astra} points.

\begin{table}[t]
\caption{Finishing with a check at the other graded conditions on the 12 tasks where they can be simulated, pass rates in percent. ``None'': the design with the lowest visible score after 100 simulations. ``Same budget'': the search stops after $100-4k'$ simulations, where $k'$ is the number of graded conditions other than the visible one (3 to 5); then up to four designs that meet the visible checks are simulated at these conditions, in the order of their visible score until one passes. A run without such a design fails. ``Four'': the same check added after 100 simulations. ``Any'': at least one of up to 60 designs that meet the visible checks passes. The last two rows simulate every condition of every design, within the same total budget.}
\label{tab:verify}
\footnotesize
\begin{tabular}{@{}lcccc@{}}
\toprule
 & \multicolumn{4}{c}{Final check} \\
\cmidrule(l){2-5}
 & none & same budget & four & any \\
\midrule
SCBO & 38.3 & 41.7 & 40.0 & 68.3 \\
Ours, no call & 40.0 & 51.7 & 50.0 & 70.0 \\
Sol agent, level \lev{O} & 50.0 & 62.5 & 58.3 & 75.0 \\
Astra agent, level \lev{O} & 45.8 & 62.5 & 58.3 & 91.7 \\
One call to Sol & 69.4 & 80.6 & 80.6 & 83.3 \\
One call to Astra & 94.4 & 97.2 & 97.2 & 100.0 \\
Sol agent, level \lev{F} & 83.3 & 91.7 & 91.7 & 100.0 \\
Astra agent, level \lev{F} & 91.7 & 95.8 & 95.8 & 100.0 \\
\midrule
SCBO, all conditions & \multicolumn{1}{c}{--} & 63.3 & \multicolumn{1}{c}{--} & \multicolumn{1}{c}{--} \\
\quad four starting designs & \multicolumn{1}{c}{--} & 61.7 & \multicolumn{1}{c}{--} & \multicolumn{1}{c}{--} \\
\bottomrule
\end{tabular}
\end{table}

\section{A Test on a Two-Dimensional Full-Wave Solver}
\label{sec:fullwave}

The compact models of the testbed evaluate textbook equations, and a language model may recall the same equations.
In that case a sketch would reproduce the simulator, and the results would say little about other simulators.
All 46 tasks also come from one benchmark, and we used eight of them during development.
We therefore repeated the comparison on twelve passive devices with a different kind of simulator.
We froze the algorithm, the prompts and all settings before we constructed the first set of six devices (\task{W1} to \task{W6}).
After we had seen its results, we raised the number of replies per device on this set from three to six and constructed a second set of six (\task{X1} to \task{X6}), to measure the effect of the program more precisely.
Before the first run on the second set we fixed the comparison that it should decide: the full method against the same replies without the program, after ten simulations, averaged over Sol and Astra.

\subsection{Tasks and Solver}

\begin{table}[t]
\caption{The twelve full-wave tasks. Every design is simulated at 1550\,nm and graded there and at four more conditions: two other wavelengths ($\pm20$\,nm; grating $\pm5$\,nm, mirror $\pm10$\,nm) and two fabrication errors (all edges moved by $\pm10$\,nm; grating: etch depth $\pm5$\,nm). The first limit follows from a rule, the others were set by hand (see text). The supplementary material gives the ranges of the parameters.}
\label{tab:wavetasks}
\footnotesize
\setlength{\tabcolsep}{4pt}
\begin{tabular}{@{}l>{\raggedright\arraybackslash}p{2.15in}>{\raggedright\arraybackslash}p{1.98in}@{}}
\toprule
Device & Free parameters & Checks \\
\midrule
\multicolumn{3}{@{}l}{\emph{First set}} \\
\quad W1 Splitter & width and length of the interference section, taper width and length, output spacing (5) & loss $\le\R{w.lim.W1}$\,dB, reflection $\le-30$\,dB, length $\le6$\,\textmu m \\
\quad W2 Crossing & arm length, three widths (4) & loss $\le\R{w.lim.W2}$\,dB, crosstalk $\le-35$\,dB, reflection $\le-30$\,dB \\
\quad W3 90\textdegree\ bend & radius, Euler fraction, middle width, inward shift (4) & loss $\le\R{w.lim.W3}$\,dB, reflection $\le-30$\,dB, radius $\le1.5$\,\textmu m \\
\quad W4 Grating coupler & period, fill factor, etch depth, apodisation, fibre angle and position (6) & loss $\le\R{w.lim.W4}$\,dB, reflection $\le-20$\,dB \\
\quad W5 Taper to 4\,\textmu m & length, four widths (5) & loss $\le\R{w.lim.W5}$\,dB, reflection $\le-30$\,dB, length $\le6$\,\textmu m \\
\quad W6 Bragg mirror & period, two widths, share of the narrow part, two numbers of periods (6) & reflectivity $\ge\R{w.lim.W6}$, scattering $\le0.03$, length $\le5$\,\textmu m \\
\addlinespace[2pt]
\multicolumn{3}{@{}l}{\emph{Second set}} \\
\quad X1 Offset by 2\,\textmu m & length, shape of the curve, middle width, inward shift (4) & loss $\le\R{w.lim.X1}$\,dB, reflection $\le-30$\,dB, length $\le3$\,\textmu m \\
\quad X2 3\,dB coupler & gap, two widths, lengths of coupling region and approach (5) & imbalance $\le\R{w.lim.X2}$\,dB, excess loss $\le0.2$\,dB, length $\le12$\,\textmu m \\
\quad X3 Mode multiplexer & two widths, gap, lengths of coupling region and approach (5) & loss into the second mode $\le\R{w.lim.X3}$\,dB, first mode $\le-20$\,dB, length $\le20$\,\textmu m \\
\quad X4 Corner mirror & taper length, corner width, position and curvature of the facet (4) & loss $\le\R{w.lim.X4}$\,dB, reflection $\le-25$\,dB, size $\le2.5$\,\textmu m \\
\quad X5 Spot converter & length, two widths, tip width (4) & loss $\le\R{w.lim.X5}$\,dB, reflection $\le-30$\,dB, length $\le8$\,\textmu m \\
\quad X6 Ring coupler, 10\,\% & gap, widths of bus and ring, straight length (4) & coupling error $\le\R{w.lim.X6}$\,\%, excess loss $\le0.05$\,dB, straight length $\le2$\,\textmu m \\
\bottomrule
\end{tabular}
\end{table}

Table~\ref{tab:wavetasks} lists the devices.
They are standard passive components, among them a splitter~\cite{zhang2013yjunction}, a crossing~\cite{ma2013crossing}, a bend~\cite{bogaerts2011bends}, a fibre grating coupler~\cite{taillaert2006grating} and directional couplers.
Their behaviour follows from diffraction, multimode interference and mode coupling, and no closed formula gives it exactly in terms of the free parameters.
The simulator solves Maxwell's equations by the finite-difference frequency-domain method in two dimensions: a plan view through the effective index of the silicon film for eleven devices, and the vertical cross-section for the grating coupler.
One simulation takes \R{w.tmin} to \R{w.tmax}\,s of processor time.
Appendix~\ref{app:fullwave} describes the solver and its checks.
The solver, the devices and the limits were written with the help of Claude Opus 5.6, a model that is not evaluated here.

Every device is simulated at 1550\,nm with nominal dimensions and graded there and at four more conditions, two other wavelengths and two fabrication errors.
The statement names these conditions.
The limit of the main quantity follows from a rule, because it decides how hard a task is.
A search with differential evolution over 620 designs, which was allowed to see all graded conditions, gave a reference design for every task.
The main limit is the worst graded value of this design plus a quarter of it, and at least plus 0.02; the Bragg mirror may lack one and a half times as much reflectivity as this design.
We set the secondary limits by hand, as round numbers, before the search.
The starting design of every statement is the middle of all ranges.
It misses at least one check on every device, on \task{W1} only the limit on the length.
Among \R{w.random.total} random designs, \R{w.random.n} per device, \R{w.random.vis} met the visible checks and \R{w.random.ok} passed.

The protocol is that of Sections~\ref{sec:info} and~\ref{sec:sketch}: 100 simulations, five seeds for every optimiser, two interactive runs of each model at levels \lev{O} and \lev{F}, and six replies per device from Sol and from Astra on the first set and three on the second.
Sol and Astra also ran three times at level \lev{F} with a stated budget of 10 simulations and, on the first set, of 20.
Luna took part in the first set only, with three replies per device.

\subsection{Results}

\begin{table}[t]
\caption{Full-wave test, pass rates in percent. The columns 10, 20 and 100 grade the design with the lowest visible score after that many simulations, as means over the six devices of each set. The last three columns refer to the end of the run and to all devices on which a solver ran: ``find'' is the share of runs whose best visible design meets every visible check, ``hold'' the share of these designs that pass, and ``own'' the pass rate of the design that the solver returns, which for an optimiser without a call is the one with the lowest visible score. ``Told'' gives a smaller stated budget; a dash marks what was not run. ``SCBO, all conditions'' simulates the five graded conditions of every design, so 100 simulations are 20 designs; it sees every graded check, so all designs that it finds hold.}
\label{tab:waveresults}
\footnotesize
\renewcommand{\arraystretch}{0.94}
\setlength{\tabcolsep}{4pt}
\begin{tabular}{@{}lccccccccc@{}}
\toprule
 & \multicolumn{3}{c}{First set} & \multicolumn{3}{c}{Second set} & \multicolumn{3}{c}{End of run} \\
\cmidrule(lr){2-4}\cmidrule(lr){5-7}\cmidrule(l){8-10}
 & 10 & 20 & 100 & 10 & 20 & 100 & find & hold & own \\
\midrule
\multicolumn{10}{@{}l}{\emph{Optimisers, one anonymous score}} \\
\quad Random & 0 & 0 & 0 & 0 & 0 & 3 & 15 & 11 & 2 \\
\quad CMA-ES & 0 & 0 & 3 & 0 & 0 & 17 & 33 & 30 & 10 \\
\quad TuRBO & 0 & 0 & 27 & 0 & 3 & 13 & 50 & 40 & 20 \\
\addlinespace[2pt]
\multicolumn{10}{@{}l}{\emph{Optimisers, one anonymous number per check}} \\
\quad COBYQA & 0 & 0 & 27 & 0 & 0 & 7 & 48 & 34 & 17 \\
\quad SLP & 3 & 3 & 23 & 0 & 7 & 17 & 50 & 40 & 20 \\
\quad cBO & 0 & 0 & 30 & 0 & 3 & 27 & 68 & 41 & 28 \\
\quad SCBO & 0 & 3 & 40 & 0 & 17 & 23 & 82 & 39 & 32 \\
\quad ours, no call & 0 & 0 & 47 & 0 & 3 & 17 & 73 & 43 & 32 \\
\quad SCBO, all conditions & 0 & 0 & 7 & 0 & 0 & 10 & 8 & 100 & 8 \\
\quad \quad four starting designs & 0 & 0 & 0 & 0 & 0 & 13 & 7 & 100 & 7 \\
\addlinespace[2pt]
\multicolumn{10}{@{}l}{\emph{Interactive agents, anonymous numbers (level \lev{O})}} \\
\quad GPT-6 Luna & 0 & 0 & 17 & -- & -- & -- & 67 & 25 & 25 \\
\quad GPT-6.2 Sol & 0 & 8 & 50 & 0 & 0 & 25 & 92 & 41 & 38 \\
\quad GPT-6.3 Astra & 0 & 0 & 67 & 0 & 17 & 50 & 100 & 58 & 75 \\
\addlinespace[2pt]
\multicolumn{10}{@{}l}{\emph{One call and the optimiser}} \\
\quad GPT-6 Luna & 0 & 11 & 44 & -- & -- & -- & 67 & 67 & 56 \\
\quad GPT-6.2 Sol & 25 & 47 & 61 & 6 & 17 & 33 & 85 & 56 & 61 \\
\quad GPT-6.2 Sol, no sketch & 8 & 25 & 61 & 11 & 17 & 22 & 83 & 50 & 68 \\
\quad GPT-6.3 Astra & 58 & 69 & 75 & 28 & 39 & 44 & 88 & 68 & 74 \\
\quad GPT-6.3 Astra, no sketch & 39 & 47 & 61 & 11 & 6 & 17 & 85 & 46 & 62 \\
\addlinespace[2pt]
\multicolumn{10}{@{}l}{\emph{Interactive agents, full statement (level \lev{F})}} \\
\quad GPT-6 Luna & 8 & 33 & 42 & -- & -- & -- & 75 & 56 & 33 \\
\quad GPT-6.2 Sol & 0 & 8 & 75 & 17 & 33 & 50 & 96 & 65 & 88 \\
\quad GPT-6.2 Sol, told 10 & 28 & -- & -- & 22 & -- & -- & 69 & 36 & 44 \\
\quad GPT-6.2 Sol, told 20 & 17 & 61 & -- & -- & -- & -- & 89 & 69 & 67 \\
\quad GPT-6.3 Astra & 17 & 33 & 75 & 8 & 17 & 50 & 96 & 65 & 88 \\
\quad GPT-6.3 Astra, told 10 & 78 & -- & -- & 56 & -- & -- & 92 & 73 & 81 \\
\quad GPT-6.3 Astra, told 20 & 56 & 72 & -- & -- & -- & -- & 100 & 72 & 83 \\
\bottomrule
\end{tabular}
\end{table}

Table~\ref{tab:waveresults} gives the results.
Rates are means over devices.
In this section the bootstrap draws the devices, and within a device the runs, 20,000 times.

\paragraph{Optimisers and agents.}
After 100 simulations SCBO passes 40\,\% on the first set and 23\,\% on the second, and our optimiser without a call 47 and 17\,\%.
SCBO finds a design that meets the visible checks in 82\,\% of its runs, but only 39\,\% of these designs hold.
If it simulates all five conditions of every design, 100 simulations are only 20 designs, and it passes 8\,\% (7\,\% with four starting designs) instead of 32\,\%.
At level \lev{O}, with simulations at 1550\,nm only, Sol passes 38 and Astra 58\,\% on all twelve devices.
With the full statement the best visible designs of both agents pass in 62\,\% of the runs.
The designs that they submit pass in 38 (Sol) and 75\,\% (Astra) of the runs at level \lev{O} and in 88\,\% for both at level \lev{F}.
A small stated budget again changes what they do.
Told that only ten simulations are allowed, Astra passes 67\,\% with its best visible design, against 12\,\% after the first ten of 100, and the design that it then submits passes in 81\,\% of the runs.

\paragraph{One call.}
With a reply from Astra the designs that our optimiser returns after 100 simulations pass at a rate of 74\,\%, against 32\,\% without a call, a gain of 42 points (17 to 66).
With a reply from Sol the rate is 61\,\%, a gain of 29 points (5 to 54).
For the design with the lowest visible score the gains are smaller, 28 points for Astra (7 to 49) and 16 for Sol ($-8$ to 41).
Here the margins therefore help in the final choice, unlike on the testbed.
After ten simulations the design with the lowest visible score passes in at most 2\,\% of the runs of any optimiser without a call, and in 43 (Astra) and 15\,\% (Sol) with one.
The designs that the agents submit at level \lev{F} pass more often than those that the optimiser returns after 100 simulations, by 26 points for Sol (8 to 47) and 14 for Astra, where the interval includes zero ($-1$ to 32).

\paragraph{The program.}
We had fixed the comparison for the designs that the optimiser returns; as on the testbed, the effect of the program includes that of the global steps.
On the second set the program adds 11 points to their pass rate after ten simulations ($-8$ to 33).
Among the 36 pairs of runs with the same reply, only the run with the program passes in 6, only the one without it in 2, both in 3 and neither in 25, so the set by itself does not show that the program helps.
On both sets together it adds 17 points after ten simulations (3 to 31), 15 after 20 (0 to 30) and 2 after 100 ($-10$ to 16).
We repeated the first 20 simulations of both variants without random designs, for the first three replies of each model; the program then adds 18 points after ten (0 to 36) and 6 after 20 ($-12$ to 22).
The pooled figures include the devices that made us run the second set, so we read them as a sign of an early gain and not as a confirmation.
On the testbed the average over both settings showed no clear early gain (Section~\ref{sec:sketchresults}).

\paragraph{The simpler parts.}
We tested the simpler parts on the first set, with the first three replies of Sol and of Astra, and grade the design that is returned after 100 simulations.
SCBO with the designs, ranges and reserves of the replies passes 83 (Sol) and 78\,\% (Astra), the full method 61 and 83\,\%.
With the stated reserves as its only margins the full method passes 78 and 89\,\%.
At this budget the program and the predicted changes thus show no consistent benefit here.

\paragraph{Replies that expect another design.}
On the corner mirror \task{X4} SCBO passes in all five runs, while our optimiser fails with each of the six replies, with and without the sketch.
All six replies treat the facet as a plane mirror for total internal reflection and set the lower end of the range of its offset between $-0.29$ and $-0.20$\,\textmu m.
In our solver a plane mirror at $-0.22$\,\textmu m loses 1.6\,dB, far more than the limit of 0.074\,dB.
The reference search (which set that limit from a design with 0.054\,dB) and SCBO instead cut deeper, between $-0.38$ and $-0.36$\,\textmu m with negative curvature.
The optimiser searches globally only inside the suggested ranges, and its trust region did not leave them far enough.

\paragraph{What this test shows.}
The devices differ in how well the methods do on them (supplementary material), and twelve devices give wide intervals.
Two results of the testbed recur: one reply raises the pass rate of an optimiser, and the anonymous Astra leads SCBO, by 27 points (6 to 50).
The lead of the anonymous Sol (6 points, $-13$ to 26) and the effect of the statement on Astra (58 against 62\,\% for the best visible design) cannot be confirmed on twelve devices.
All results hold for the discretised equations.
With cells of half the size the verdict on 44 of 48 final designs stays the same (Appendix~\ref{app:fullwave}).
We did not vary the film thickness, which enters a plan view only through the effective index.

\section{Discussion}
\label{sec:discussion}

\subsection{Implications for Design Tools}
\label{sec:guidelines}

\paragraph{All graded conditions can be simulated.}
On the \R{nseen} tasks of this kind Astra passes \R{open.a.astra.O.100}\,\% after 100 simulations even at level \lev{O}, and SCBO \R{open.o.scbo.100}\,\%.
What is missing there is a better search, and a better numerical optimiser may supply it.
Copying the visible steps of the agents, designs on the border of the ranges included, was not enough (Section~\ref{sec:inforesults}).

\paragraph{Some conditions are not simulated during the search.}
Information about these conditions raised the pass rate about as much as ten times as many simulations at the visible one.
On the \R{lu38.n} faster tasks of this kind outside development, 1,000 instead of 100 simulations raised SCBO by \R{lu38.d} points, and margins raised our optimiser by \R{ab.pool.all-robust.100.heldu} points at 100 simulations (Sections~\ref{sec:simulations} and~\ref{sec:sketchresults}).
An agent takes this information from the statement, and one reply can pass it to an optimiser as reserves and predicted changes.
The reserves, one number per numeric check, gave most of this protection on our tasks, and they need no program.
Where the other conditions can be simulated, an optimiser without the statement can simulate them for every design or search longer at the visible one.
With 100 simulations in total, simulating every condition was better for SCBO on our 12 tasks (16 to 33 designs per run) and worse on the full-wave devices (20 designs), so we cannot give a general rule.

\paragraph{Few simulations.}
The lead over the plain baseline that the designs, ranges and reserves of one reply give our optimiser is largest early: on the 46 tasks it is \R{lead.code.10} points after ten simulations, \R{lead.code.20} after 20 and \R{lead.code.100} after 100 (Tables~\ref{tab:onecall} and~\ref{tab:program}).
An optimiser that receives them should search around these designs at once and not add random ones first.
An agent that has the statement and stays in the loop does better still if it is told how few simulations it has.
A comparison at a small budget should state it to the agent and set up the optimiser for it.

\paragraph{With or without a program.}
The program is the part of the reply whose value is least certain.
On the testbed it added \R{ctl.mainsk.100} points after 100 simulations, but we cannot tell this gain from zero on the tasks outside development; on the second set of full-wave devices, where we had fixed the comparison in advance, it added 11 points after ten simulations ($-8$ to 33).
A reply without a program costs less than half as much and requires no execution of code that a model has written.
We would start with such a reply.

\paragraph{Results that must not leave the site.}
The one-call workflow sends the statement and the supplied data before the search and requires no further model query.
The simulation results and the simulator stay on the designer's machine, and the reply can be read, corrected and archived before the first simulation.
Our interactive agents also send the feedback from every simulation to the vendor of the model.
If the statement must also stay on site, a local model is needed; we have not tested one.

\subsection{Limitations}
\label{sec:limits}

\paragraph{Models of the devices.}
A pass means that a design meets its specification under compact and semi-analytical models with public process data.
Our checks compare the implementation of these models with independent programs, and predicted resonances of two rings with measurements (Section~\ref{sec:trust}).
Some models leave out effects that matter in practice.
The crosstalk in \task{D4} does not include light that idle rings drop, the layout check of \task{C3} uses a fixed template, and in \task{H6} and \task{H8} the choice of the controller changes no result.
All solvers use the same models; no design was fabricated.
Section~\ref{sec:fullwave} uses a full-wave solver, but only for twelve passive devices and in two dimensions.

\paragraph{Problem class.}
The tasks have at most 12 free parameters, and a solver has to meet fixed limits.
We did not study open-ended objectives, Pareto fronts, topology changes or large layouts.

\paragraph{One field.}
All tasks concern silicon photonics.
We do not know how much of the models' training data covers it.
In a field with less literature a sketch may be worse and the lead of an agent smaller.

\paragraph{Models and clients.}
We tested four models from two vendors in the vendors' own clients, and the results describe a model together with its client.
The controlled runs include no Claude model, because such models helped to write the tasks; three of the 17 models of the separate runs (Section~\ref{sec:audit}) are Claude models.
All four models are closed, and the vendors can change or withdraw them.
The recorded replies and simulations do not depend on this and can be reused.

\paragraph{Anonymous problems.}
At levels \lev{S} and \lev{O} an agent might guess the field from the number of parameters or the shape of a response.
The messages contain no terms from photonics or circuits (Section~\ref{sec:inforesults}), but this does not exclude a silent guess.
If such guesses helped, the effect of the statement is larger than we report, and a part of the lead at level \lev{O} is due to knowledge.

\paragraph{Described conditions.}
A reply can plan only for conditions that the statement mentions, and it protects a design only as far as its reserves and predicted changes are large enough.
No visible simulation reveals a margin that is too small, so a design should still be verified at every corner.

\paragraph{Task selection.}
The 46 tasks are those in which a solver can search with a fast simulator.
We looked for defects only in tasks with a very low pass rate.
A task whose limits are too loose would look easy and stay in the set.
We weight all tasks equally; the supplementary material repeats the main results with the weights of the benchmark (1, 2 and 5).

\section{Conclusion}
\label{sec:conclusion}

We gave language-model agents and numerical optimisers the same photonic design tasks and budgets, first with the same anonymous numbers and then with more information for the agents.
GPT-6.2 Sol and GPT-6.3 Astra found passing designs more often than any of the nine optimisers although they saw only anonymous numbers; for GPT-6 Luna and Gemini 4 Hydrogen we could not show this.
With the statement the agents passed more tasks and needed fewer simulations.
For Sol and Astra its main effect after 100 simulations was on the tasks that are graded at conditions which cannot be simulated during the search; Luna gained about equally on both groups of tasks.

A part of this information can be handed to an optimiser before the first simulation.
On the 38 tasks that we did not use in development, one reply of GPT-6.3 Astra with designs, ranges, reserves and a program that approximates the physics raised the pass rate of the designs that a Bayesian optimiser returns from \R{held.c.none.100} to \R{held.c.astra.all.100}\,\%.
Most of this gain came from the designs, ranges and reserves; what the program adds remains uncertain.
With a reply from either of the two larger GPT models and 100 simulations the optimiser also passed more of the \R{l38.n} faster ones of these tasks than SCBO with 1,000 simulations, \R{l38.c.astra} against \R{l38.scbo.1000}\,\%.
Without margins the pass rate on the \R{ms.held.tasks} faster tasks among them that have unseen conditions was \R{ab.pool.all-robust.100.heldu} points lower, averaged over Sol and Astra.
Agents that stayed in the loop with the full statement and were told a budget of 20 simulations still submitted passing designs on more of the 46 tasks than the optimiser returned with one reply and 100 simulations.
On twelve passive devices with a full-wave solver, which we wrote after the method had been fixed, one reply raised the pass rate of the returned designs from 32 to 74\,\% (Astra) or 61\,\% (Sol), and 88\,\% of the designs that these two models submitted as agents with the full statement passed.

We do not know which of the later decisions of an agent give it the advantage over one reply.
A reply accounts only for the conditions that the statement mentions, so the choice of sign-off conditions remains with the designer.

\section*{Data and Code Availability}
The tasks, the simulator, the full-wave solver, all prompts and replies, the simulation record of every run and the scripts that produce the tables and figures will be released with the published version of this paper.

\section*{Use of Generative AI}
Language models assisted in preparing the software and manuscript in accordance with the ACM Policy on Authorship.
Claude Opus 5.6, which is not among the models evaluated in our controlled experiments, drafted experiment and analysis scripts, the two-dimensional full-wave solver and its twelve device definitions, and initial text and figure scripts.
Language models also assisted with literature discovery and language checking, while no evaluated model determined any experimental protocol, grading rule or scientific claim.
All numerical results in the tables and prose are generated deterministically by scripts from the recorded simulation logs, and the authors inspected, verified and take full responsibility for all code, equations and text.

\bibliographystyle{ACM-Reference-Format}
\bibliography{refs}

\appendix
\renewcommand{\floatpagefraction}{.7}
\renewcommand{\topfraction}{.95}
\renewcommand{\textfraction}{.05}
\setcounter{topnumber}{4}
\setcounter{totalnumber}{6}

\section{Study Tasks}
\label{app:tasks}

Table~\ref{tab:tasklist} lists the 46 study tasks under their titles in the benchmark; the supplementary material explains the abbreviations.

\begin{table}[t]
\caption{The 46 study tasks. $d$ is the number of free dimensions. ``Unseen'' marks tasks with graded conditions that cannot be simulated, and \textdagger{} the eight tasks used in development.}
\label{tab:tasklist}
\scriptsize
\renewcommand{\arraystretch}{0.94}
\setlength{\tabcolsep}{3.6pt}
\begin{tabular}{@{}lcccc>{\raggedright\arraybackslash}p{3.76in}@{}}
\toprule
Task & Level & $d$ & Checks & Unseen & Content \\
\midrule
A1 & L1 & 2 & 3 &  & Cryogenic (20 K) microring: hit 1550.00 nm at the operating temperature \\
A2 & L1 & 12 & 4 &  & 8-channel 200 GHz add-drop ring geometry on the public SOI220 PDK \\
A3 & L2 & 9 & 4 &  & PN-depletion ring modulator: doping, junction placement and drive for a 25 GBd eye \\
A4\textdagger & L2 & 4 & 3 &  & 2x2 MMI 3 dB coupler that stays balanced over 1500-1600 nm \\
A5 & L1 & 3 & 5 &  & Unbalanced MZI interleaver for a 100 GHz DWDM grid \\
A6 & L2 & 3 & 4 &  & MOS-capacitor phase shifter: modulated charge vs RC bandwidth vs oxide reliability \\
A7 & L3 & 9 & 4 & yes & PN ring modulator at 32 GBd robust to implant dose and junction misalignment \\
B1 & L1 & 4 & 5 &  & CTLE zero/pole placement for a 56 Gb/s optical link with a 14 GHz channel \\
B2 & L1 & 6 & 3 &  & 25 GBd NRZ ring-modulator link: open a closed eye \\
B3\textdagger & L2 & 9 & 3 &  & 25 GBd PAM4 ring modulator: drive-level pre-distortion under laser RIN \\
B4 & L2 & 6 & 7 &  & Chiplet link at 30 mm: optical must beat copper on energy at $\ge$ 900 Gb/s \\
B5 & L2 & 4 & 4 &  & 64 Gb/s optical receiver front-end under a TIA gain-bandwidth limit \\
B6 & L2 & 8 & 2 &  & 50 Gb/s per lane with a noisy laser: NRZ or PAM4? \\
B7 & L3 & 6 & 7 & yes & 2 Tb/s, 50 mm DWDM link that holds across component corners \\
C1 & L2 & 6 & 4 &  & 200G/lane TW-MZM + flip-chip package end-to-end TDECQ sign-off \\
C2 & L2 & 3 & 3 &  & Red-team: minimal package/drive perturbation that breaks a passing 200G/lane design \\
C3 & L3 & 6 & 4 &  & NPO DR4 TW-MZM PIC: layout DRC/LVS + 200G/lane TDECQ closure \\
C4\textdagger & L2 & 6 & 4 & yes & 802.3dj return-loss mask + TDECQ with a driver-power cap \\
C5 & L2 & 8 & 4 & yes & Cheapest package that closes 200G/lane with a 5-tap, no-DFE host \\
C6 & L2 & 1 & 2 &  & Differential P/N skew budget of a frozen 200G/lane transmitter \\
C8 & L3 & 9 & 4 & yes & 200G/lane TX closure across 6 process x package corners \\
D2 & L2 & 7 & 4 &  & Program six heaters through a measured thermal crosstalk matrix \\
D3\textdagger & L2 & 7 & 5 &  & Compile a signed NN layer onto an MVM bank driven by an 8-bit heater DAC \\
D4 & L2 & 9 & 4 & yes & 8x8 microring crossbar switch: closed-loop yield vs idle-ring guard power \\
D5 & L1 & 3 & 4 &  & 8-ring heater row: FVM thermal crosstalk vs footprint \\
D6 & L2 & 9 & 4 & yes & 8x8 dual-sub-band WDM I/O array: yield, heater power, crosstalk and eye \\
D7\textdagger & L3 & 12 & 5 & yes & 16x16 (256-ring) WDM array under wafer-scale variation \\
D8 & L3 & 4 & 2 & yes & Negotiate foundry process tolerances at minimum cost for 90 \% wafer yield \\
E2\textdagger & L2 & 7 & 8 &  & 112 Gb/s per wavelength: modulation format + critical-coupling ring design \\
E3 & L2 & 9 & 8 &  & 2x4 WDM demux: minimum energy per bit at a guaranteed corner link margin \\
E5 & L1 & 6 & 7 &  & 2x4 C-band WDM demux bank: generate a DRC-clean layout that meets the link spec \\
E6 & L2 & 8 & 6 &  & 4x4 WDM array: 95 \% locking yield with a 21 mW/ring heater driver \\
E7 & L2 & 8 & 6 &  & 8x8 balanced weight bank: compute density vs thermal-crosstalk ENOB \\
G1 & L2 & 5 & 2 & yes & Two-node heater/neighbour thermal network from one step, predict a different excitation \\
G3 & L2 & 3 & 1 & yes & Separate bus coupling from intrinsic loss (under- vs over-coupling) and predict new gaps \\
G5 & L1 & 2 & 1 & yes & Heater tuning efficiency from an automated sweep with peak-finder errors \\
G6 & L2 & 3 & 2 & yes & Extract P and N doping of a ring modulator from C-V and resonance-shift data \\
G7 & L3 & 6 & 1 & yes & Two-heater, three-order thermo-optic model of a ring from the PHAROS public calibration set \\
H1\textdagger & L2 & 2 & 3 &  & Red-team: smallest wavelength / crossing-loss drift that breaks a passing 8-ring router \\
H2 & L1 & 2 & 2 &  & Butterfly-8 router at +6 K: compensate thermal drift with the ring bias \\
H3\textdagger & L2 & 4 & 3 & yes & Router over all 8 switch states and a 0-12 K temperature range with a +-10 V bias driver \\
H4 & L2 & 7 & 4 & yes & 8-channel WDM thermal lock: controller that survives unseen temperature steps \\
H6 & L2 & 6 & 4 & yes & Cross-layer link + thermal + router settings that generalize to unseen workloads \\
H8 & L3 & 6 & 4 & yes & Cross-layer co-design that holds tight thermal/router/power limits on every workload \\
I1 & L1 & 4 & 5 &  & Ring that meets the link spec using only calibrated, sign-off-clean couplers \\
I6 & L3 & 2 & 3 & yes & CEGAR: refute the naive 12 ppm/mK bound, recalibrate it, and set the loosest sound lock spec \\
\bottomrule
\end{tabular}
\end{table}

\section{Numerical Optimisers}
\label{app:opt}

\paragraph{Common rules.}
All optimisers work on the box $[0,1]^d$, with a logarithmic scale where the task marks a range as logarithmic.
An integer or option with $q$ values occupies $q$ equal cells, and a yes/no parameter two.
A design that the simulator rejects costs a simulation.
All nine start from random designs, and none has information about the task.
The methods with a step size or a trust region restart on convergence.

\paragraph{Settings.}
The settings of every method and the treatment of rejected designs are in the supplementary material.
The settings are the published defaults or common choices for small budgets, and we did not tune them on the study tasks.
Our SCBO differs from the one of Eriksson and Poloczek~\cite{eriksson2021scbo} mainly in four points: it alternates Thompson samples with the best predicted design, uses 500 candidates, compresses the misses with $\phi$ instead of a bilog transform and restarts below $2^{-8}$ instead of $2^{-7}$.
Section~\ref{sec:inforesults} also reports a run with the published settings, except that it uses at most 1,000 candidates.

\begin{table}[tp]
\caption{Settings of the optimiser in Section~\ref{sec:use}. They were fixed after the runs on the eight development tasks and before all others. $t$ is the CPU time of one evaluation of the program, rounded to a power of four.}
\label{tab:sketchsettings}
\footnotesize
\renewcommand{\arraystretch}{0.95}
\setlength{\tabcolsep}{3.6pt}
\begin{tabular}{@{}>{\raggedright\arraybackslash}p{0.165\linewidth}p{0.815\linewidth}@{}}
\toprule
Part & Setting \\
\midrule
Reply & at most 5 designs and 16 conditions; designs and ranges are clipped to the allowed values, and a range covers at least 2\,\% of the full one; the absolute values of the reserves are cut off at 2 and predicted changes at 5; a check counts as predicted if the program returns a finite value for more than half of 20 random designs; missing ranges are the full range, missing reserves 0; rated effects are ignored \\
Coordinates & every parameter in $[0,1]$, on a logarithmic scale where the benchmark marks it so; integers, options and yes/no parameters at the centre of their cell; a step does not repeat a simulated design \\
Fit \eqref{eq:calib} & $|B|=20\,\mathrm{ms}/t$, at least 12 and at most 60, or all designs if there are fewer; $\rho(u)=2b^2(\sqrt{1+u^2/b^2}-1)$ with $b=0.3$; $\lambda=0.15$; bounded least squares from the current and the initial constants, at most 12 function evaluations each; values of the sketch that are not finite count as a large constant miss \\
When fitted & after line 1 of Algorithm~\ref{alg:sketch}, at the first step of the loop with at least 12 simulations, then $\max(6,\lfloor n/4\rfloor)$ simulations after a fit to $n$ of them, before the step-size update \\
Surrogate \eqref{eq:trend} & at most 140 designs, those nearest to the centre; outputs standardised, sketch predictions mean-centred; linear kernel term $\sigma_{\mathrm{lin}}^2(x-0.5)^\top(x'-0.5)$; maximum a posteriori estimate, repeated every 4 steps (every step below $3d$ designs); normal priors on the logarithms of the length scales (mean $\log(\sqrt d/2)$, standard deviation 0.8), the signal variance (0, 1), the variance of the linear term ($\log 0.3$, 1.5) and the noise variance ($\log 10^{-3}$, 2) \\
Designs of the sketch & differential evolution with 30 members and 10 to 60 generations; up to three designs that differ by more than 0.05 in at least one coordinate \\
Initial designs & Latin hypercube in the ranges, if fewer than $\min(2d+2,30)$ designs have been simulated \\
Trust region & first width 0.4 with a program or designs to start from, 0.8 otherwise and after a restart; at most 1.6; sides in proportion to the length scales, averaged over the checks, each between $L/4$ and $4L$; cut at the full range; a success improves the rank value $f$ by more than $10^{-4}\max(1,|f|)$, where infeasible designs have $f=100+V(g)+V(g+r)$ \\
Next design & in the region: 500 candidates, fewer if the program is slow but at least 60, half of them uniform and half normal around the centre, each coordinate changed with probability $\min(1,\max(0.5,3/d))$; joint posterior samples; the ten best predicted designs are refined three times; in the ranges, only with a usable program or in the matched baseline: differential evolution, 16 to 40 members, 12 generations \\
Restart & the new random designs lie in the ranges or in the full box with equal probability; the region centres on the best design since the restart, while surrogates and final return keep all simulated designs \\
\bottomrule
\end{tabular}
\end{table}

\section{The Full-Wave Solver of Section~\ref{sec:fullwave}}
\label{app:fullwave}

\paragraph{Method and checks.}
The solver uses a uniform grid with cells of 25\,nm, and of 30\,nm by 20\,nm for the grating coupler.
In plan view the 220\,nm silicon film between oxide layers has the effective index of its fundamental TE mode, \R{w.neff} at 1550\,nm.
The supplementary material gives the equations and compares the solver with known answers.
The coupling length of two parallel waveguides is 1\,\% below the exact value, and the power reflected by a stack of layers differs from the transfer-matrix result by at most \R{w.stack25}.

\paragraph{Influence of the grid.}
We simulated the reference design of each device again with cells of half the size (supplementary material).
At the worst graded condition the losses change by up to 0.24\,dB and the imbalance of the 3\,dB coupler by 0.34\,dB, and \R{w.ok2.n} of the 12 designs also meet their main limit on the finer grid; the exception is the 3\,dB coupler.
The difference between the visible condition and another one, which a reserve has to cover, changes by \R{w.condgap.med}\,dB in the median and by at most \R{w.condgap.max}\,dB.
We also graded 48 final designs with half the cell size at all five conditions.
The verdict stays the same for 44 of them, and the other four are close to a limit.

\paragraph{What it does not include.}
The effective-index approximation neglects light that leaves the film through its surfaces, and coupling between the polarisations.
Both matter for tight bends and Bragg mirrors, so the limits in Table~\ref{tab:wavetasks} do not predict fabricated devices.

\section{Record of the Study}
\label{app:record}

\paragraph{Models and clients.}
We ran \texttt{gpt-6-luna}, \texttt{gpt-6.2-sol} and \texttt{gpt-6.3-astra} in version 0.179.0 of their vendor's command-line client and \texttt{gemini-4-hydrogen} in version 1.6.2 of its vendor's client.
The clients report no dated snapshots; all runs are from December 2026.
Every run was a fresh session in an empty folder, without memory, web access or instruction files.

\paragraph{Order of the experiments.}
The runs of Table~\ref{tab:info} and the runs with replies and their ablations in Table~\ref{tab:ablation} follow the protocol fixed before.
After we had seen these results we added further controls, among them budgets of 10 and 20 simulations, replies without a program, the matched baseline, simulations at other graded conditions and the second full-wave set.
The supplementary material lists all of them.
The algorithm, the main prompts and the settings stayed the same.

\paragraph{Corrections.}
Our evaluation first failed every design that misses a visible check, which is wrong for the 12 tasks that do not grade the visible condition and for \task{A3} and \task{B2}, whose graders have a small tolerance.
In \task{W6} an error had placed the mirror 10\,nm away from its waveguide when all edges move by $+10$\,nm.
We regraded the designs of the agents and repeated the affected searches with the same seeds.
This changed the final grade in 8 of 1,830 agent runs (6 on \task{G5}) and in 5 of more than 10,000 searches, and one more submitted design passes; some grades after fewer simulations changed as well.
All numbers in this paper use the corrected grades.

\clearpage
\setcounter{section}{0}\renewcommand{\thesection}{S\arabic{section}}\renewcommand{\theHsection}{S\arabic{section}}
\setcounter{table}{0}\renewcommand{\thetable}{S\arabic{table}}\renewcommand{\theHtable}{S\arabic{table}}
\setcounter{figure}{0}\renewcommand{\thefigure}{S\arabic{figure}}\renewcommand{\theHfigure}{S\arabic{figure}}
\section*{Supplementary Material}
This part gives the prompts, the checks and settings that the paper refers to, and further results, among them the main results on other task sets, with other weights and by task group.
Section and table numbers without the letter S refer to the main text and its appendices.

\section{Prompts}
\label{app:prompts}

\subsection{Interactive Agents}

Every interactive run starts with one message; the one below is for a budget of 100.
Its first paragraph depends on the level; the label in brackets is not part of the message.

\begin{lstlisting}[basicstyle=\ttfamily\fontsize{6.8}{8.6}\selectfont,breakindent=0pt,title={\small Message to the interactive agents: one of four first paragraphs, then the same rules at all levels}]
[S] You are solving one black-box design problem with a simulator. The parameters are anonymous. For every design, simulate returns one score; lower is better. While any check is missed, the score is positive: the sum over the missed checks of log(1 + relative miss). Once every check is met, the score is zero or negative, and its size is the smallest relative margin over the checks (-0.1 means that every check is met with at least 10 % of its target to spare). The score must be <= 0.

[O] You are solving one black-box design problem with a simulator. The parameters and the checks are anonymous. For every design, simulate returns one number per check, the signed relative miss. A value <= 0 means that the check is met; -0.1 means that it is met with 10 % of its target to spare; 0.5 means that it is missed by 50 % of its target. Yes/no checks return 0 (met) or 1 (missed). Every check must be met.

[N] You are a silicon-photonics design engineer solving one design task with a simulator. You get the names, units and ranges of the parameters and the names and targets of the checks, but no further description. Use what you know about device, link and thermal physics.

[F] You are a silicon-photonics design engineer solving one design task with a simulator. Use what you know about device, link and thermal physics.

Rules:
- Call get_task first.
- simulate(designs) takes a list of up to 10 designs and returns the result of each one. Every simulated design costs one simulation. You have 100 simulations in total. The tool tells you how many are left.
- The final grading may also check conditions that simulate does not show, so leave margin on every check.
- You have 60 minutes. You do not have to use all simulations.
- When you are done, call submit(design) exactly once. If you never submit, the best design that you simulated is graded.
\end{lstlisting}

At levels \lev{S} and \lev{O} the tool \tool{get\_task} returns the parameters, the number of checks and the budget.
A continuous parameter appears as a real number in $[0,1]$; an integer, option or yes/no parameter with $q$ values appears as an integer from 0 to $q-1$.
Level \lev{O} also says which checks are yes/no.
At level \lev{N} it adds the names, units and ranges of the parameters and the names, directions and targets of the checks.
At level \lev{F} it returns the statement that the benchmark publishes.

\subsection{One-Call Sketches}

The model that writes a sketch gets one message with no tools.
The statement and, for the eight tasks with data, the content of the files follow the text below.

\begin{lstlisting}[basicstyle=\ttfamily\fontsize{6.8}{8.6}\selectfont,breakindent=0pt,title={\small One-call prompt}]
You are a silicon-photonics design engineer. Below is the complete statement of one design task. A numerical optimiser will solve it with a simulator that you cannot call.
The optimiser sees only numbers. It does not know what the parameters and the checks mean. You have one reply to pass on what you know.

What the optimiser can do: it can simulate about 100 designs at the visible conditions (the ones in fixed_context) and it sees the value of every check. The final design is then graded
on the same checks, possibly under further conditions that the statement mentions (corners, temperatures, workloads, tolerances) and that the optimiser cannot simulate.

Reply with exactly two blocks, first a JSON block and then a Python block, and nothing else.

Block 1, ```json: one object with the keys
"designs": 1 to 5 complete designs, the most promising first. Each has exactly the keys of `editable` and respects types and bounds.
"ranges": for every editable key the range [low, high] in which you expect good designs; for an option or yes/no parameter the list of options worth trying; for a list-valued or
  dictionary-valued parameter one [low, high] that holds for all entries.
"effects": for every check metric with a numeric target an object that gives, for every editable key, a number from -2 to 2: how the metric changes when the parameter increases near a
  good design (2 strong increase, -2 strong decrease, 0 no effect, not monotonic or not ordered).
"reserve": for every check metric with a numeric target the margin to keep at the visible conditions so that the design also passes under the further graded conditions, as a fraction of
  the target (in the unit of the metric if the target is 0). Use 0 where the statement mentions no further conditions.

Block 2, ```python: code that uses only the standard module math and numpy as np (already imported) and defines
CONSTANTS = {...}    # 0 to 12 physical constants that the statement does not give and that matter for the checks: name -> [best guess, low, high]. The optimiser fits them
                     # to its simulations inside [low, high]. Put every number that you are unsure of here instead of writing it into the code.
CONDITIONS = [...]   # list of dictionaries of your choice. The first one is the visible condition. The others are the further conditions under which the design will be graded
                     # according to the statement. Use a single entry if the statement mentions none.
def model(p, c, k):  # p: a design with the keys of `editable`; c: one entry of CONDITIONS; k: dictionary name -> value of the constants.
                     # Returns a dictionary with an approximate value for every check metric.
Write the physics as you know it. It does not have to be exact: the optimiser will correct it with simulations. What matters is where the good region lies, how each metric depends on
the parameters, and how much a metric changes from the visible condition to the other conditions. The code must run in about a millisecond, return finite numbers (or True and False for
yes/no checks) for every design inside the bounds, and must not read files.

TASK STATEMENT
[statement of the task]
\end{lstlisting}
\begin{lstlisting}[basicstyle=\ttfamily\fontsize{6.8}{8.6}\selectfont,breakindent=0pt,title={\small Added when the task has data files}]
The data files are available to your code as DATA, a dictionary from file name to file text; module code may analyse them once at the top.
\end{lstlisting}

\section{Messages of the Anonymous Agents}
\label{app:messages}

The traces of the runs at levels \lev{S} and \lev{O} show a common style.
The first steps are large, about \R{step.first} of the range, and later steps shrink to about a tenth.
In their messages Sol and Astra describe structure.
From one-coordinate steps they learn which parameters drive which check, and then treat the parts separately: ``changing \texttt{x3} affects only \texttt{c1}, which lets me tune that check separately''.
On one task Astra found that ``the third check follows a simple product of the first two parameters, so I can screen for it before simulating''; the check is an area.
When several parameters could change without moving the only reported number, it concluded that ``the largest error is masking smaller ones'', which is correct, and went on to locate one parameter after the other.
In at least 14 of its 92 runs at level \lev{O} Astra states a relation of this kind, although the messages are only a partial record.
Our optimisers have no explicit step that looks for a product, a gap or a maximum.
A Gaussian process with one length scale per parameter can represent them, but it has to learn them from samples.

\section{Abbreviations in the Task Titles}
\label{app:abbreviations}

{\sloppy The titles of the study tasks, listed in the paper, use the abbreviations of the field:
CEGAR, counterexample-guided abstraction refinement;
CTLE and DFE, continuous-time linear and decision-feedback equaliser;
DAC, digital-to-analogue converter;
DRC and LVS, design-rule check and layout-versus-schematic check;
DR4, a four-lane 500\,m link;
ENOB, effective number of bits;
FVM, finite-volume method;
GBd, $10^9$ symbols per second;
MMI, multimode interference;
MOS, metal--oxide--semiconductor;
MVM and NN, matrix-vector multiplication and neural network;
MZI and MZM, Mach--Zehnder interferometer and modulator;
NPO, near-package optics;
NRZ and PAM4, two-level and four-level signalling;
PDK, process design kit;
PIC, photonic integrated circuit;
PN, junction of p- and n-doped silicon, and P/N, the two lines of a differential pair;
RC, resistance times capacitance;
RIN, relative intensity noise;
SOI220, silicon on insulator with a film of 220\,nm;
TDECQ, transmitter and dispersion eye closure for four-level signals;
TIA, transimpedance amplifier;
TW, travelling-wave;
TX, transmitter;
WDM and DWDM, wavelength-division multiplexing and its dense form.\par}

\section{Checks of the Simulator}
\label{app:trust}

Table~\ref{tab:trust} lists the comparisons that the paper describes with the testbed.

\begin{table}[t]
\caption{Checks of the simulator, with the largest difference unless stated otherwise. The first five compare \pharos{} with programs that we wrote for this purpose and that share no code with it.}
\label{tab:trust}
\footnotesize
\setlength{\tabcolsep}{4pt}
\begin{tabular}{@{}>{\raggedright\arraybackslash}p{1.32in}>{\raggedright\arraybackslash}p{2.18in}>{\raggedright\arraybackslash}p{1.62in}@{}}
\toprule
Part of the simulator & Compared with & Difference \\
\midrule
Ring filters on a bus, 1 to 16 rings & Linear network of couplers and waveguides, 20 random designs & $5\times10^{-12}$ in power, $4\times10^{-10}$\,dB in drop loss \\
Package cascade & Direct elimination of the inner ports, 10 random pairs of four-port networks & $2\times10^{-16}$ in any S-parameter \\
Eye closure (TDECQ) & Counting errors in 2 million noisy symbols per sampling phase, four channel bandwidths & 4.4\,\% in symbol error ratio at the target $4.8\times10^{-4}$ \\
Travelling-wave modulator & Ladder of 3,000 sections with optical delay, 12 random designs up to 100\,GHz & $4\times10^{-5}$\,dB in response, $9\times10^{-5}$\,GHz in bandwidth \\
Thermal crosstalk & Finite differences on a 1\,\textmu m grid, pitch 25 to 70\,\textmu m & 1.5\,\% in self-heating, 1.2 points in crosstalk ratio \\
\midrule
Ring filters & Open-source circuit simulator SAX & $2\times10^{-12}$ in power \\
Ring filter & Measured spectra of two fabricated rings~\cite{chrostowski2014impact}: fit on two neighbouring resonances, predict the others & mean error 2 to 20\,pm at 1 to 5 orders from the fitted part, maximum 25\,pm \\
\bottomrule
\end{tabular}
\end{table}

\section{Test of the Optimisers on Problems with Known Optima}
\label{app:classical}

We ran every method on four classical constrained problems: a tension spring, a pressure vessel, a welded beam and a speed reducer~\cite{coello2000penalty,deb2000constraint}.
They have 3 to 7 parameters and 4 to 11 constraints.
A run succeeds if it finds a feasible design whose objective is within 5\,\% of the best known value in 198 simulations (Table~\ref{tab:classical}).
SCBO, cBO, SLP and COBYQA, which model every constraint, succeed in at least four of five runs on each problem.
CMA-ES and TuRBO, which see one score, succeed in every run on the speed reducer and in one of five on the spring; random search, DE and DE-FR never succeed at this budget.
This is the expected order at such a budget, and we take it as evidence that our versions work as intended.
RSM, which copies the style of the agents, solves two of the four problems.

\begin{table}[t]
\caption{Runs that find a feasible design within 5\,\% of the best known objective in 198 simulations, on four classical problems with five seeds each.}
\label{tab:classical}
\small
\begin{tabular}{@{}lcccc@{}}
\toprule
Method & Spring & Vessel & Beam & Reducer \\
\midrule
Random & 0/5 & 0/5 & 0/5 & 0/5 \\
DE & 0/5 & 0/5 & 0/5 & 0/5 \\
CMA-ES & 1/5 & 0/5 & 0/5 & 5/5 \\
TuRBO & 1/5 & 0/5 & 0/5 & 5/5 \\
\midrule
cBO & 5/5 & 5/5 & 5/5 & 5/5 \\
SCBO & 5/5 & 5/5 & 5/5 & 5/5 \\
DE-FR & 0/5 & 0/5 & 0/5 & 0/5 \\
SLP & 4/5 & 5/5 & 5/5 & 5/5 \\
COBYQA & 4/5 & 5/5 & 5/5 & 5/5 \\
\bottomrule
\end{tabular}
\end{table}

\section{Settings of the Optimisers}
\label{app:suppopt}

Table~\ref{tab:optsettings} gives the settings of the nine optimisers.
The evolutionary methods and COBYQA give a design that the simulator rejects the worst value for every check, and cBO gives it the worst value seen so far; TuRBO, SCBO and SLP count a failure and leave the design out of their models.
If a single output is missing or not a number, its check gets a very large miss, and margins above ten times the magnitude of the target count as equal.

The paper uses two further methods in one comparison each.

RSM (Section~4.4 of the paper) copies the visible steps of the agents.
It starts near the centre and moves one parameter at a time to 0.1 and 0.9 of its range.
Then it fits one weighted quadratic surface with interactions to every check and takes the best of about 2,000 candidates, whose coordinates lie on the border of the region with probability 0.3.
The region is the whole box at first, 1.5 times larger after a success and halved after two failures.
We wrote RSM after we had read the traces of the agents and adjusted it on the eight development tasks.

$\pi$BO~\cite{hvarfner2022pibo} (Section~5.3 of the paper) is cBO with the acquisition function at step $n$ multiplied by $\pi(x)^{\beta/n}$, where $\beta=n_{\max}/10$ and $n_{\max}$ is the budget.
The prior $\pi$ is a mixture of normal densities at the proposed designs of the reply, with a quarter of each range as standard deviation, and the reserves of the reply are added to every check.

\begin{table}[tp]
\caption{Settings of the numerical optimisers. The dimension is $d$, the current region has width $L$, and GP stands for Gaussian process; $F$ and $\mathit{CR}$ are the mutation factor and the crossover rate of differential evolution.}
\label{tab:optsettings}
\footnotesize
\setlength{\tabcolsep}{4pt}
\begin{tabular}{@{}l>{\raggedright\arraybackslash}p{4.52in}@{}}
\toprule
Method & Settings \\
\midrule
Random & uniform in the box \\
DE & rand/1/bin, population 20, $F=0.6$, $\mathit{CR}=0.9$ \\
CMA-ES & population $4+\lfloor 3\ln(d+1)\rfloor$, initial step 0.3, standard constants, restart when the step falls below $10^{-4}$ \\
TuRBO & one region, Mat\'ern-5/2 GP on ranks, $\min(2d+2,30)$ initial designs, 400 candidates, Thompson sampling, $L_0=0.8$, doubled after 3 successes, halved after $\max(4,d)$ failures, restart below $2^{-7}$ \\
\midrule
cBO & one GP per check, $\min(2d+2,30)$ initial designs; maximises the joint probability of meeting all checks, then the expected improvement of the smallest margin; about 1,800 global and local candidates with three rounds of refinement; as long as every design misses a yes/no check, this check dominates the probability and the method mostly explores \\
SCBO & as TuRBO, but 500 candidates, one GP per check, one length scale per parameter; Thompson samples alternate with the best predicted design; restart below $2^{-8}$ \\
DE-FR & rand/1/bin, population $\min(20,\max(10,3d))$, $F$ drawn from $[0.5,0.9]$, $\mathit{CR}=0.9$; a feasible design beats an infeasible one, then larger margin or smaller total miss wins \\
SLP & weighted linear fit of every check on the $\max(2d+2,6)$ nearest designs, linear program for the step, initial radius 0.15, 1.6 times larger after a success and halved after a failure, restart below $2\times10^{-4}$ \\
COBYQA & SciPy implementation; minimises the largest miss as an extra variable; initial radius 0.15, final radius $10^{-4}$, random restarts \\
\bottomrule
\end{tabular}
\end{table}

\section{The Six Main Differences}
\label{app:six}

The conclusions of the paper rest on six differences.
Table~\ref{tab:six} gives them with their intervals.
None of the intervals includes zero.

\begin{table}[ht]
\caption{The six differences on which the conclusions rest, in points of the pass rate after 100 simulations: paired by task, equal weight per task. The first two intervals draw tasks with replacement; the third treats the eight groups of the benchmark as the independent units (cluster-robust standard error, $t$ distribution with seven degrees of freedom). The last two columns leave out the eight development tasks. Agents and SCBO are graded for the best visible design, the optimiser with and without a call for the design that it returns.}
\label{tab:six}
\footnotesize
\setlength{\tabcolsep}{4pt}
\begin{tabular}{@{}lrcccrc@{}}
\toprule
 & \multicolumn{4}{c}{All 46 tasks} & \multicolumn{2}{c}{38 tasks} \\
\cmidrule(lr){2-5}\cmidrule(l){6-7}
 & mean & 95\,\% & 99\,\% & 95\,\%, groups & mean & 95\,\% \\
\midrule
GPT-6.2 Sol, level \lev{O} against SCBO & $18.5$ & $8.5$ to $29.3$ & $5.4$ to $33.3$ & $5.2$ to $31.8$ & $16.8$ & $6.3$ to $28.4$ \\
GPT-6.3 Astra, level \lev{O} against SCBO & $22.8$ & $11.1$ to $35.0$ & $7.8$ to $39.3$ & $7.9$ to $37.8$ & $20.8$ & $8.2$ to $33.9$ \\
GPT-6.2 Sol, level \lev{F} against level \lev{O} & $25.0$ & $14.1$ to $37.0$ & $12.0$ to $40.2$ & $3.8$ to $46.2$ & $25.0$ & $13.2$ to $38.2$ \\
GPT-6.3 Astra, level \lev{F} against level \lev{O} & $23.9$ & $13.0$ to $35.9$ & $10.9$ to $39.1$ & $9.9$ to $37.9$ & $23.7$ & $11.8$ to $36.8$ \\
GPT-6.2 Sol, one call against none & $29.0$ & $17.4$ to $41.2$ & $14.2$ to $44.9$ & $11.1$ to $46.8$ & $25.1$ & $12.8$ to $38.4$ \\
GPT-6.3 Astra, one call against none & $34.1$ & $21.9$ to $46.8$ & $18.4$ to $50.7$ & $18.7$ to $49.4$ & $26.8$ & $14.6$ to $40.2$ \\
\bottomrule
\end{tabular}
\end{table}

\section{Hypotheses Stated Before the Main Runs}
\label{app:hypotheses}

The plan that we wrote before the main runs states four hypotheses about pass rates, the first three of them after 100 simulations.
The first two turned out to be wrong for Sol and Astra.

\begin{description}[style=unboxed,leftmargin=1.2em,itemsep=3pt,topsep=3pt]
  \item[With the same information an agent is no better than the best optimiser.] This is wrong for Sol and Astra. At level \lev{S} they lead TuRBO by 23.9 (13.5 to 35.0) and 21.7 points (8.7 to 34.6), and at level \lev{O} they lead SCBO by 18.5 and 22.8 (Table~\ref{tab:six}). For Luna we cannot tell the differences from zero, 4.3 ($-2.2$ to 11.1) and $-8.7$ points ($-18.3$ to 0.7).
  \item[Names and targets, the step from level \lev{O} to level \lev{N}, bring the largest of the three gains.] Among the GPT models this holds only for Luna. The steps from \lev{S} to \lev{O}, \lev{O} to \lev{N} and \lev{N} to \lev{F} are worth $-1.1$, 29.3 and 2.2 points for Luna, 6.5, 12.0 and 13.0 for Sol, and 13.0, 8.7 and 15.2 for Astra. Gemini 4 Hydrogen also gains most from names and targets on its 31 tasks (6.5, 16.1 and 12.9 points).
  \item[One call recovers at least half of the gap between the optimiser without a call and the agent with the full statement.] It recovers 70\,\% (51 to 85) with Sol, 76\,\% (58 to 92) with Astra and 28\,\% ($-30$ to 74) with Luna, for the design that the optimiser returns and the best visible design of the agent. On the 38 tasks outside development the shares of Sol and Astra are 67\,\% (44 to 87) and 67\,\% (44 to 89), so there we cannot exclude less than half.
  \item[On tasks with unseen conditions an optimiser stays below the agent even with 10,000 simulations.] To save time we stopped at 1,000, so the outcome at 10,000 is open. With 1,000 SCBO passes 40.0\,\% of the 15 faster tasks with unseen conditions, while Sol and Astra with the full statement pass 86.7 and 93.3\,\% after 100.
\end{description}

The plan also names Holm's correction and a bootstrap over the task groups.
With only eight groups such a bootstrap gives intervals that are too narrow, so Table~\ref{tab:six} uses a $t$ distribution over the groups instead.
In sign-flip tests over the tasks the $p$ values of all six differences of that table stay below 0.05 after Holm's correction; the largest is 0.001.

\section{Controls Added After the Main Runs}
\label{app:controls}

We added the following controls after we had seen the results of the main runs: budgets of 10 and 20 simulations for agents and optimisers; runs that keep the programs of the agents or disable the code cell; the optimiser that copies the style of the agents; SCBO with published settings (at most 1,000 candidates) and COBYLA; replies written from names, units, ranges and targets only, and replies written without a program; scaled and reversed predicted changes; the matched baseline and the variants without random starting designs; robust selection, 1,000 simulations, simulations at the other graded conditions, and four instead of $2d+2$ starting designs for SCBO; and the second full-wave set.
The runs with tighter limits in Section~\ref{app:retarget} are a further addition.

\section{Role of the Predicted Changes}
\label{app:shift}

The optimiser takes the larger of the stated reserve and the predicted change as its margin (Section~5 of the paper).

With predicted changes of half the size the pass rate after 100 simulations on the \R{sh.sol.tasks} faster tasks with unseen conditions is \R{sh.sol.half.d} points higher for Sol and \R{sh.astra.half.d} for Astra, and with twice the size \R{sh.sol.double.d} and \R{sh.astra.double.d} points higher.
If the sign is reversed before the maximum with zero is taken, so that a check gets a margin where the sketch expects it to improve, the rate changes by \R{sh.astra.flip.d} points for both.
We see no strong dependence on the size, and the stated reserve limits the cost of a wrong sign.

Whether the predicted change also ranks the designs of a task depends on the condition.
On 17 tasks the true change varies between designs.
The median rank correlation with the prediction of Astra exceeds 0.7 on 6 of them, all with known corners, temperatures or calibration data, and stays below 0.4 on the four tasks with random fabrication draws.

The recorded searches keep the grade of the design that the optimiser ranks first.
To grade the design with the lowest visible score as well, we repeated every search with a reply in Table~6 of the paper, with the same reply and seed.
A repeat is not identical in every step, because the measured run time of the program sets the number of designs in a fit and of candidates (Appendix~B of the paper).
After 100 simulations 3 of the 445 repeated searches return a design whose grade differs from the recorded one.

\section{Using a Reply Again After the Limits Change}
\label{app:retarget}

A designer may want to keep a reply when the specification changes.
On 38 of the 39 faster tasks we made two variants per task.
For each of them we moved every numeric limit half of the way to the worst graded value of a recorded design that passes, and kept the first reply, which had been written for the old limits.
After ten simulations the optimiser passes 48.7\,\% of the variants with the reply of Astra and 31.6\,\% without its program, a difference of 17.1 points (5.3 to 30.3).
With the reply of Sol the rates are 42.1 and 30.3\,\% (11.8 points, 1.3 to 23.7).
On the 31 of these tasks outside development the differences are 16.1 (1.6 to 30.6) and 9.7 points ($-1.6$ to 22.6).
After 100 simulations the differences on all 38 tasks are 6.6 and 3.9 points, and both intervals include zero.
A designer who has solved the old task has a better start, however.
If it starts from a design that an interactive agent had submitted for the old limits, the same optimiser passes 71.1\,\% of the variants after ten simulations without any reply.

\section{Submitted Designs}
\label{app:submissions}

Table~\ref{tab:submissions} counts which design the three GPT models submit at the end of a run.
At the two anonymous levels they submit the design with the lowest visible score in about a quarter to two thirds of the runs.
With a budget of 100 at levels \lev{N} and \lev{F}, where they know the targets, Sol and Astra submit another design that they had simulated in 84 to 87 of 92 runs.

\begin{table}[tp]
\caption{Which design the agents submit: the one with the lowest visible score, another one that they had simulated, or one that they had not simulated. If a run ends without a submission, its best visible design is graded.}
\label{tab:submissions}
\footnotesize
\begin{tabular}{@{}lccccccc@{}}
\toprule
Model & Stated budget & Level & Submitted & Best visible & Other & Not simulated & None \\
\midrule
GPT-6 Luna & 100 & \lev{S} & 92 & 59 & 26 & 7 & 0 \\
GPT-6 Luna & 100 & \lev{O} & 92 & 33 & 52 & 7 & 0 \\
GPT-6 Luna & 100 & \lev{N} & 91 & 29 & 58 & 4 & 1 \\
GPT-6 Luna & 100 & \lev{F} & 92 & 23 & 63 & 6 & 0 \\
GPT-6.2 Sol & 100 & \lev{S} & 92 & 54 & 38 & 0 & 0 \\
GPT-6.2 Sol & 100 & \lev{O} & 92 & 34 & 58 & 0 & 0 \\
GPT-6.2 Sol & 100 & \lev{N} & 92 & 7 & 85 & 0 & 0 \\
GPT-6.2 Sol & 100 & \lev{F} & 92 & 8 & 84 & 0 & 0 \\
GPT-6.2 Sol & 20 & \lev{O} & 46 & 30 & 8 & 8 & 0 \\
GPT-6.2 Sol & 20 & \lev{F} & 46 & 11 & 33 & 2 & 0 \\
GPT-6.3 Astra & 100 & \lev{S} & 92 & 43 & 47 & 2 & 0 \\
GPT-6.3 Astra & 100 & \lev{O} & 92 & 22 & 68 & 2 & 0 \\
GPT-6.3 Astra & 100 & \lev{N} & 92 & 5 & 87 & 0 & 0 \\
GPT-6.3 Astra & 100 & \lev{F} & 92 & 8 & 84 & 0 & 0 \\
GPT-6.3 Astra & 20 & \lev{O} & 46 & 25 & 15 & 6 & 0 \\
GPT-6.3 Astra & 20 & \lev{F} & 46 & 8 & 38 & 0 & 0 \\
\bottomrule
\end{tabular}
\end{table}

\section{Other Task Sets and Weights}
\label{app:heldout}

We used the tasks \task{A4}, \task{B3}, \task{C4}, \task{D3}, \task{D7}, \task{E2}, \task{H1} and \task{H3} while we wrote the prompts and the optimiser.
Table~\ref{tab:heldout} gives the main comparison without them, on these eight alone, and with the difficulty weights of the benchmark.
The gain from one call depends on the set.
On the eight development tasks it is larger, \R{gain8.astra} points with Astra and \R{gain8.sol} with Sol, mainly because the optimiser without a call does poorly there (\R{none8}\,\%).
The other 38 tasks are therefore the fairer basis, and we quote them for this method.

\begin{table}[tp]
\caption{Pass rates in percent after 100 simulations under other ways of counting. The last column weights tasks by difficulty as the benchmark does (1, 2 and 5 for its three levels). $^\dagger$Gemini 4 Hydrogen: the 31 tasks that its interactive runs finished, 25 of them outside development.}
\label{tab:heldout}
\small
\begin{tabular}{@{}lcccc@{}}
\toprule
 & All 46 & 38 tasks not used & 8 development & All 46, \\
 & tasks & in development & tasks & weighted \\
\midrule
SCBO & 51.1 & 52.9 & 42.5 & 46.6 \\
GPT-6 Luna agent, level \lev{O} & 42.4 & 43.4 & 37.5 & 34.4 \\
GPT-6.2 Sol agent, level \lev{O} & 69.6 & 69.7 & 68.8 & 61.5 \\
GPT-6.3 Astra agent, level \lev{O} & 73.9 & 73.7 & 75.0 & 67.0 \\
Gemini 4 Hydrogen agent, level \lev{O}$^\dagger$ & 61.3 & 60.0 & 66.7 & 54.5 \\
GPT-6 Luna agent, level \lev{F} & 73.9 & 73.7 & 75.0 & 71.1 \\
GPT-6.2 Sol agent, level \lev{F} & 94.6 & 94.7 & 93.8 & 92.7 \\
GPT-6.3 Astra agent, level \lev{F} & 97.8 & 97.4 & 100.0 & 98.2 \\
Gemini 4 Hydrogen agent, level \lev{F}$^\dagger$ & 90.3 & 88.0 & 100.0 & 88.3 \\
Our optimiser without a call & 52.9 & 57.4 & 31.7 & 49.4 \\
One call to GPT-6 Luna & 58.7 & 61.4 & 45.8 & 52.0 \\
One call to GPT-6.2 Sol & 81.9 & 82.5 & 79.2 & 78.0 \\
One call to GPT-6.3 Astra & 87.0 & 84.2 & 100.0 & 86.2 \\
One call to Gemini 4 Hydrogen$^\dagger$ & 83.9 & 80.0 & 100.0 & 79.2 \\
\bottomrule
\end{tabular}
\end{table}

\section{Results by Task Group}
\label{app:groups}

Table~\ref{tab:groups} splits the main results by the eight groups of the benchmark.
Most groups have only a few tasks, so differences within a group are indicative at best.
The anonymous agent leads SCBO most in groups A, E and I, where SCBO finds a design in at most 58\,\% of its runs.
In groups C and H every solver finds one in at least 83\,\% of its runs, but SCBO and the anonymous agent lose many of these designs at the graded conditions.
The tasks of group G come with simulated calibration data that contain noise and drift.
Without the statement no solver passes more than \R{grp.G.max}\,\% of them; Astra with the statement passes \R{grp.G.F}\,\%, and the optimiser with one call to Astra \R{grp.G.call}\,\%.

\begin{table}[tp]
\caption{Results by task group after 100 simulations, in percent: runs that find a design which meets the visible checks (f) and runs that pass (p). The agent and the call use GPT-6.3 Astra. The third column counts the tasks with unseen graded conditions.}
\label{tab:groups}
\small
\begin{tabular}{@{}lcccccccccccc@{}}
\toprule
 & & & \multicolumn{2}{c}{SCBO} & \multicolumn{2}{c}{Agent, \lev{O}} & \multicolumn{2}{c}{Agent, \lev{F}} & \multicolumn{2}{c}{No call} & \multicolumn{2}{c}{One call} \\
\cmidrule(lr){4-5}\cmidrule(lr){6-7}\cmidrule(lr){8-9}\cmidrule(lr){10-11}\cmidrule(lr){12-13}
Group & Tasks & Unseen & f & p & f & p & f & p & f & p & f & p \\
\midrule
A & 7 & 1 & 49 & 37 & 93 & 79 & 100 & 100 & 51 & 40 & 86 & 86 \\
B & 7 & 1 & 89 & 74 & 93 & 79 & 100 & 100 & 86 & 71 & 100 & 100 \\
C & 7 & 3 & 91 & 54 & 100 & 71 & 100 & 100 & 97 & 60 & 100 & 81 \\
D & 7 & 4 & 80 & 77 & 100 & 86 & 100 & 93 & 78 & 68 & 100 & 100 \\
E & 5 & 0 & 58 & 58 & 100 & 100 & 100 & 100 & 81 & 81 & 93 & 93 \\
G & 5 & 5 & 20 & 12 & 40 & 40 & 80 & 100 & 8 & 4 & 80 & 80 \\
H & 6 & 4 & 93 & 50 & 100 & 58 & 100 & 92 & 83 & 56 & 100 & 78 \\
I & 2 & 1 & 0 & 0 & 100 & 75 & 100 & 100 & 17 & 0 & 67 & 50 \\
\bottomrule
\end{tabular}
\end{table}

\section{Full-Wave Test by Device}
\label{app:wavedevices}

Table~\ref{tab:wavedevices} splits the results of the full-wave test by device.
On the grating coupler \task{W4} almost every method succeeds.
On the splitter \task{W1} most runs fail, with or without a language model.
On the corner mirror \task{X4} SCBO passes in every run and the optimiser with a reply in none.

Before the first run on the second set we fixed one comparison for the program: the designs that the optimiser returns after ten simulations, with and without the sketch of the same reply.
Table~\ref{tab:wavepairs} gives it for every device.
Three of the 6 pairs in which only the run with the program passes come from the ring \task{X6}.

\begin{table}[tp]
\caption{Full-wave test by device: runs that pass all graded conditions after 100 simulations. The design with the lowest visible score is graded, and in the rows ``returned'' the design that the solver returns.}
\label{tab:wavedevices}
\scriptsize
\setlength{\tabcolsep}{2.6pt}
\begin{tabular}{@{}lcccccccccccc@{}}
\toprule
 & Split. & Cross. & Bend & Grat. & Taper & Mirror & Offset & 3 dB & Mode & Corner & Spot & Ring \\
\midrule
cBO & 3/5 & 0/5 & 0/5 & 2/5 & 0/5 & 4/5 & 0/5 & 4/5 & 0/5 & 0/5 & 1/5 & 3/5 \\
SCBO & 0/5 & 1/5 & 0/5 & 5/5 & 2/5 & 4/5 & 0/5 & 0/5 & 0/5 & 5/5 & 0/5 & 2/5 \\
Ours, no call & 2/5 & 1/5 & 0/5 & 5/5 & 3/5 & 3/5 & 0/5 & 0/5 & 1/5 & 1/5 & 1/5 & 2/5 \\
Sol, level \lev{O} & 0/2 & 0/2 & 0/2 & 2/2 & 2/2 & 2/2 & 0/2 & 0/2 & 0/2 & 1/2 & 1/2 & 1/2 \\
\quad returned & 0/2 & 0/2 & 0/2 & 2/2 & 2/2 & 2/2 & 0/2 & 0/2 & 0/2 & 1/2 & 1/2 & 1/2 \\
Astra, level \lev{O} & 0/2 & 2/2 & 0/2 & 2/2 & 2/2 & 2/2 & 0/2 & 0/2 & 1/2 & 2/2 & 2/2 & 1/2 \\
\quad returned & 0/2 & 2/2 & 1/2 & 2/2 & 2/2 & 2/2 & 1/2 & 1/2 & 1/2 & 2/2 & 2/2 & 2/2 \\
One call to Sol & 0/6 & 5/6 & 1/6 & 6/6 & 5/6 & 5/6 & 3/3 & 1/3 & 0/3 & 0/3 & 1/3 & 1/3 \\
\quad returned & 0/6 & 5/6 & 1/6 & 6/6 & 6/6 & 6/6 & 3/3 & 2/3 & 2/3 & 0/3 & 1/3 & 2/3 \\
Sol, no sketch & 1/6 & 4/6 & 1/6 & 6/6 & 6/6 & 4/6 & 1/3 & 2/3 & 0/3 & 0/3 & 1/3 & 0/3 \\
\quad returned & 1/6 & 4/6 & 2/6 & 6/6 & 6/6 & 6/6 & 3/3 & 3/3 & 2/3 & 0/3 & 3/3 & 1/3 \\
One call to Astra & 3/6 & 5/6 & 2/6 & 6/6 & 6/6 & 5/6 & 2/3 & 1/3 & 0/3 & 0/3 & 2/3 & 3/3 \\
\quad returned & 2/6 & 5/6 & 4/6 & 6/6 & 6/6 & 6/6 & 3/3 & 3/3 & 2/3 & 0/3 & 2/3 & 2/3 \\
Astra, no sketch & 0/6 & 6/6 & 0/6 & 6/6 & 4/6 & 6/6 & 1/3 & 0/3 & 0/3 & 0/3 & 2/3 & 0/3 \\
\quad returned & 0/6 & 6/6 & 1/6 & 6/6 & 6/6 & 6/6 & 3/3 & 2/3 & 3/3 & 0/3 & 2/3 & 0/3 \\
Sol, level \lev{F} & 0/2 & 1/2 & 2/2 & 2/2 & 2/2 & 2/2 & 1/2 & 1/2 & 2/2 & 1/2 & 1/2 & 0/2 \\
\quad returned & 0/2 & 2/2 & 2/2 & 2/2 & 2/2 & 2/2 & 2/2 & 2/2 & 2/2 & 1/2 & 2/2 & 2/2 \\
Astra, level \lev{F} & 0/2 & 2/2 & 1/2 & 2/2 & 2/2 & 2/2 & 0/2 & 1/2 & 1/2 & 0/2 & 2/2 & 2/2 \\
\quad returned & 0/2 & 2/2 & 2/2 & 2/2 & 2/2 & 2/2 & 2/2 & 2/2 & 2/2 & 1/2 & 2/2 & 2/2 \\
\bottomrule
\end{tabular}
\end{table}

\begin{table}[tp]
\caption{The comparison that we fixed before the first run on the second set: the design that the optimiser returns after ten simulations, with and without the sketch of the same reply (three replies per device and model). ``With'' and ``without'': only this variant passes.}
\label{tab:wavepairs}
\footnotesize
\begin{tabular}{@{}lcccccccc@{}}
\toprule
 & \multicolumn{4}{c}{GPT-6.2 Sol} & \multicolumn{4}{c}{GPT-6.3 Astra} \\
\cmidrule(lr){2-5}\cmidrule(l){6-9}
Device & both & with & without & neither & both & with & without & neither \\
\midrule
X1 Offset & 0 & 0 & 1 & 2 & 0 & 1 & 0 & 2 \\
X2 3 dB & 0 & 0 & 0 & 3 & 0 & 1 & 0 & 2 \\
X3 Mode & 0 & 0 & 0 & 3 & 0 & 0 & 1 & 2 \\
X4 Corner & 0 & 0 & 0 & 3 & 0 & 0 & 0 & 3 \\
X5 Spot & 1 & 0 & 0 & 2 & 2 & 1 & 0 & 0 \\
X6 Ring & 0 & 1 & 0 & 2 & 0 & 2 & 0 & 1 \\
\midrule
All & 1 & 1 & 1 & 15 & 2 & 5 & 1 & 10 \\
\bottomrule
\end{tabular}
\end{table}

Table~\ref{tab:waveparams} lists the free parameters of the devices.

The tasks have no rule for the smallest gap.
In the reference design of \task{W1} the two output tapers touch where they leave the splitter.

\begin{table}[tp]
\caption{Free parameters of the twelve devices and their ranges. Names as in the statement that the models receive; the suffix gives the unit.}
\label{tab:waveparams}
\scriptsize
\begin{tabular}{@{}l>{\raggedright\arraybackslash}p{4.2in}@{}}
\toprule
Device & Parameters and ranges \\
\midrule
W1 Splitter & \texttt{mmi\_width\_um} 1.2--3, \texttt{mmi\_length\_um} 1.5--6, \texttt{taper\_width\_um} 0.5--1.4, \texttt{taper\_length\_um} 0.5--3, \texttt{output\_spacing\_um} 0.7--1.6 \\
W2 Crossing & \texttt{half\_length\_um} 1.5--3.5, \texttt{width\_1\_um} 0.5--2.4, \texttt{width\_2\_um} 0.5--2.4, \texttt{width\_3\_um} 0.5--2.4 \\
W3 Bend & \texttt{effective\_radius\_um} 1--3, \texttt{euler\_fraction} 0--1, \texttt{middle\_width\_um} 0.4--1, \texttt{inward\_shift\_um} -0.15--0.15 \\
W4 Grating coupler & \texttt{period\_um} 0.55--0.75, \texttt{fill\_factor} 0.3--0.8, \texttt{etch\_depth\_nm} 40--180, \texttt{fibre\_angle\_deg} 5--15, \texttt{fibre\_position\_um} 2--9, \texttt{apodisation\_per\_period} 0--0.04 \\
W5 Taper & \texttt{length\_um} 3--10, \texttt{width\_1\_um} 0.5--5, \texttt{width\_2\_um} 0.5--5, \texttt{width\_3\_um} 0.5--5, \texttt{width\_4\_um} 0.5--5 \\
W6 Mirror & \texttt{period\_nm} 260--420, \texttt{narrow\_fraction} 0.3--0.7, \texttt{narrow\_width\_um} 0.2--0.5, \texttt{wide\_width\_um} 0.5--1, \texttt{periods} 6--30, \texttt{input\_periods} 0--8 \\
X1 Offset & \texttt{length\_um} 1.5--6, \texttt{shape} 0--1, \texttt{middle\_width\_um} 0.4--1, \texttt{inward\_shift\_um} -0.15--0.15 \\
X2 3\,dB coupler & \texttt{gap\_um} 0.1--0.4, \texttt{width\_1\_um} 0.3--0.6, \texttt{width\_2\_um} 0.3--0.6, \texttt{coupling\_length\_um} 0--15, \texttt{sbend\_length\_um} 2--6 \\
X3 Mode multiplexer & \texttt{bus\_width\_um} 0.8--1.2, \texttt{access\_width\_um} 0.3--0.55, \texttt{gap\_um} 0.1--0.35, \texttt{coupling\_length\_um} 2--20, \texttt{sbend\_length\_um} 2--5 \\
X4 Corner mirror & \texttt{taper\_length\_um} 0.3--3, \texttt{corner\_width\_um} 0.5--2.5, \texttt{facet\_offset\_um} -0.4--0.4, \texttt{facet\_curvature\_per\_um} -0.4--0.4 \\
X5 Spot converter & \texttt{length\_um} 2--15, \texttt{width\_1\_um} 0.1--0.6, \texttt{width\_2\_um} 0.1--0.6, \texttt{tip\_width\_um} 0.08--0.4 \\
X6 Ring coupler & \texttt{gap\_um} 0.1--0.35, \texttt{bus\_width\_um} 0.35--0.6, \texttt{ring\_width\_um} 0.35--0.6, \texttt{straight\_length\_um} 0--6 \\
\bottomrule
\end{tabular}
\end{table}

\section{The Full-Wave Solver}
\label{app:wavechecks}

\paragraph{Method.}
The solver works in two dimensions on a uniform Yee grid and solves the sparse linear system directly.
Eleven devices are treated in plan view.
The 220\,nm silicon film between oxide layers is replaced by the effective index of its fundamental TE mode, \R{w.neff} at 1550\,nm.
The unknown is the magnetic field normal to the film, with $\nabla\cdot(\varepsilon^{-1}\nabla H_z)+k_0^2H_z=0$ on a grid of 25\,nm, where $\varepsilon$ is the relative permittivity and $k_0$ the wavenumber in vacuum.
In cells that an edge cuts, $\varepsilon$ is averaged separately for the two field components, arithmetically along the edge and harmonically across it, so that results change smoothly with the dimensions.
The effective index is computed again at every wavelength from the indices of silicon and oxide with linear dispersion.
The grating coupler is treated in the vertical cross-section along the waveguide with the electric field parallel to the grooves, $\nabla^2E_z+k_0^2\varepsilon E_z=0$, on a grid of 30\,nm by 20\,nm.
The cross-section contains the silicon substrate, 2\,\textmu m of buried oxide, the film and oxide above it; the fibre mode has a field radius of 5.2\,\textmu m.
All boundaries absorb outgoing waves through stretched coordinates~\cite{shin2012choice}.
A waveguide mode enters through a total-field/scattered-field line, and ports project the field on the modes of their cross-section.

\paragraph{Problems with known answers.}
A straight waveguide should transmit everything and reflect nothing.
On the 25\,nm grid the transmitted power is one to within $3\times10^{-6}$ and the reflected power is $-98$\,dB, far below the strictest reflection limit of $-30$\,dB.
For two parallel waveguides of 0.5\,\textmu m with a gap of 0.2\,\textmu m, the length over which the power changes sides is 24.94\,\textmu m, and the exact modes of the five-layer slab give 25.20\,\textmu m; with half the cell size it is 25.13\,\textmu m.
We compared the reflection of a stack of three layer pairs with the transfer-matrix method at 1500, 1550 and 1600\,nm for both polarisations.
The largest difference in reflected power is \R{w.stack25} with the 25\,nm grid and \R{w.stack12} with half that cell size.
For an abrupt change of width from 0.5 to 0.9\,\textmu m, the powers that leave the computational domain add up to \R{w.balance} of the incident power.

\paragraph{Influence of the grid.}
Table~\ref{tab:waveconv} compares the grid of the study with one of half the cell size.
At the worst graded condition two devices change by more than 0.1\,dB, the grating coupler by 0.24\,dB and the 3\,dB coupler by 0.34\,dB.
The imbalance of the 3\,dB coupler becomes \R{w.worst2.X2}\,dB at a limit of 1.091\,dB.
We graded 48 final designs on both grids, four for every device: one from SCBO, one from Astra at each of the levels \lev{O} and \lev{F}, and one from the optimiser after a call to Astra.
Two designs of the anonymous agent pass only on the grid of the study, and two other designs pass only on the finer one.
The taper \task{W5}, for example, has a loss of 0.319\,dB on one grid and 0.327\,dB on the other, at a limit of \R{w.lim.W5}\,dB.

\begin{table}[tp]
\caption{Main quantity of every device with the grid of the study and with cells of half the size: for the starting design and the reference design at the visible condition, and the worst value of the reference design over the five graded conditions. Loss or imbalance in dB, reflectivity for W6 (its limit is a minimum), coupling error in percent for X6.}
\label{tab:waveconv}
\footnotesize
\setlength{\tabcolsep}{5pt}
\begin{tabular}{@{}lccccccc@{}}
\toprule
 & \multicolumn{2}{c}{Starting design} & \multicolumn{2}{c}{Reference design} & \multicolumn{2}{c}{Same, worst condition} & \\
\cmidrule(lr){2-3}\cmidrule(lr){4-5}\cmidrule(lr){6-7}
Device & study & half & study & half & study & half & Limit \\
\midrule
W1 Splitter & 0.083 & 0.087 & 0.088 & 0.096 & 0.101 & 0.109 & 0.126 \\
W2 Crossing & 1.598 & 1.590 & 0.035 & 0.034 & 0.048 & 0.052 & 0.068 \\
W3 Bend & 0.256 & 0.254 & 0.085 & 0.085 & 0.098 & 0.097 & 0.123 \\
W4 Grating & 3.697 & 3.667 & 2.124 & 2.223 & 2.205 & 2.440 & 2.757 \\
W5 Taper & 2.179 & 2.168 & 0.246 & 0.250 & 0.260 & 0.265 & 0.325 \\
W6 Mirror & 0.047 & 0.034 & 0.958 & 0.959 & 0.918 & 0.901 & 0.877 \\
X1 Offset & 0.255 & 0.258 & 0.157 & 0.158 & 0.172 & 0.174 & 0.215 \\
X2 3 dB & 3.455 & 3.542 & 0.335 & 0.374 & 0.873 & 1.216 & 1.091 \\
X3 Mode & 11.058 & 11.112 & 0.256 & 0.253 & 0.546 & 0.555 & 0.683 \\
X4 Corner & 2.478 & 2.484 & 0.046 & 0.046 & 0.054 & 0.055 & 0.074 \\
X5 Spot & 2.919 & 2.894 & 0.500 & 0.509 & 0.615 & 0.654 & 0.768 \\
X6 Ring & 5.8 & 7.5 & 1.0 & 3.9 & 13.4 & 16.0 & 16.8 \\
\bottomrule
\end{tabular}
\end{table}

\end{document}